\documentclass[
  sora,
  numberedsections,
  onecolumn
]{ruaarticle}

\usepackage{xspace}
\usepackage{amsfonts}
\usepackage{url}
\usepackage{algorithm}
\usepackage{algpseudocode}

\setlist[itemize]{leftmargin=*}
\setlist[enumerate]{leftmargin=*}

\newcommand{\method}{Native-RUA\xspace}
\newcommand{\eg}{\textit{e.g.,}\xspace}

\DeclareRobustCommand{\cmark}{\leavevmode\tikz[baseline=-0.10ex]{\draw[RuaEmerald,line width=1.45pt,line cap=round,line join=round](0,0.62ex)--(0.52ex,0.06ex)--(1.62ex,1.38ex);}}
\DeclareRobustCommand{\cmarkb}{\leavevmode\tikz[baseline=-0.10ex]{\draw[RuaEmerald,line width=1.75pt,line cap=round,line join=round](0,0.62ex)--(0.52ex,0.06ex)--(1.62ex,1.38ex);}}
\DeclareRobustCommand{\xmark}{\leavevmode\tikz[baseline=-0.10ex]{\draw[RuaRed,line width=1.38pt,line cap=round](0.10ex,0.10ex)--(1.40ex,1.40ex) (0.10ex,1.40ex)--(1.40ex,0.10ex);}}
\DeclareRobustCommand{\pmark}{\leavevmode\tikz[baseline=-0.10ex]{\draw[RuaAmber,line width=1.30pt,line join=round](0,0.08ex)--(1.52ex,0.08ex)--(0.76ex,1.40ex)--cycle;}}

\title{Native-RUA: Learning to Use Robots\\Beyond Action Policies}
\runningtitle{Native-RUA: Learning to Use Robots Beyond Action Policies}

\author[1,2*\ruamailsup]{Zidong Wang}
\author[1*]{Bolun Wang}
\author[1]{Zile Wang}
\author[1]{Runjia Qian}
\author[1,3]{Guanjie Chen}
\author[1]{Fan Xie}
\author[1]{Xiaoyang Tang}
\author[1]{Yaokun Li}
\author[1]{Yuhan Zhou}
\author[1,4]{Xingyu Lai}
\author[3]{Zeyu Lu}
\author[2]{Xiangyuan Xue}
\author[1,5]{Fan Wu}
\author[1,5]{Yunyi Li}
\author[1]{Zexiang Liu}
\author[1]{Fei Kang}
\author[1]{Mengyin An}
\author[1]{Yaohui Wang}
\author[2]{Wanli Ouyang}
\author[1\dagger]{Yang Liu}
\author[1\dagger]{Yangguang Li}

\affiliation[1]{Riemann Dynamics}
\affiliation[2]{CUHK}
\affiliation[3]{SJTU}
\affiliation[4]{THU}
\affiliation[5]{NTU}

\authornote{%
  \ruamail{wangzd2022@gmail.com}%
  \hspace{1.15em}$^{*}$Equal contribution.%
  \hspace{1.15em}$^{\dagger}$Corresponding author.%
}
\authorlinks{%
  \mbox{\ruagithubicon\hspace{0.35em}\href{https://github.com/WZDTHU/NativeRUA}{github.com/WZDTHU/NativeRUA}}%
  \hspace{1.4em}%
  \mbox{\ruahficon\hspace{0.35em}\href{https://huggingface.co/collections/Good-Fellow/nativerua}{huggingface.co/collections/Good-Fellow/nativerua}}%
}

\begin{abstract}
Robot manipulation requires precise motion and the ability to revise a plan when the scene changes or a motion fails.
Vision-language-action (VLA) and world-action models (WAMs) learn short-horizon actions. Robot-use agents extend pretrained vision-language models (VLMs) to multi-turn control, often delegating perception and grasping to external modules or producing step-level actions with limited access to calibrated 3D geometry.
We present \textbf{\method}, an open-weight VLM post-trained to write executable Python subgoals from RGB views and robot state.
The VLM localizes targets in 2D, and calibrated camera geometry lifts those points to 3D anchors for object-relative motion.
Guarded execution returns fresh observations and structured receipts at subgoal completion or motion anomalies. State-versioned memory carries forward usable 3D anchors and marks older observations for refresh after the scene changes.
We curate robot trajectories and train the VLM to use general robot primitives through continual pre-training, supervised fine-tuning (SFT), and iterative online reinforcement learning with consolidation SFT.
\end{abstract}

\teaserfigure{%
\includegraphics[width=\linewidth]{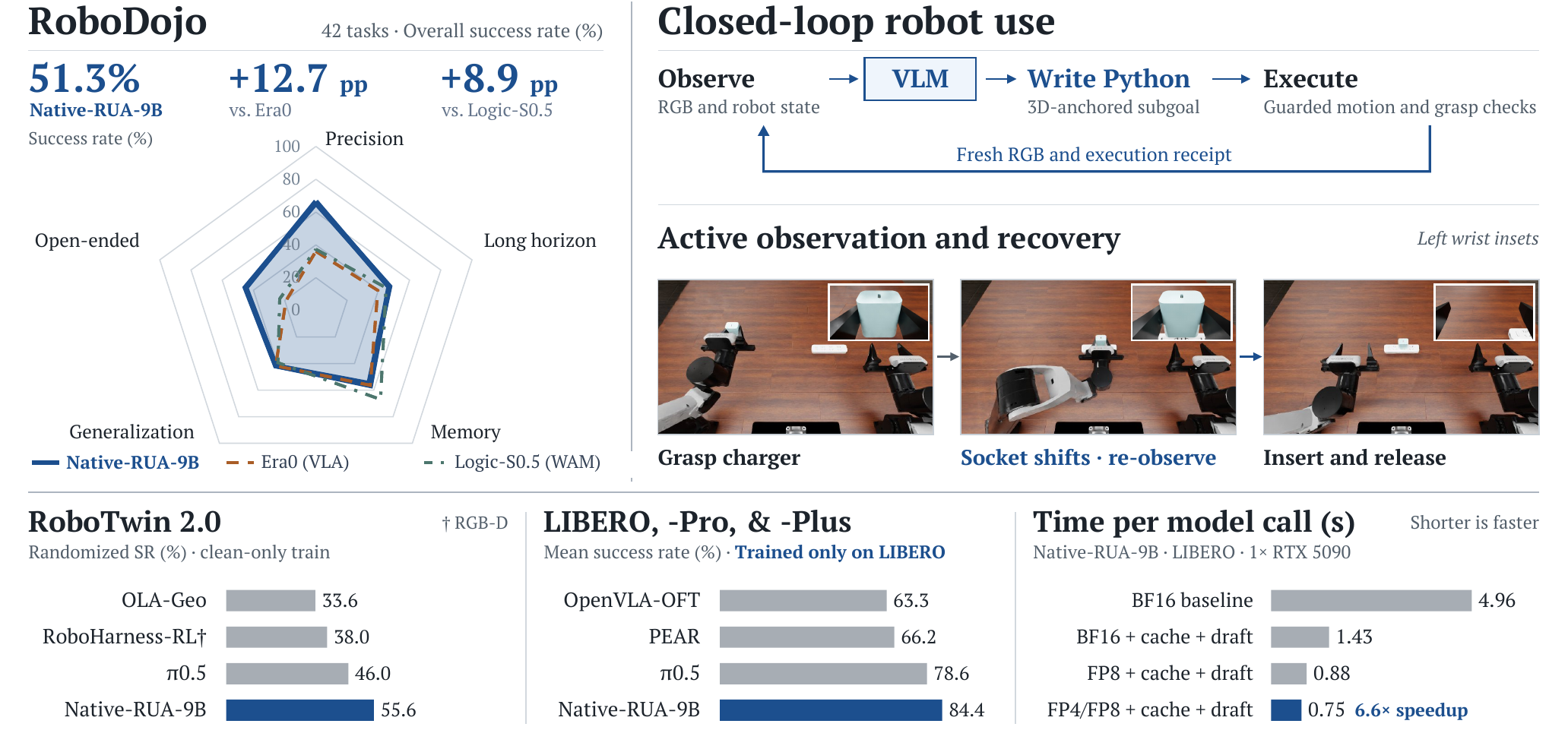}%
\captionof*{figure}{%
  \textbf{\method} unifies 3D spatial grounding, online reasoning, and closed-loop control within a single foundation model operating on calibrated RGB views.
  From RGB views and robot state, the VLM writes 3D-anchored Python subgoals with guarded motion and grasp checks. When the socket shifts, the agent locates it in fresh views and updates the insertion target.
  Across RoboDojo, RoboTwin~2.0, and the LIBERO series, \method achieves strong performance against leading action policies and robot agents while reaching sub-second quantized per-call latency on LIBERO.%
}%
}

\begin{document}
\maketitle

\clearpage
\setcounter{tocdepth}{3}
\tableofcontents
\clearpage

\section{Introduction}
\label{sec:introduction}

\begin{figure}[t]
  \centering
  \includegraphics[width=\linewidth]{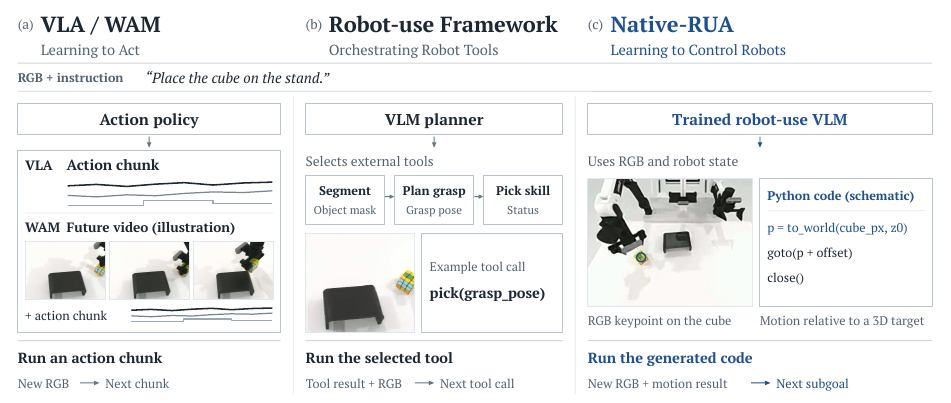}
  \caption{%
    \textbf{Three approaches to robot manipulation.}
    \textbf{(a)} Vision-language-action (VLA) models~\citep{brohan2023rt2,kim2025openvla,intelligence2025pi05,bjorck2025gr00t,wu2026lingbotvla2} predict short action chunks. World-action models (WAMs)~\citep{li2025uva,kim2026cosmospolicy,ye2026dreamzero,zhang2026lingbotva2,wei2026xpace} also predict future video.
    \textbf{(b)} Modular robot-use frameworks~\citep{gao2026hexashell,si2026fewer,li2026roboharnessrl} use a VLM to select external perception and motion tools.
    \textbf{(c)} \textbf{\method} writes Python code for 3D subgoals and uses fresh RGB and execution receipts to decide the next subgoal.
    Section~\ref{sec:taxonomy} details these approaches.%
  }
  \label{fig:intro-paradigm}
\end{figure}

Uniting abstract reasoning and physical control within one foundation model is a central ambition of embodied intelligence~\citep{moravec1988mind,isola2026rua}.
However, bridging both capabilities has remained elusive~\citep{moravec1988mind,pi2025olympics}: action policies excel at continuous motor control yet lack explicit compositional reasoning, whereas pretrained vision-language models (VLMs) reason over rich semantics without native physical grounding.
On the policy side, dominant foundation models follow two paradigms (Figure~\ref{fig:intro-paradigm}a).
Vision-language-action (VLA) models~\citep{brohan2023rt2,kim2025openvla,intelligence2025pi05,bjorck2025gr00t,wu2026lingbotvla2} map visual observations and instructions directly to short-horizon action chunks.
World-action models (WAMs)~\citep{li2025uva,kim2026cosmospolicy,ye2026dreamzero,zhang2026lingbotva2,wei2026xpace} further couple action generation with future video prediction to learn physical dynamics from large-scale videos.
Yet both VLAs and WAMs remain short-horizon action policies~\citep{isola2026rua}: fluent on practiced motions, they struggle to compose unseen multi-step tasks, generalize across altered layouts, or revise strategies online when execution fails~\citep{zhou2025liberopro}.

An alternative route starts from vision-language models that already reason, equipping them to perceive camera views, interpret physical feedback, and operate robots across multi-turn closed loops.
Exemplified by frontier proprietary models such as GPT-6 Astra~\citep{openai2026astra,zhang2026unexpected}, this direction opens a third paradigm beyond action policies: \emph{robot-use agents} (RUAs)~\citep{isola2026rua}.
Yet closer inspection reveals that the physical bottleneck has been relocated rather than resolved.
Without external perception modules and handcrafted task skills~\citep{gao2026hexashell,si2026fewer}, even frontier proprietary models degrade sharply and open-weight models fail almost completely~\citep{zhang2026unexpected,yuan2026democratizing}, leaving embodied intelligence without an open, self-contained agent model.

Efforts to bridge this gap split into two compromises.
Modular agent frameworks pair a VLM with external segmenters~\citep{carion2026sam3,clark2026molmo2}, skill libraries~\citep{lu2026aspire,gao2026hexashell}, or frozen low-level policies~\citep{ahn2022saycan,zhang2026harnessvla} to compose actions in code~\citep{liang2023code} (Figure~\ref{fig:intro-paradigm}b).
Post-training the VLM can improve how it selects and composes tools~\citep{liu2026guava,fan2026captain,li2026roboharnessrl}. The external modules still determine what object masks, grasp poses, or skills are available to the agent.
Conversely, direct-action models remove external modules, training one VLM to emit 2D traces~\citep{lee2025molmoact}, fixed motion primitives~\citep{guo2026nanoastra}, or step pose deltas~\citep{tang2026pear}.
Such fixed interfaces preclude active 3D measurement and contact control, forcing the model to estimate metric 3D motion from 2D views and inducing spatial drift across layouts~\citep{lee2025molmoact,guo2026nanoastra}.
Moreover, step-level control trades off reasoning against horizon length: omitting thinking forfeits online recovery~\citep{guo2026nanoastra}, whereas per-step reasoning fragments motion, exhausts context, and impedes exploration~\citep{tang2026pear}.
Consequently, modular frameworks engineer external pipelines rather than a foundation model, while direct-action VLMs revert to step-level policies rather than autonomous agents.

This dilemma raises a fundamental question: \emph{What constitutes a native robot-use agent model in the physical world?}
We argue that the answer lies in matching the model's interface to the structure of
physical interaction itself.
In space, a manipulation trajectory factors into \emph{where} the object is, which
calibrated camera geometry determines once the object is recognized, and \emph{how}
to interact with it, which transfers across scenes; a native model should learn the
latter and compute the former.
In time, physical interaction alternates between predictable free-space motion and
contact events such as grasps, slips, and collisions, where outcomes become
uncertain; a native model should therefore execute event-bounded subgoals and reason
only when such events occur.
Executable code over calibrated primitives expresses both at once, with variables
holding measured 3D anchors and guarded calls ending at physical events, while
remaining plain text that a VLM can learn end-to-end.

However, building a single pure-RGB model to realize this paradigm faces three core difficulties:
\textbf{1)}~\textit{Strong coupling between 2D visual recognition and 3D camera geometry}~\citep{fei2025liberoplus,yuan2026democratizing}.
Regressing 3D coordinates directly from 2D images drifts under viewpoint shifts, whereas hardcoding pixel-color thresholds in code fails when object textures or lighting change~\citep{zhou2025liberopro}.
\textbf{2)}~\textit{Fragility of unreferenced spatial coordinate dependencies in action prediction}~\citep{intelligence2025pi05,zhou2025liberopro}.
Predicting fixed workspace coordinates memorizes training placements and fails when objects are swapped, whereas accumulating step deltas from the current hand pose drifts from unseen initial robot configurations~\citep{guo2026nanoastra,tang2026pear}.
\textbf{3)}~\textit{Temporal and state mismatch across variable-duration multi-turn execution}~\citep{tan2026forca,tang2026pear}.
Open-loop action chunks continue blindly after missed grasps or collisions~\citep{intelligence2025pi05}, whereas reasoning at every motor step overflows context budgets~\citep{li2026roboharnessrl} and confuses pre-motion object coordinates with the updated scene~\citep{lyu2026codeactionbench}.

To overcome these challenges, we introduce \textbf{\method}, a native robot-use agent model that instantiates this third paradigm as an open-weight foundation model alongside VLAs and WAMs (Figure~\ref{fig:intro-paradigm}c).
Much as VLAs and WAMs adapt pretrained backbones into physical policies through data-driven post-training, \method investigates data-driven post-training of an open-weight VLM to internalize spatial perception, 
online reasoning, and closed-loop control (\S\ref{sec:overview}--\ref{sec:native-rua}) through three coupled mechanisms:
\begin{enumerate}
  \item \textbf{Factorized 3D spatial grounding.}
  The VLM localizes 2D target pixels on pure RGB views via coordinate-grid pointing or local image inspection, while calibrated camera geometry lifts them into metric 3D object positions via multi-view ray triangulation and support-plane projection with 2D reprojection verification.
  \item \textbf{Object-relative 3D trajectory modeling.}
  Generated code expresses multi-step motions, such as hovering, grasping, and lifting, as 3D offsets and orientations anchored to measured object positions rather than fixed table coordinates or hand-pose deltas, so that waypoints follow rearranged objects while base-frame anchoring keeps them independent of the initial arm posture.
  \item \textbf{Event-bounded execution and episodic memory.}
  Each Python cell chains a complete variable-duration subgoal that halts immediately upon contact stalls, slips, or empty grasps for closed-loop visual re-alignment, paired with a state-versioned episode archive, persistent sandbox variables, and 32k context projection.
\end{enumerate}

To internalize these capabilities into a single open-weight model, we pair closed-loop data curation from official demonstrations and multi-teacher exploration (\S\ref{sec:curation}) with three-stage training (\S\ref{sec:training}).
Continual pre-training builds calibrated spatial priors, recovery-masked supervised fine-tuning (SFT) supervises numeric precision, and recursive improvement alternates guarded online reinforcement learning with SFT on self-generated rollouts.
At deployment, \method operates end-to-end from RGB camera views, proprioceptive states, general skills, and task instructions alone, requiring neither external segmentation models, depth sensors, frozen low-level policies, nor task-specific skills.

We evaluate \method across bimanual manipulation on RoboDojo~\citep{chen2026robodojo} and RoboTwin~2.0~\citep{chen2025robotwin}, single-arm manipulation on LIBERO~\citep{liu2023libero} with out-of-distribution generalization to LIBERO-PRO~\citep{zhou2025liberopro} and LIBERO-Plus~\citep{fei2025liberoplus}, and physical dual-arm deployment on a 14-DoF Tianji Marvin~M6 robot.
Evaluations under official benchmark protocols demonstrate strong performance across all three suites with a 9B backbone: \method-9B reaches 51.3\% on RoboDojo (+12.7 points over the top post-trained VLA), 63.2\% overall (55.6\% zero-shot randomized) on clean-trained RoboTwin~2.0 (+9.6 randomized points over $\pi_{0.5}$ and +22.2 overall over 9B RGB-D harness RL), and 84.4\% across the LIBERO series (+18.2 points over 27B RL-trained PEAR).
Moreover, \method-9B runs at 0.75~s per quantized model call ($>$1,000~tok/s on LIBERO) on a single RTX~5090 and operates on pure-RGB physical hardware without depth sensors, performing contact-probed 28-stroke drawing, occluded memory-ordered manipulation, midair bimanual pen capping, and live human-interactive board play.
Overall, \method establishes an open, self-contained paradigm for generalist embodied models that perceive, reason, and use robots within one set of weights.

\begin{table}[t]
  \centering
  \footnotesize
  \setlength{\tabcolsep}{3.0pt}
  \setlength{\aboverulesep}{0pt}
  \setlength{\belowrulesep}{0pt}
  \renewcommand{\arraystretch}{1.28}
  \newcommand{\thc}[2]{\begin{tabular}[c]{@{}c@{}}\renewcommand{\arraystretch}{1.0}\setlength{\extrarowheight}{0pt}#1\\[-1pt]#2\end{tabular}}
  \newcommand{\stagehdr}[1]{\multicolumn{7}{l}{\rule[-4.5pt]{0pt}{15pt}\itshape\color{RuaMuted}#1}}
  \begin{tabularx}{\linewidth}{l l
    >{\hsize=0.92\hsize\centering\arraybackslash}X
    >{\hsize=0.97\hsize\centering\arraybackslash}X
    >{\hsize=0.99\hsize\centering\arraybackslash}X
    >{\hsize=1.01\hsize\centering\arraybackslash}X
    >{\hsize=1.11\hsize\centering\arraybackslash}X}
    \toprule
    \rule[-10pt]{0pt}{24pt}Paradigm &
    Action Space &
    \thc{Online}{Reasoning} &
    \thc{Metric 3D}{Grounding} &
    \thc{Internal}{Perception} &
    \thc{General}{Skills Only} &
    \thc{Weight}{Internalized} \\
    \midrule
    \stagehdr{Stage 1: Pre-Agentic Embodied Policies (\S\ref{sec:pre-agentic})} \\
    VLA Models~\citep{kim2025openvla,intelligence2025pi05,bjorck2025gr00t} &
      Action chunks & \xmark & \xmark & \cmark & \cmark & \cmark \\
    WAM Policies~\citep{ye2026dreamzero,wei2026xpace,sun2026riemann1} &
      Video + action & \pmark & \xmark & \cmark & \cmark & \cmark \\[3pt]
    \midrule
    \stagehdr{Stage 2: Design-Driven Agent Frameworks (\S\ref{sec:design-driven})} \\
    Policy Orchestration~\citep{ahn2022saycan,shi2025hirobot,zhang2026harnessvla} &
      Policy calls & \cmark & \xmark & \xmark & \pmark & \xmark \\
    Offline Code Synthesis~\citep{huang2026scaling,lu2026aspire,chen2026gap} &
      Offline scripts & \xmark & \cmark & \pmark & \xmark & \xmark \\
    Online RUA Frameworks~\citep{liang2023code,gao2026hexashell,yuan2026democratizing} &
      Interactive code & \cmark & \cmark & \pmark & \pmark & \xmark \\[3pt]
    \midrule
    \stagehdr{Stage 3: Data-Driven Native Agent Models (\S\ref{sec:native-models})} \\
    Direct-Action Models~\citep{lee2025molmoact,guo2026nanoastra,tang2026pear} &
      Atomic actions & \pmark & \xmark & \cmark & \cmark & \cmark \\[3pt]
    \midrule
    \rowcolor{RuaTableHighlight}
    \rule[-5.5pt]{0pt}{16.5pt}\textbf{$\star$ \method (Ours)} &
      \textbf{Interactive code} & \cmarkb & \cmarkb & \cmarkb & \cmarkb & \cmarkb \\
    \bottomrule
  \end{tabularx}
  \caption{%
    \textbf{Comparison across evolutionary stages of embodied intelligence.}
    Symbols denote satisfied (\cmark), partial (\pmark), or unsatisfied (\xmark) at deployment.
    ``Metric 3D Grounding'' denotes explicit calibrated 3D measurement and spatial calculation; ``Internal Perception'' denotes operating without external segmentation models (\eg SAM~3, Molmo2) or frozen low-level policies; ``General Skills Only'' denotes operating solely from task-agnostic calibrated robot primitives and task instructions without per-task compiled scripts or handcrafted task-specific skill recipes; ``Weight Internalized'' denotes end-to-end learning of perception and control within a single model's parameters.%
  }
  \label{tab:taxonomy}
\end{table}

\section{Evolution of Embodied Intelligence}
\label{sec:taxonomy}

Embodied intelligence is progressing from short-horizon action policies toward autonomous agents capable of multi-step planning, metric 3D grounding, and online failure recovery~\citep{isola2026rua}.
Table~\ref{tab:taxonomy} summarizes this evolution across three stages: pre-agentic embodied policies (\S\ref{sec:pre-agentic}), design-driven agent frameworks (\S\ref{sec:design-driven}), and data-driven native agent models (\S\ref{sec:native-models}).

\subsection{Vision-Language-Action and World-Action Models}
\label{sec:pre-agentic}

\paragraph{Vision-Language-Action Models.}
Vision-language-action (VLA) models train end-to-end policies directly on multi-robot demonstration datasets~\citep{oneill2024openx}.
Early approaches fine-tuned vision-language backbones to predict discrete action tokens (\eg RT-2~\citep{brohan2023rt2} and OpenVLA~\citep{kim2025openvla}).
Subsequent methods improved dexterity and inference efficiency through continuous diffusion, flow-matching, or parallel regression action chunks (\eg Octo~\citep{octo2024}, RDT-1B~\citep{liu2024rdt}, $\pi_0$~\citep{black2024pi0}, OpenVLA-OFT~\citep{kim2025openvlaoft}, and $\pi_{0.5}$~\citep{intelligence2025pi05}) and large-scale cross-embodiment training (\eg GR00T~N1~\citep{bjorck2025gr00t}, Gemini Robotics~\citep{team2025geminirobotics,team2025geminirobotics15}, and LingBot-VLA~\citep{wu2026lingbotvla,wu2026lingbotvla2}).
More recently, reinforcement learning post-training has further enhanced real-world reliability using online rollouts and corrective interventions (\eg SimpleVLA-RL~\citep{li2025simplevlarl} and $\pi^{*}_{0.6}$~\citep{intelligence2025pi06}).
Despite fluent motor execution on practiced skills, VLAs face two structural bottlenecks: they map current observations directly to actions without modeling action-conditioned world dynamics, and they depend exclusively on costly action-labeled robot demonstrations rather than abundant unlabeled videos.

\paragraph{World-Action Models.}
These bottlenecks motivated world-action models (WAMs), which couple action generation with future video prediction.
Building on large-scale video world models~\citep{Wang2025WanOA,wang2026matrixgame3,li2026cameraanything}, WAMs acquire physical dynamics priors from unlabeled videos and predict future visual states jointly with robot actions.
Following early video pre-training (\eg GR-2~\citep{cheang2024gr2}) and predictive visual representations (\eg VPP~\citep{hu2024vpp,guo2026videopredictionpolicy2}), recent architectures jointly synthesize future video frames and continuous actions (\eg UVA~\citep{li2025uva}, Cosmos Policy~\citep{kim2026cosmospolicy}, and DreamZero~\citep{ye2026dreamzero}) or integrate value estimation~\citep{gigabrainteam2026gigabrain07}.
Recent unified models (\eg LingBot-VA~\citep{li2026lingbotva,zhang2026lingbotva2}) further scale joint video-action training across heterogeneous human and robot videos, functioning simultaneously as control policies and action-conditioned simulators.
Modeling future dynamics improves cross-embodiment transfer and visual foresight over direct image-to-action mapping.
Nevertheless, both VLAs and WAMs remain short-horizon action policies rather than autonomous agents~\citep{pi2025olympics,isola2026rua}: they map observations to fixed-horizon action chunks or video rollouts, but lack reasoning to compose unseen multi-step tasks, actively acquire missing observations, or diagnose execution anomalies online.

\subsection{Design-Driven Agent Frameworks}
\label{sec:design-driven}

To equip robots with multi-step planning and reasoning, modular agent frameworks adopt a \emph{design-driven} paradigm~\citep{putta2024agentq,qin2025uitars} that surrounds a VLM with manually engineered perception modules, action wrappers, control workflows, and task-specific prompts across three categories.
1)~\textit{Policy orchestration} places a VLM above pre-trained low-level policies to decompose instructions into subtasks and retry failed stages~\citep{ahn2022saycan,huang2022inner,shi2025hirobot,zhang2026harnessvla,li2026roboclaw,lei2026vlastools,wang2026embodiedskills}, yet cannot directly govern spatial motion when underlying policies fail on unseen objects or embodiments~\citep{hu2026whatmatters}.
2)~\textit{Offline code synthesis} conducts iterative simulation rollouts prior to deployment to compile task-specific control scripts or execution graphs~\citep{huang2026scaling,lu2026aspire,chen2026gap,shen2026embodiedswe}, incurring per-task search overhead while leaving static scripts unable to adapt to online contact anomalies.
3)~\textit{Online robot-use frameworks} retain the VLM inside the deployment loop~\citep{liang2023code,huang2023voxposer,huang2024rekep,isola2026rua}, either pairing it with external segmenters~\citep{carion2026sam3,clark2026molmo2} and handcrafted skill libraries~\citep{gao2026hexashell,si2026fewer,li2026roboharnessk1,fan2026captain,liu2026guava,fu2026capx,li2026roboharnessrl} or connecting it directly to RGB views and robot APIs~\citep{chu2026openrua,tan2026forca,li2026embodiedevo,yuan2026democratizing}; the latter rely heavily on proprietary frontier models~\citep{openai2026astra,anthropic2026fable,google2026gemini4carbon} and degrade sharply on open-weight backbones~\citep{lyu2026codeactionbench,zhang2026unexpected}.

Across all three categories, engineering external scaffolding around a VLM rather than internalizing physical agency into model weights introduces three fundamental limitations.
1)~\textit{Extensive manual effort}: adapting to new tasks, camera configurations, or embodiments requires redesigning wrappers, tuning perception pipelines, or authoring task-specific skills~\citep{gao2026hexashell,lu2026aspire}.
2)~\textit{Compounding cross-module errors}: separately designed perception, planning, and control modules cannot be optimized jointly end-to-end, causing localization errors or execution failures to propagate across stages~\citep{hu2026whatmatters,li2026roboharnessk1}.
3)~\textit{Non-scalable model parameters}: spatial grounding and manipulation skills reside in external segmenters, static scripts, or prompts rather than improving the underlying model as interaction data grows~\citep{fan2026captain,li2026roboharnessrl,yuan2026democratizing}.

\subsection{Data-Driven Agent Models}
\label{sec:native-models}

In contrast to design-driven frameworks that rely on external perception or control modules, \emph{data-driven} approaches optimize a single VLM end-to-end over interaction trajectories and physical feedback~\citep{putta2024agentq,qin2025uitars}, internalizing perception, reasoning, and control into model parameters that scale directly with data.
This mirrors the shift in digital agents from prompt-engineered frameworks around frozen models to natively trained GUI agents that learn perception, reasoning, and action from interaction data~\citep{qin2025uitars}.
Depending on how physical interaction is formulated, data-driven models divide into two paradigms.

\paragraph{Direct-Action Models.}
The first paradigm removes external perception and skill modules, training one VLM to emit low-level commands through rigid action interfaces.
Specifically, MolmoAct~\citep{lee2025molmoact} predicts 2D image-space traces before action chunks, nanoAstra~\citep{guo2026nanoastra} fine-tunes on demonstrations to output fixed relative motion primitives without thinking traces, and PEAR~\citep{tang2026pear} applies simulation RL to emit one end-effector pose delta per reasoning round.
Confining control to uncalibrated step-level formats, however, induces two structural bottlenecks.
First, fixed step-level interfaces preclude active 3D measurement and geometric calculation, forcing 2D-to-3D motion estimation where 2D traces leave depth underspecified~\citep{lee2025molmoact} and relative primitives accumulate spatial drift under constrained 3D geometry~\citep{guo2026nanoastra}.\footnote{Trained on over 5,300 hours of real demonstrations, nanoAstra reaches 17.8\% zero-shot success on RoboTwin~2.0~\citep{guo2026nanoastra} and 4.75\% (19/400 episodes) across 8 evaluated RoboDojo tasks.}
Second, step-level execution trades off online reasoning against horizon length: omitting thinking forfeits online anomaly diagnosis~\citep{guo2026nanoastra}, whereas reasoning at every pose increment fragments motion, exhausts context windows, and impedes sparse-reward exploration~\citep{tang2026pear}.\footnote{Under sparse rewards, PEAR trains on 2 of 42 RoboDojo tasks and averages 5.50\% across the full benchmark, where 68.5\% of episodes exhaust its 256k context~\citep{tang2026pear}; lowering reasoning effort on LIBERO reduces success from 74.4\% to 21.9\%.}

\paragraph{Native Robot-Use Agent Models.}
The second paradigm, instantiated by \textbf{\method}, keeps the interface of online
robot-use frameworks (interactive code over calibrated primitives) but internalizes
perception, planning, and recovery into a single open-weight VLM, as direct-action
models do.
Unlike direct-action models, it grounds motion in measured 3D anchors and executes
contact-guarded multi-step subgoals per turn rather than single step-level commands,
thereby satisfying all deployment criteria in Table~\ref{tab:taxonomy}
(\S\ref{sec:framework}).
Code is a natural interface for this combination: loops, conditionals, and persistent variables let a single turn express a guarded multi-step subgoal, while the program remains plain text that the VLM can be trained on directly; the same interface also carries over unchanged from simulation benchmarks to the physical Marvin~M6 robot (\S\ref{sec:exp-real}).

\clearpage
\begin{figure}[t]
  \centering
  \includegraphics[width=\linewidth]{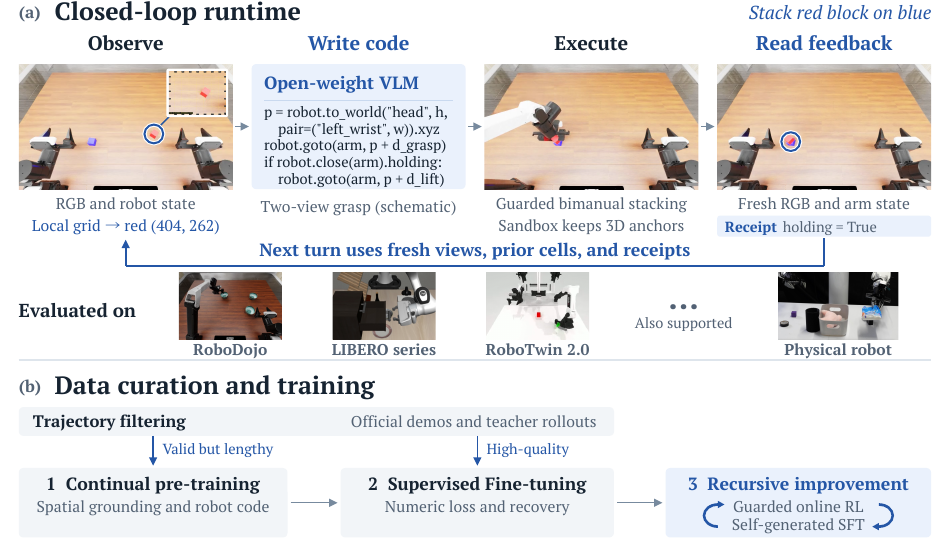}
  \caption{%
    \textbf{Overview of \method.}
    \textbf{(a) Closed-loop runtime (\S\ref{sec:overview}--\ref{sec:native-rua}):} the example Python cell triangulates a 3D anchor from matching head and wrist pixels, sets grasp and lift waypoints relative to that anchor, and lifts only after confirming the grasp. Guarded execution returns fresh RGB views and a receipt for the next turn.
    \textbf{(b) Data curation and training (\S\ref{sec:curation}--\ref{sec:training}):} curated trajectories feed continual pre-training, supervised fine-tuning, and recursive improvement that alternates guarded online RL with SFT on self-generated rollouts.%
  }
  \label{fig:framework}
\end{figure}

\section{\texorpdfstring{\method}{Native-RUA}}
\label{sec:framework}

We present \textbf{\method}, a native robot-use agent model that unifies calibrated 3D grounding, online reasoning, and closed-loop control within a single open-weight VLM.
Sections~\ref{sec:overview}--\ref{sec:native-rua} describe its runtime and design, and Sections~\ref{sec:curation}--\ref{sec:training} its data curation and training.

\subsection{Overview and Formulation}
\label{sec:overview}

Figure~\ref{fig:framework}(a) overviews the runtime of \method, which separates model reasoning from environment internals (Appendix~\ref{app:runtime}).
Under fixed turn, time, and step budgets, the open-weight VLM outputs either an executable Python cell or a termination call.
Each cell runs in an isolated persistent sandbox that retains computed 3D anchors and variables across turns without accessing private simulator states or task evaluators.
All robot calls pass through a thin pluggable session adapter to robots across simulation benchmarks~\citep{chen2026robodojo,chen2025robotwin,liu2023libero,zhou2025liberopro,fei2025liberoplus} and physical robot hardware (\S\ref{sec:exp-real}), supporting single-arm and bimanual manipulators.

\paragraph{Robot Primitives.}
To unify control across these embodiments, the sandbox exposes minimal calibrated robot primitives $\mathcal{P}_{\mathrm{gen}}$ serving as general, task-agnostic skills for all robot calls.
Unlike modular frameworks, $\mathcal{P}_{\mathrm{gen}}$ excludes depth maps, external segmenters~\citep{carion2026sam3}, and per-task skill libraries~\citep{gao2026hexashell,fan2026captain}.
It provides only base-frame conventions and three shared capability groups:
1)~\textit{view and state readout} for live multi-view RGB images (with optional 2D pixel grids or zoom crops) and arm, gripper, and base states;
2)~\textit{calibrated 3D geometry} for camera parameters and 2D-to-3D projection; and
3)~\textit{guarded motion control} for target or relative poses, reachability checks, contact or slip stops, and gripper or base actions.
Visual recognition, spatial planning, and recovery must therefore be learned in the VLM weights across turns.

\paragraph{Closed-Loop Formulation.}
We model each episode as a $K$-turn closed loop ($K$ is typically $2$--$10$).
At turn $k$, conditioned on bounded context $h_k$ comprising task instruction $\mathcal{T}$, robot primitives $\mathcal{P}_{\mathrm{gen}}$, recent RGB views, robot states, and past code and execution receipts, a VLM parameterized by weights $\theta$ generates brief reasoning $z_k$ and Python cell $c_k$ via $(z_k, c_k) \sim \pi_\theta(z_k, c_k \mid h_k)$.
Simulation physics pauses ($0$ steps) during reasoning and read-only queries, whereas motion calls advance physics steps until sub-motions converge, the task finishes, or a contact stall or slip aborts the remainder of $c_k$.
The session adapter then returns updated RGB views, robot states, and a structured execution receipt $\mathcal{R}_k$ reporting reached poses, contact or holding status, and remaining step budgets.
To keep $h_{k+1}$ within 32k tokens, the runtime slides the RGB window, appends $(c_k, \mathcal{R}_k)$, and omits past reasoning traces $z_{1:k}$, while computed 3D anchors persist inside the sandbox.

\subsection{Native Robot-Use Agent}
\label{sec:native-rua}

\paragraph{Design Principle.}
A commanded end-effector waypoint conflates three kinds of information:
\emph{which} pixels belong to the target (semantic and appearance-dependent),
\emph{where} those pixels lie in metric 3D (fully determined by calibrated projection), and
\emph{how} to move relative to the object (task-specific but layout-independent).
Direct image-to-action policies regress all three jointly, so camera geometry and
training placements are absorbed into weights and resurface as viewpoint drift and
layout memorization~\citep{lee2025molmoact,kim2025openvla,intelligence2025pi05,fei2025liberoplus,zhou2025liberopro};
hardcoded color thresholds replace semantic recognition with a brittle
rule~\citep{zhou2025liberopro};
and accumulated hand-pose deltas tie every target to the initial arm
configuration~\citep{guo2026nanoastra,tang2026pear}.
\method learns only the first and third components and computes the second
analytically (Eqs.~\eqref{eq:geometric-grounding}--\eqref{eq:referenced-control}).
Time admits an analogous decomposition: interaction alternates between free-space
motion, which feedback control executes without deliberation, and contact events,
where outcomes become uncertain and new information arrives.
Querying a policy at a fixed rate either misses events inside an open-loop
chunk~\citep{black2024pi0,tan2026forca} or spends context on uninformative
steps~\citep{tang2026pear,li2026roboharnessrl};
\method instead aligns decision points with events, so the number of model calls
scales with the number of contact phases rather than control steps.
The rest of this section instantiates both decompositions and the memory that links them.

\paragraph{Factorized 3D Spatial Grounding.}
Concretely, operating from pure RGB views without depth sensors or external
segmenters, the VLM visually identifies target objects in the 2D image plane across
calibrated views $v \in \{1, \dots, V\}$ and extracts 2D pixel keypoints $(u_v, v_v)$
and in-plane grasp angle $\hat{\psi}_k$, either by pointing on coordinate-gridded RGB
views under appearance and noise shifts or by running local centroid and contour
extraction on raw RGB arrays.\footnote{Grid labels on rendered grids or zoomed crops keep full-image pixel indices, so points map directly to camera intrinsics without rescaling; Python array inspection computes local moments around visually identified regions rather than scene-wide color thresholds (Appendix~\ref{app:spatial-moments}).}
In 3D space, calibrated camera parameters back-project each 2D keypoint from camera optical center $\mathbf{o}_v \in \mathbb{R}^3$ along a unit viewing ray $\mathbf{d}_v \in \mathbb{R}^3$.\footnote{Given intrinsics $K_v$, camera-to-base rotation $R_v$, and optical center $\mathbf{o}_v$, homogeneous pixel $\tilde{\mathbf{u}}_v = [u_v, v_v, 1]^\top$ maps to $\mathbf{d}_v = R_v K_v^{-1}\tilde{\mathbf{u}}_v / \lVert R_v K_v^{-1}\tilde{\mathbf{u}}_v \rVert_2$; since $\mathbf{I}_3 - \mathbf{d}_v\mathbf{d}_v^\top$ projects onto the plane perpendicular to $\mathbf{d}_v$, each term in Eq.~\eqref{eq:geometric-grounding} is the squared distance from $\mathbf{p}$ to ray $v$.}
Across $V \ge 2$ views (\eg overhead and wrist cameras), the 3D object position $\hat{\mathbf{p}}_k \in \mathbb{R}^3$ closest to all viewing rays is obtained directly in closed form without iterative optimization:
\begin{equation}
  \hat{\mathbf{p}}_k
  = \left(\sum_{v=1}^{V} \mathbf{P}_v\right)^{\!-1}
    \sum_{v=1}^{V} \mathbf{P}_v \mathbf{o}_v,
  \qquad
  \mathbf{P}_v = \mathbf{I}_3 - \mathbf{d}_v\mathbf{d}_v^\top,
  \label{eq:geometric-grounding}
\end{equation}
while single-view ray-plane intersection $\hat{\mathbf{p}}_k = \mathbf{o}_v + \frac{z_0 - o_{v,z}}{d_{v,z}}\mathbf{d}_v$ directly resolves targets resting on a support surface of known height $z_0$, and 3D-to-2D reprojection verifies pixel alignment across views before motion (derivation in Appendix~\ref{app:geometry}).
An anchor is accepted only if the viewing rays have sufficient parallax, the point lies in front of every camera, and its reprojection stays within 3\,px in all views; otherwise the primitive returns a diagnostic that prompts the VLM to re-inspect or acquire an unoccluded wrist view (Appendix~\ref{app:triangulation}).
Pairing 3D object position $\hat{\mathbf{p}}_k$ with in-plane grasp angle $\hat{\psi}_k$ provides an explicit metric 3D object anchor in the robot base frame without forcing network weights to invert camera projection.

\paragraph{Object-Relative 3D Trajectory Modeling.}
With the metric 3D anchor $(\hat{\mathbf{p}}_k, \hat{\psi}_k)$ established in the base frame, how robot motion is parameterized determines whether learned skills generalize beyond training scenes.
Conventional approaches lack explicit 3D object anchors, either predicting unreferenced workspace poses and image-conditioned action chunks or accumulating hand-pose deltas from the starting arm posture.\footnote{Commanding fixed workspace coordinates (Figure~\ref{fig:ablation-trajectory}) or mapping 2D views directly to action chunks (\eg OpenVLA~\citep{kim2025openvla} and $\pi_{0.5}$~\citep{intelligence2025pi05}; $\pi_{0.5}$ falls from $96.9\%$ to $20.8\%$ on LIBERO-PRO \texttt{Swap}~\citep{zhou2025liberopro}) ties learned trajectories to training placements, whereas accumulating hand-pose deltas $\mathbf{p}_{t+1} = \mathbf{p}_t + \Delta \mathbf{a}_t$ (\eg direct-action models~\citep{guo2026nanoastra,tang2026pear}) ties $\mathbf{p}_t = \mathbf{p}_1 + \sum_{j < t} \Delta \mathbf{a}_j$ to the initial hand position (\eg PEAR falls from $74.4\%$ to $37.9\%$ on LIBERO-Plus \texttt{Robot}~\citep{fei2025liberoplus,tang2026pear}).}
Instead, each generated Python cell parameterizes a multi-step manipulation motion, such as hovering above a target, descending to grasp, and lifting, as $M_k$ local 3D offsets $\{\Delta \mathbf{p}_{k,m}\}_{m=1}^{M_k}$ anchored to $\hat{\mathbf{p}}_k$:
\begin{equation}
  \mathbf{p}_{k,m} = \hat{\mathbf{p}}_k + \Delta \mathbf{p}_{k,m} \in \mathbb{R}^3,
  \qquad m = 1, \dots, M_k,
  \label{eq:referenced-control}
\end{equation}
paired with gripper orientations aligned to $\hat{\psi}_k$, where $\mathbf{p}_{k,m}$ denotes the commanded grasp position in the robot base frame.
When lateral offsets should turn with the object, the cell applies them in the object frame as $R_z(\hat{\psi}_k)\,\Delta \mathbf{p}_{k,m}$ (Appendix~\ref{app:equivariance}).
Much as relative positional encoding frees sequence transformers from fixed coordinate grids, Eq.~\eqref{eq:referenced-control} factorizes physical trajectories into episode-specific extrinsic placement $(\hat{\mathbf{p}}_k, \hat{\psi}_k)$, resolved online by calibrated geometry, and task-intrinsic affordance offsets $\{\Delta \mathbf{p}_{k,m}\}_{m=1}^{M_k}$, learned in VLM weights.
Given consistent 2D localization on visible, reachable targets, base-frame 3D anchoring avoids step-delta drift across initial robot postures while object-relative offsets endow commanded waypoints with translation equivariance under object shifts (Appendix~\ref{app:equivariance}), allowing the model to focus on reusable object-centric priors rather than scene coordinates.
Binding the same relative offsets to different measured anchors (\eg picking at $\hat{\mathbf{p}}_{\mathrm{src}}$ and placing at $\hat{\mathbf{p}}_{\mathrm{dst}}$) further lets one learned skill compose across rearranged layouts and multi-object tasks.

\paragraph{Event-Bounded Temporal Execution.}
While Eq.~\eqref{eq:referenced-control} defines the spatial waypoints of a subgoal, executing them one step per turn would fragment motion, whereas running them as a blind open-loop chunk would ignore mid-motion failures.\footnote{Per-step control is costly: PEAR~\citep{tang2026pear} reaches only $53.2\%$ on \texttt{LIBERO-Long} with per-step reasoning, and RoboHarness-RL~\citep{li2026roboharnessrl}, which issues one tool call per turn, averages $25.1$ model calls per solved episode with thinking disabled ($42.0\%$ on the 200-episode \texttt{Task}+\texttt{Swap} subset of \texttt{LIBERO-PRO Long}). Conversely, open-loop action chunks~\citep{black2024pi0,intelligence2025pi05} and unguarded scripts~\citep{liang2023code,tan2026forca} execute fixed horizons without mid-motion contact or grasp checks, continuing toward placement targets after collisions or missed grasps.}
Instead, each Python cell chains a complete variable-duration subgoal (\eg hovering, descending, closing the gripper, checking grasp status, and lifting) within a single turn, while guarded primitives align turn boundaries with physical events.
Motion calls run until all $M_k$ waypoints converge, and an unexpected contact stall or object slip aborts the rest of the cell.
Likewise, checking gripper holding status right after closing catches empty grasps on the spot rather than moving empty-handed to the destination.
For intentional contact, such as pressing a button or seating an insert, the cell sets a contact-expected flag that disables the early abort while keeping safety force limits (Appendix~\ref{app:equivariance}).
Reasoning is thus triggered only at subgoal transitions and physical anomalies, compressing hundreds of low-level motor steps into a few closed-loop turns (\eg averaging $4.6$ turns per curated LIBERO episode).

\paragraph{Episodic Memory and Spatiotemporal Coupling.}
Across multiple turns, naively appending all historical images, thinking traces, and code outputs overflows the context window~\citep{tang2026pear} and risks mistaking pre-motion observations for the updated scene~\citep{lyu2026codeactionbench}.
\method addresses both issues through three complementary state mechanisms (Appendix~\ref{app:context}).
1)~\textit{Persistent sandbox variables} retain computed 3D coordinates in exact floating-point form across turns, keeping static targets (\eg a destination plate or drawer) directly usable even when later occluded by the arm.
2)~\textit{State-versioned episode archiving} tags every observation and 3D estimate with the physical state version, automatically marking earlier perceptual records stale after any scene-changing motion to prevent reusing outdated poses for moved objects.
3)~\textit{Bounded context projection} caps model input at 32k tokens by retaining pinned start views and recent deduplicated images, omitting past thinking traces, and condensing older turns into a brief execution ledger.
These mechanisms make the coupling between space and time explicit.
A measured anchor is a belief about the scene that stays valid only until a physical
event changes it, and events are exactly when control returns to the model.
Events therefore serve two roles: each scene-changing motion advances the state
version and marks anchors of affected objects stale~\citep{lyu2026codeactionbench},
while its receipt $\mathcal{R}_k$ indicates which object to re-measure; anchors of
untouched objects persist as exact variables, even under occlusion.
In short, space determines what is worth remembering across turns, and time
determines when it must be refreshed.

\paragraph{Summary.}
\method assigns each part of manipulation to the component that solves it most
reliably: the VLM learns what must be learned (semantic localization,
object-relative offsets, and when to recover), calibrated geometry computes what is
already known, and guarded primitives return control at physical events.
Given correct 2D localization, invariance to camera pose, object placement, and
initial posture is therefore enforced by construction rather than learned from data,
concentrating training on reusable manipulation skills (\S\ref{sec:ablations}).

\clearpage
\subsection{Data Curation}
\label{sec:curation}

We curate closed-loop robot trajectories strictly within each benchmark's official training protocol from two complementary sources.
1)~\textit{Official demonstration-to-code conversion} directly converts official training demonstrations (\eg RoboDojo~\citep{chen2026robodojo}, RoboTwin~2.0~\citep{chen2025robotwin}, and LIBERO~\citep{liu2023libero}) without domain randomization, segmenting trajectories into subgoals, estimating 3D anchors online (Eq.~\eqref{eq:geometric-grounding}), and compiling replay-verified Python cells (Eq.~\eqref{eq:referenced-control}).
2)~\textit{Multi-teacher exploration} collects multi-turn pure-RGB rollouts across DeepSeek-V4.1-Flash~\citep{deepseek2026v41flash}, GPT-6.2~\citep{openai2026gpt62}, and Gemini~4 Carbon~\citep{google2026gemini4carbon} for active viewing and recovery within each benchmark's training protocol (only LIBERO exploration adds procedural perturbations on standard assets; \S\ref{sec:eval-protocol}).
Automated quality gates strip sampling hints, discard syntax errors, and mask anomalous turns to supervise only valid progress and subsequent recovery (details in Appendix~\ref{app:quality-gates}).

\subsection{Model Training}
\label{sec:training}

Starting from an open-weight VLM, we internalize the spatial grounding, trajectory synthesis, and closed-loop recovery mechanisms of Section~\ref{sec:native-rua} into model weights $\theta$ across three progressive stages (Figure~\ref{fig:framework}b).

\paragraph{Stage 1: Continual Pre-Training (CPT).}
Off-the-shelf VLMs lack fine-grained pixel readout and calibrated 3D camera-to-robot priors.
We therefore perform continual pre-training on multimodal spatial reasoning data paired with cross-benchmark robot code, aligning 2D coordinate-grid localization with calibrated 3D projection (Eq.~\eqref{eq:geometric-grounding}) and robot primitive syntax prior to closed-loop fine-tuning.

\paragraph{Stage 2: Supervised Fine-Tuning (SFT).}
We next fine-tune the visual projector and language backbone (keeping the Vision Transformer (ViT) encoder frozen) on our initial curated trajectory pool $\mathcal{D}_{\mathrm{SFT}}^{(0)}$ (\S\ref{sec:curation}).
Generated code cells emit numeric literals as digit tokens, such as 2D pixel keypoints $(u_v, v_v)$ and metric 3D offsets $\Delta \mathbf{p}_{k,m}$, yet standard one-hot cross-entropy ignores ordinal proximity across digit tokens.\footnote{Under one-hot cross-entropy $-\log p_\theta(v_t^\star)$, every non-target digit receives zero weight regardless of proximity; for instance, when the target digit is $5$, assigning probability mass to $4$ incurs the same loss as assigning it to $9$.}
To regularize per-digit ordinal proximity alongside closed-loop recovery, we combine recovery-masked cross-entropy (which anchors place value and syntax) with a digit-level 1D Wasserstein-1 number token loss~\citep{zausinger2025regress}:\footnote{$m_k \in \{0, 1\}$ masks anomalous turns, $\gamma_{\mathrm{r}} \in (0, 1]$ weights reasoning relative to code tokens (Appendix~\ref{app:masking}), $\mathcal{V}_{\mathrm{num}} = \{v_1 < \dots < v_D\}$ is the set of single-digit tokens ($0$--$9$), and $\tilde{p}_{\theta,t}(v_d)$ is the model probability renormalized over $\mathcal{V}_{\mathrm{num}}$ at digit position $t \in \mathcal{N}(\tau)$ with ground truth $v_t^\star$ (derivation in Appendix~\ref{app:wasserstein}).}
\begin{equation}
  \mathcal{L}_{\mathrm{SFT}}(\theta)
  = -\mathbb{E}_{\tau}
    \sum_{k=1}^{K} m_k \big[\gamma_{\mathrm{r}}\log \pi_\theta(z_k \mid h_k) + \log \pi_\theta(c_k \mid h_k, z_k)\big]
    + \lambda_{\mathrm{num}}\,\mathbb{E}_{\tau,\, t}
      \sum_{d=1}^{D} \tilde{p}_{\theta,t}(v_d)\,|v_d - v_t^\star|.
  \label{eq:sft-main}
\end{equation}

\paragraph{Stage 3: Recursive Improvement.}
Rather than running SFT and reinforcement learning (RL) once in isolation, we improve the Stage~2 model ($\pi_{\mathrm{ref}}^{(1)}$) over $R$ rounds by alternating online Group Relative Policy Optimization (GRPO)~\citep{shao2024deepseekmath,guo2025deepseek,liu2025drgrpo} with SFT on self-generated trajectories.
In round $r \in \{1, \dots, R\}$, rolling out the current model on training layouts collects groups of $G$ multi-turn trajectories $\{\tau_i\}_{i=1}^G \sim \pi_{\mathrm{rollout}}$, retaining mixed pass-and-fail groups~\citep{yu2025dapo} to learn long-horizon planning and online recovery (\eg re-grasping after slips).
Unlike modular RL methods that train low-rank adapters over external perception and grasp tools with reasoning disabled~\citep{li2026roboharnessrl}, we update the full visual projector and language backbone:
\begin{equation}
  \mathcal{J}_{\mathrm{RL}}(\theta)
  = \mathbb{E}_{(s_0, \mathcal{T}),\, \{\tau_i\}_{i=1}^{G} \sim \pi_{\mathrm{rollout}}}
    \left[
      \frac{1}{G} \sum_{i=1}^{G} \frac{1}{L_i} \sum_{k=1}^{K_i}
      \mathcal{L}_{\mathrm{clip}}\!\big(\theta;\, y_{i,k}, \tilde{A}_{i,k}\big)
    \right]
    - \beta\, D_{\mathrm{KL}}\!\big(\pi_\theta \,\|\, \pi_{\mathrm{ref}}^{(r)}\big)
    - \lambda_{\mathrm{anc}}\,\mathcal{L}_{\mathrm{SFT}}(\theta),
  \label{eq:multiturn-rl}
\end{equation}
where $y_{i,k} = (z_{i,k}, c_{i,k})$ is the turn-$k$ output, $L_i$ is the total output length across $K_i$ turns, and $\mathcal{L}_{\mathrm{clip}}$ is the asymmetric clipped policy-gradient objective~\citep{schulman2017proximal,ye2020mastering,yu2025dapo,liu2026agenticroborl} (Appendix~\ref{app:online-rl}).
Since failed runs often localize 3D targets accurately before later contact failures, turn advantage $\tilde{A}_{i,k}$ exempts early observation turns from negative penalties and caps negative-to-positive ratios, alongside KL regularization toward $\pi_{\mathrm{ref}}^{(r)}$ and SFT anchoring to prevent forgetting.
Newly solved, error-free concise rollouts are added to $\mathcal{D}_{\mathrm{SFT}}^{(r)}$ and trained via Eq.~\eqref{eq:sft-main} to obtain the next reference model $\pi_{\mathrm{ref}}^{(r+1)}$.
Alternating both phases combines their strengths: RL discovers new solutions and recovery behaviors beyond offline data, while SFT stabilizes them into weights (Appendix~\ref{app:online-rl}).

\clearpage
\section{Experiments}
\label{sec:experiments}

\subsection{Setup}
\label{sec:eval-protocol}

\paragraph{Benchmarks and Protocol.}
To ensure fair comparison with prior literature, each simulation suite strictly follows its established community training and evaluation convention (full split details in Appendix~\ref{app:benchmark-protocols}):
1)~\textit{RoboDojo}~\citep{chen2026robodojo} comprises 42 bimanual tasks across five capability dimensions (precision, long-horizon, generalization, open-ended instruction following, and memory); all demonstration conversion, teacher exploration, and Stage~3 rollouts run strictly on its dedicated training layout pool without scene or visual domain randomization, and evaluation follows the official 6,300-episode protocol across 3 held-out seeds (50 episodes per task per seed, with 25 standard and 25 randomized episodes on the 12 generalization tasks).
2)~\textit{RoboTwin~2.0}~\citep{chen2025robotwin} spans 50 bimanual tasks under the official \texttt{clean2clean} and \texttt{clean2random} convention; all demonstration conversion, teacher exploration, and Stage~3 rollouts operate \emph{exclusively} on clean tabletop scenes ($\text{seed} < 100000$) with zero scene or visual domain randomization, and evaluation tests 100 held-out seeds per task under both clean and randomized conditions (5,000 clean and 5,000 randomized episodes, 10,000 in total at $\text{seed} \ge 100000$).
3)~\textit{LIBERO Series}~\citep{liu2023libero,zhou2025liberopro,fei2025liberoplus} follows the established 2,000-episode evaluation convention across all 40 single-arm standard LIBERO tasks (50 official episodes per task) alongside out-of-distribution generalization to held-out four-axis LIBERO-PRO (7,900 episodes over 158 task variants: altered task, swapped positions, reworded instruction, and restyled objects) and seven-axis LIBERO-Plus (10,030 episodes: camera, lighting, background, sensor noise, instruction wording, layout, and robot initial state).
Official demonstration conversion uses unperturbed LIBERO demonstrations, while LIBERO's online teacher and Stage~3 exploration applies self-contained procedural perturbations on standard LIBERO assets without accessing any official LIBERO-PRO or LIBERO-Plus splits.
We also validate physical dual-arm execution on a Tianji Marvin~M6 robot (\S\ref{sec:exp-real}).
Across all evaluations, depth streams, external perception or grasp modules (\eg SAM~3~\citep{carion2026sam3}), per-task skills, and oracle checks are disabled under a 32k context limit and official step budgets.

\paragraph{Implementation Details.}
We instantiate \method with Qwen3.5-9B~\citep{qwen3_5} across all three simulation benchmarks (RoboDojo, RoboTwin~2.0, and LIBERO) as well as physical robot deployment.
Across all three training stages and evaluation runs, we use \texttt{bfloat16} precision with a 32k context length, freezing the ViT vision encoder throughout and updating only the visual projector and language backbone.
All per-benchmark models initialize from one shared epoch of Stage~1 continual pre-training over cross-benchmark robot code trajectories co-trained with 127k embodied-relevant general visual question answering (VQA) samples~\citep{zhang2026bee,zhang2026honeydatav2}, followed by Stage~2--3 post-training on each benchmark's training split.
Stage~2 fine-tunes the model on curated pure-RGB closed-loop trajectories with cosine learning rates of $7\times 10^{-6}$--$1.5\times 10^{-5}$, reasoning-token weights $\gamma_{\mathrm{r}} \in [0.45, 0.60]$, and numerical loss weights $\lambda_{\mathrm{num}} \in [0.25, 0.30]$.
Stage~3 performs recursive improvement via multi-turn online GRPO ($G \in \{6, 8\}$, learning rates $1.0\times 10^{-6}$--$1.2\times 10^{-6}$, KL weight $\beta \in [0.0, 0.06]$, and anchor weight $\lambda_{\mathrm{anc}} \in [0.20, 0.30]$), exempting early observation and verified pre-grasp turns from negative penalties, capping negative-to-positive advantages ($0.18$--$0.45$ on RoboDojo and RoboTwin~2.0) or skipping negative gradients on LIBERO's procedurally perturbed rollouts, and alternating with SFT consolidation on concise winning rollouts.
At evaluation, checkpoints are served via \texttt{vLLM} with explicit thinking enabled, using greedy decoding ($T = 0.0$) on RoboDojo and RoboTwin~2.0 and official sampling ($T = 1.0$) on LIBERO.
See Appendix~\ref{app:exp-details} for per-benchmark hyperparameters.

\begin{table}[t]
  \centering
  \footnotesize
  \renewcommand{\ruabest}[1]{\leavevmode{\bfseries\color{RuaInk}#1}}
  \setlength{\tabcolsep}{3.0pt}
  \setlength{\aboverulesep}{0pt}
  \setlength{\belowrulesep}{0pt}
  \renewcommand{\arraystretch}{1.18}
  \newcommand{\thv}[1]{$\vcenter{\hbox{\ruath{#1\strut}}}$}
  \newcommand{\grphdr}[1]{\multicolumn{8}{l}{\rule[-3.0pt]{0pt}{12.5pt}\itshape\color{RuaMuted}#1}}
  \begin{tabularx}{\linewidth}{l *{5}{>{\hsize=0.80\hsize\centering\arraybackslash}X} *{2}{>{\hsize=1.50\hsize\centering\arraybackslash}X}}
    \toprule
    \rule{0pt}{12pt}\multirow{2}{*}[-2pt]{\thv{Method}} &
    \multicolumn{5}{c}{\ruath{Capability Dimensions (SR, \%)}} &
    \multicolumn{2}{c}{\ruath{Aggregate (SR \% / Score)}} \\
    \cmidrule(lr){2-6} \cmidrule(lr){7-8}
    & \ruath{Gen.} & \ruath{Prec.} & \ruath{Long} & \ruath{Mem.} & \ruath{Open} & \ruath{w/o Open} & \ruath{All 5-Dim} \\[2.5pt]
    \midrule
    \grphdr{Vision-Language-Action (VLA) Models (\S\ref{sec:pre-agentic})} \\
    $\pi_{0.5}$ (3B)~\citep{intelligence2025pi05} & 8.2 & 5.5 & 14.7 & 4.6 & 1.7 & 8.2 / 13.8 & 6.9 / 11.4 \\
    DM0.5 (4.7B)~\citep{zhang2026unexpected} & 11.0 & 16.8 & 19.5 & 47.4 & 2.1 & 23.7 / 30.5 & 19.3 / 24.9 \\
    WALL-OSS-1.0-lite (4B)~\citep{robodojo2026leaderboard} & 37.9 & 29.1 & 32.3 & 56.0 & 19.6 & 38.8 / 48.0 & 35.0 / 42.6 \\
    Era0 (5B)~\citep{robodojo2026leaderboard} & \ruabest{41.7} & 36.1 & 39.7 & 56.3 & 19.2 & 43.4 / 49.8 & 38.6 / 43.8 \\[2.0pt]
    \midrule
    \grphdr{World-Action Model (WAM) Policies (\S\ref{sec:pre-agentic})} \\
    SANA-Robot (4.5B)~\citep{zhao2026sanarobot} & 21.1 & 28.7 & 28.8 & 52.3 & 4.6 & 32.7 / 41.6 & 27.1 / 34.3 \\
    VPP2 (14B)~\citep{guo2026videopredictionpolicy2} & 29.5 & 35.2 & 37.0 & 55.6 & 4.1 & 39.3 / 47.9 & 32.3 / 39.3 \\
    Motubrain 2.0 (20B)~\citep{robodojo2026leaderboard} & 39.2 & 35.8 & 35.8 & 52.9 & 5.9 & 40.9 / 50.0 & 33.9 / 41.3 \\
    WorldScape Policy 2.5~\citep{robodojo2026leaderboard} & 36.4 & 36.0 & 27.8 & 62.2 & 17.8 & 40.6 / 48.6 & 36.1 / 42.5 \\
    Logic-S0.5~\citep{robodojo2026leaderboard} & 39.3 & 37.3 & 44.9 & 67.0 & 23.2 & 47.2 / 54.5 & 42.4 / 48.4 \\[2.0pt]
    \midrule
    \grphdr{Design-Driven Agent Frameworks: Proprietary Frontier VLMs (\S\ref{sec:design-driven})} \\
    GPT-6 Astra (\texttt{RoboProbe})~\citep{zhang2026unexpected} & 30.5 & 4.0 & 8.3 & 38.7 & 31.0 & 20.4 / 27.6 & 22.5 / 29.0 \\
    GPT-6 Astra (\texttt{uni-robot-agent})$^\dagger$~\citep{yuan2026democratizing} & 31.9 & 20.8 & 39.6 & \ruabest{80.6} & \ruabest{60.4} & 43.2 / 49.2 & 46.7 / 51.9 \\[2.0pt]
    \midrule
    \grphdr{Design-Driven Agent Frameworks: Open-Weight VLMs, Zero-Shot (\S\ref{sec:design-driven})} \\
    Qwen3.8-Flash-Next (\texttt{GAP-Hybrid})$^\dagger$~\citep{yuan2026democratizing} & 13.9 & 8.3 & 18.8 & 16.7 & 22.9 & 14.4 / 20.3 & 16.1 / 21.0 \\
    Qwen3.8-Flash-Next (\texttt{uni-robot-agent})$^\dagger$~\citep{yuan2026democratizing} & 18.1 & 2.1 & 6.3 & 52.8 & 45.8 & 19.8 / 27.6 & 25.0 / 31.4 \\
    DeepSeek-V4.1-Flash (Our Interface)~\citep{deepseek2026v41flash} & 16.3 & 6.7 & 12.6 & 50.0 & 39.6 & 21.4 / 28.6 & 25.0 / 31.3 \\[2.0pt]
    \midrule
    \grphdr{Data-Driven Direct-Action Models (\S\ref{sec:native-models})} \\
    MolmoAct2~\citep{lee2025molmoact,robodojo2026leaderboard} & 4.7 & 4.5 & 7.0 & 4.6 & 4.4 & 5.2 / 10.1 & 5.0 / 9.0 \\
    PEAR (27B, 256k)$^\ddagger$~\citep{tang2026pear} & -- & -- & -- & -- & -- & -- & 5.5 / -- \\[2.0pt]
    \midrule
    \grphdr{Data-Driven Native Robot-Use Agent Models (\S\ref{sec:native-models})} \\
    \ruahighlight
    \rule[-4.5pt]{0pt}{15pt}\textbf{$\star$ \method-9B (Ours, 32k)} &
      41.6 & \ruabest{66.5} & \ruabest{46.8} & 56.6 & 44.8 & \ruabest{52.9 / 61.7} & \ruabest{51.3 / 59.8} \\
    \bottomrule
  \end{tabularx}
  \caption{%
    \textbf{Main results on RoboDojo across all 42 bimanual manipulation tasks.}
    We report per-dimension success rates (\ruath{SR, \%}) alongside both official unrounded task-level aggregate metrics~\citep{chen2026robodojo,robodojo2026leaderboard}: the four-dimension average excluding \texttt{Open} (\ruath{w/o Open}, primary ranking metric of \texttt{RoboDojo-\allowbreak Agent}) and the five-dimension average across all 42 tasks (\ruath{All 5-Dim}, primary ranking metric of \texttt{RoboDojo-\allowbreak Sim}), each paired with partial-progress \ruath{Score} (0--100).
    All VLA, WAM, MolmoAct2, zero-shot DeepSeek-V4.1-Flash (552B MoE evaluated directly in our pure-RGB code interface), and \method entries follow the official 6,300-episode protocol (3 seeds $\times$ 42 tasks $\times$ 50 episodes).
    $^\dagger$Evaluated on 252 pure-RGB episodes in~\citep{yuan2026democratizing} (\texttt{GAP-\allowbreak Hybrid} pairs Qwen3.8-Flash-Next with $\pi_{0.5}$).
    $^\ddagger$Evaluated over 540 episodes across all 54 task configurations in~\citep{tang2026pear}.
    Per-seed \method-9B results appear in Appendix~\ref{app:robodojo-seeds}.%
  }
  \label{tab:robodojo-main}
\end{table}

\subsection{Main Results}
\label{sec:exp-robodojo}

\subsubsection{Performance on RoboDojo Benchmark}

Table~\ref{tab:robodojo-main} compares \method against leading methods across both the official \texttt{RoboDojo-\allowbreak Sim} policy leaderboard and the \texttt{RoboDojo-\allowbreak Agent} track~\citep{chen2026robodojo,robodojo2026leaderboard}, organized along the four baseline families in Table~\ref{tab:taxonomy}:
1)~\textit{VLA models}, including $\pi_{0.5}$~\citep{intelligence2025pi05}, DM0.5~\citep{zhang2026unexpected}, and the top-ranked leaderboard policies WALL-OSS-1.0-lite and Era0~\citep{robodojo2026leaderboard};
2)~\textit{WAM policies} that couple action prediction with future video modeling, including SANA-Robot~\citep{zhao2026sanarobot}, VPP2~\citep{guo2026videopredictionpolicy2}, Motubrain~2.0, WorldScape Policy~2.5, and Logic-S0.5~\citep{robodojo2026leaderboard};
3)~\textit{design-driven agent frameworks}, covering GPT-6 Astra~\citep{openai2026astra} in \texttt{RoboProbe}~\citep{zhang2026unexpected} and \texttt{uni-\allowbreak robot-\allowbreak agent}~\citep{yuan2026democratizing}, open-weight Qwen3.8-Flash-Next in \texttt{GAP-\allowbreak Hybrid} and \texttt{uni-\allowbreak robot-\allowbreak agent}~\citep{yuan2026democratizing}, and 552B DeepSeek-V4.1-Flash~\citep{deepseek2026v41flash} evaluated zero-shot in our identical pure-RGB Python interface; and
4)~\textit{data-driven direct-action models}, represented by 2D-trace MolmoAct2~\citep{lee2025molmoact,robodojo2026leaderboard} and step-delta RL model PEAR (27B, 256k context)~\citep{tang2026pear}.

\paragraph{Comparison with Post-Trained Models.}
Unlike the zero-shot API submission setting of \texttt{RoboDojo-\allowbreak Agent}, our evaluation follows the data-driven post-training setting of \texttt{RoboDojo-\allowbreak Sim} (analogous to VLAs, WAMs, and RL-trained PEAR): \method-9B is post-trained on disjoint training layouts without accessing held-out evaluation scenes or task-specific skills, validating a pretrained VLM as a native robot-use foundation model, while zero-shot agent frameworks are included as pure-RGB reference points without task-specific skills.%
\footnote{We restrict Table~\ref{tab:robodojo-main} to compliant protocols with full per-dimension reporting. Anthropic self-reports an aggregate 64.9\% on RoboDojo for proprietary Claude Fable~5.2 without per-dimension breakdown~\citep{anthropic2026fable}, while starred \texttt{RoboDojo-Agent*} leaderboard entries (\eg \texttt{HexaShell*}, \texttt{Mibot-RUA*}, and \texttt{SOLVE*}) wrap closed-source frontier APIs with task-specific skills or modified prompts/tolerances, and are separated as rule-deviating submissions on the official leaderboard~\citep{robodojo2026leaderboard,gao2026hexashell}.}
\method-9B achieves \textbf{51.3\% SR / 59.8 Score} ($51.25{\pm}0.32\%$ / $59.83{\pm}0.12$ across 3 seeds) across all five dimensions and \textbf{52.9\% SR / 61.7 Score} excluding \texttt{Open}, ranking first among 6,300-episode post-trained models on both official aggregate metrics while nearly matching Era0 on \texttt{Generalization} (41.6\% vs.\ 41.7\%).
Whereas fixed-horizon VLAs (Era0, 38.6\% SR) and WAMs (Logic-S0.5, 42.4\% SR) remain at most 23.2\% on \texttt{Open} and 37.3\% on \texttt{Precision}, and step-level direct-action models degrade on long bimanual horizons (MolmoAct2 at 5.0\% and 27B PEAR at 5.5\%, exhausting its 256k context on 68.5\% of episodes~\citep{tang2026pear}), \method-9B operates within a 32k context and outperforms Logic-S0.5 by \textbf{+8.9 points} (+29.2 on \texttt{Precision}, +21.6 on \texttt{Open}), Era0 by \textbf{+12.7 points}, and 27B PEAR by \textbf{+45.8 points} (while trailing video-conditioned Logic-S0.5 at 67.0\% on \texttt{Memory}, where 1,600-step visual-sequence imitation favors dense frame retention over 32k sliding-window image eviction).

\paragraph{Reference Comparison with Zero-Shot Agent Frameworks.}
Evaluated zero-shot, open-weight VLMs cap at 16.1\%--25.0\% SR (only 2.1\%--8.3\% on \texttt{Precision} for Qwen3.8-Flash-Next and 552B DeepSeek-V4.1-Flash from uncalibrated spatial estimation), while proprietary GPT-6 Astra reaches 22.5\% in \texttt{RoboProbe} and 46.7\% in \texttt{uni-\allowbreak robot-\allowbreak agent} (20.8\% on \texttt{Precision}, alongside higher \texttt{Memory} and \texttt{Open} scores on its 252-episode subset).
With $60\times$ fewer parameters than DeepSeek-V4.1-Flash in the same pure-RGB interface, \method-9B reaches \textbf{66.5\%} on \texttt{Precision} (+59.8 points) and improves overall accuracy by \textbf{+26.3 points}, while exceeding the 252-episode GPT-6 Astra reference (51.3\% vs.\ 46.7\% overall, 52.9\% vs.\ 43.2\% excluding \texttt{Open}, and 66.5\% vs.\ 20.8\% on \texttt{Precision}).

\subsubsection{Performance on RoboTwin Benchmark}

\begin{table}[t]
  \centering
  \footnotesize
  \renewcommand{\ruabest}[1]{\leavevmode{\bfseries\color{RuaInk}#1}}
  \setlength{\tabcolsep}{3.5pt}
  \setlength{\aboverulesep}{0pt}
  \setlength{\belowrulesep}{0pt}
  \renewcommand{\arraystretch}{1.17}
  \newcommand{\thv}[1]{$\vcenter{\hbox{\ruath{#1\strut}}}$}
  \newcommand{\grphdr}[1]{\multicolumn{6}{l}{\rule[-3.0pt]{0pt}{12.5pt}\itshape\color{RuaMuted}#1}}
  \begin{tabularx}{\linewidth}{l c c *{3}{>{\centering\arraybackslash}X}}
    \toprule
    \rule{0pt}{12pt}\multirow{2}{*}[-2pt]{\thv{Method}} &
    \multirow{2}{*}[-2pt]{\thv{Modality}} &
    \multirow{2}{*}[-2pt]{\thv{External Modules}} &
    \multicolumn{3}{c}{\ruath{Success Rate (\%)}} \\
    \cmidrule(lr){4-6}
    & & & \ruath{Clean} & \ruath{Rand.} & \ruath{Avg.} \\[2.5pt]
    \midrule
    \grphdr{Vision-Language-Action (VLA) Models (Clean-Only Training, \S\ref{sec:pre-agentic})} \\
    Xiaomi-Robotics-0~\citep{cai2026xiaomi0,robotwin2026leaderboard} & RGB & None & 62.9 & 18.2 & 40.5 \\
    EventVLA~\citep{yang2026eventvla,robotwin2026leaderboard} & RGB & None & 65.6 & 15.7 & 40.7 \\
    ABot-M0~\citep{yang2026abotm0,robotwin2026leaderboard} & RGB & None & 57.4 & 30.4 & 43.9 \\
    $\pi_{0.5}$~\citep{intelligence2025pi05,robotwin2026leaderboard} & RGB & None & 70.7 & 46.0 & 58.3 \\[2.0pt]
    \midrule
    \grphdr{World-Action Model (WAM) Policies (Clean-Only Training, \S\ref{sec:pre-agentic})} \\
    AHA-WAM~\citep{cai2026ahawam,robotwin2026leaderboard} & RGB & None & 64.3 & 3.2 & 33.8 \\
    Fast-WAM~\citep{yuan2026fastwam,robotwin2026leaderboard} & RGB & None & 77.8 & 1.9 & 39.8 \\
    X-WAM~\citep{robotwin2026leaderboard} & RGB & None & 70.0 & 25.8 & 47.9 \\
    OLA-Geo~\citep{robotwin2026leaderboard} & RGB & None & \ruabest{83.0} & 33.6 & 58.3 \\[2.0pt]
    \midrule
    \grphdr{Design-Driven Agent Frameworks: Frontier APIs (\S\ref{sec:design-driven})} \\
    GPT-6 Astra (\texttt{RoboDawn}, Zero-Shot)~\citep{guo2026robodawn} & RGB & None & -- & 53.2 & -- \\
    GPT-6 Astra (\texttt{PyRUA-Lean})~\citep{si2026fewer,li2026roboharnessrl} & RGB-D & cuRobo & -- & 68.8 & -- \\
    DeepSeek-V4.1-Flash (\texttt{ORA}, 552B)~\citep{yang2026ora,li2026roboharnessrl} & RGB-D & SAM~3, GraspNet & -- & \ruabest{69.2} & -- \\[2.0pt]
    \midrule
    \grphdr{Design-Driven Agent Frameworks \& Post-Trained Harnesses: Open-Weight ($\le 27\text{B}$, \S\ref{sec:design-driven})} \\
    Qwen3.5-27B (\texttt{LiteHarness}, Zero-Shot)~\citep{li2026roboharnessrl} & RGB-D & SAM~3, GraspNet & 33.2 & 29.6 & 31.4 \\
    CaPtain-4B (LIBERO $\to$ Zero-Shot)~\citep{fan2026captain} & RGB-D & SAM~3, Molmo2 & -- & 22.6 & -- \\
    RoboHarness-RL (9B, Clean-Only)~\citep{li2026roboharnessrl} & RGB-D & SAM~3, GraspNet & 44.0 & 38.0 & 41.0 \\[2.0pt]
    \midrule
    \grphdr{Data-Driven Direct-Action Models (\S\ref{sec:native-models})} \\
    Qwen3.8-27B (Direct Primitives)~\citep{guo2026nanoastra} & RGB & None & -- & 10.8 & -- \\
    nanoAstra-9B~\citep{guo2026nanoastra} & RGB & None & -- & 17.8 & -- \\[2.0pt]
    \midrule
    \grphdr{Data-Driven Native Robot-Use Agent Models (Clean-Only Training, \S\ref{sec:native-models})} \\
    \ruahighlight
    \rule[-4.5pt]{0pt}{15pt}\textbf{$\star$ \method-9B (Ours)} &
      \textbf{RGB} & \textbf{None} &
      70.8 & 55.6 & \ruabest{63.2} \\
    \bottomrule
  \end{tabularx}
  \caption{%
    \textbf{Main comparison on RoboTwin~2.0 across all 50 bimanual tasks.}
    All RoboTwin-trained methods, including \method-9B, are trained \emph{exclusively} on clean scenes without any scene or visual domain randomization, and are evaluated on held-out clean scenes (\ruath{Clean}) and zero-shot domain-randomized scenes (\ruath{Rand.})~\citep{chen2025robotwin,robotwin2026leaderboard}.
    Design-driven agent frameworks use external modules, including cuRobo~\citep{sundaralingam2023curobo} for motion planning, SAM~3~\citep{carion2026sam3} for segmentation, GraspNet (Contact-GraspNet~\citep{sundermeyer2021contact}) for 6-DoF grasp generation, and Molmo2~\citep{clark2026molmo2} for visual pointing.
  }
  \label{tab:robotwin-main}
\end{table}

Table~\ref{tab:robotwin-main} compares \method-9B against representative methods across all 50 dual-arm Aloha-AgileX tasks on RoboTwin~2.0~\citep{chen2025robotwin,robotwin2026leaderboard}.
Following the official protocol, \method-9B and all RoboTwin-trained baselines are trained \emph{exclusively} on clean scenes and evaluated zero-shot on randomized scenes with unseen object geometries, variable table heights, shifted lighting, and $13$+ clutter distractors.
We group baselines into four families:
1)~\textit{multi-task VLA models} operating from pure RGB (Xiaomi-Robotics-0~\citep{cai2026xiaomi0}, keyframe-memory EventVLA~\citep{yang2026eventvla}, 9,500-hour action-manifold ABot-M0~\citep{yang2026abotm0}, and $\pi_{0.5}$~\citep{intelligence2025pi05});
2)~\textit{multi-task WAM policies} (AHA-WAM~\citep{cai2026ahawam}, Fast-WAM~\citep{yuan2026fastwam}, X-WAM~\citep{robotwin2026leaderboard}, and OLA-Geo~\citep{robotwin2026leaderboard});
3)~\textit{design-driven agent frameworks and post-trained harnesses}, spanning frontier proprietary or 552B APIs (\texttt{RoboDawn}~\citep{guo2026robodawn}, \texttt{PyRUA-\allowbreak Lean}~\citep{si2026fewer}, and \texttt{ORA}~\citep{yang2026ora}) and open-weight models up to 27B (\texttt{LiteHarness}~\citep{li2026roboharnessrl}, CaPtain-4B~\citep{fan2026captain}, and clean-trained RoboHarness-RL~\citep{li2026roboharnessrl}) equipped with RGB-D and external segmentation, grasp, or motion-planning modules; and
4)~\textit{pure-RGB direct-action models} emitting relative motion primitives (Qwen3.8-27B and 5,300-hour real-world SFT model nanoAstra-9B~\citep{guo2026nanoastra}).

\paragraph{Performance Analysis.}
Operating solely from $320\times 240$ pure RGB views without depth or external modules, \method-9B reaches \textbf{70.8\%} on \texttt{Clean}, \textbf{55.6\%} on \texttt{Randomized}, and the highest full-suite average of \textbf{63.2\%}, outperforming all multi-task VLAs and WAMs (+4.9 points above $\pi_{0.5}$ and OLA-Geo).
While frontier proprietary and 552B frameworks equipped with RGB-D depth streams and external \texttt{cuRobo} or \texttt{SAM~3}+\texttt{GraspNet} modules score higher on randomized scenes (\texttt{PyRUA-\allowbreak Lean} at 68.8\% and \texttt{ORA} at 69.2\%, without \texttt{Clean} reporting), \method-9B leads all pure-RGB methods without external tools, exceeding direct-action Qwen3.8-27B and nanoAstra-9B by $3.1\times$--$5.1\times$ and surpassing proprietary GPT-6 Astra (\texttt{RoboDawn}, 53.2\%).
Against open-weight RGB-D harnesses with \texttt{SAM~3} and \texttt{GraspNet}, \method-9B also outperforms 27B \texttt{LiteHarness} (31.4\%) and RoboHarness-RL on the identical Qwen3.5-9B backbone (41.0\%) by \textbf{+22.2 to +31.8 points}.

\paragraph{Generalization Analysis.}
Under clean-only training, unseen object geometries, variable table heights, shifted lighting, and $13$+ clutter distractors expose a severe clean-to-random degradation in pre-agentic policies.
Multi-task VLAs lose 24.7 to 49.9 points from \texttt{Clean} to \texttt{Randomized} scenes, while WAMs lose 44.2 to 75.9 points (\eg Fast-WAM from 77.8\% to 1.9\% and OLA-Geo from 83.0\% to 33.6\%) as visual clutter corrupts coupled video-dynamics prediction.
Decoupling semantic 2D keypoint localization on coordinate-gridded RGB views from calibrated multi-view 3D triangulation and support-plane fitting allows \method-9B to retain \textbf{55.6\%} zero-shot accuracy (+9.6 points over $\pi_{0.5}$ and +22.0 to +53.7 points over all WAMs).

\subsubsection{Performance on LIBERO Benchmark Series}
\label{sec:exp-libero}

\begin{table}[t]
  \centering
  \footnotesize
  \renewcommand{\ruabest}[1]{\leavevmode{\bfseries\color{RuaInk}#1}}
  \setlength{\tabcolsep}{3.2pt}
  \setlength{\aboverulesep}{0pt}
  \setlength{\belowrulesep}{0pt}
  \renewcommand{\arraystretch}{1.18}
  \newcommand{\thv}[1]{$\vcenter{\hbox{\ruath{#1\strut}}}$}
  \newcommand{\thc}[2]{$\vcenter{\hbox{\renewcommand{\arraystretch}{1.05}\setlength{\extrarowheight}{0pt}\begin{tabular}{@{}c@{}}\ruath{#1\strut}\\[-1pt]\ruath{#2\strut}\end{tabular}}}$}
  \newcommand{\grphdr}[1]{\multicolumn{10}{l}{\rule[-3.0pt]{0pt}{12.5pt}\itshape\color{RuaMuted}#1}}
  \begin{tabularx}{\linewidth}{l c *{5}{>{\hsize=0.91\hsize\centering\arraybackslash}X} *{3}{>{\hsize=1.15\hsize\centering\arraybackslash}X}}
    \toprule
    \rule{0pt}{12pt}\multirow{2}{*}[-2pt]{\thv{Method}} &
    \multirow{2}{*}[-2pt]{\thc{Size /}{Ctx}} &
    \multicolumn{5}{c}{\ruath{LIBERO (2,000 eps)}} &
    \multirow{2}{*}[-2pt]{\thc{LIBERO-}{PRO (7.9k)}} &
    \multirow{2}{*}[-2pt]{\thc{LIBERO-}{Plus (10k)}} &
    \multirow{2}{*}[-2pt]{\thc{3-Bench}{Avg.}} \\
    \cmidrule(lr){3-7}
    & & \ruath{Spatial} & \ruath{Object} & \ruath{Goal} & \ruath{Long} & \ruath{Avg.} & & & \\[2.5pt]
    \midrule
    \grphdr{Vision-Language-Action (VLA) Models (\S\ref{sec:pre-agentic})} \\
    OpenVLA~\citep{kim2025openvla} & 7B & 84.7 & 88.4 & 79.2 & 53.7 & 76.5 & 47.6 & 15.6 & 46.6 \\
    OpenVLA-OFT~\citep{kim2025openvlaoft} & 7B & 97.6 & 98.4 & 97.9 & 94.5 & 97.1 & 23.3 & 69.6 & 63.3 \\
    $\pi_0$~\citep{black2024pi0} & 3B & 96.8 & 98.8 & 95.8 & 85.2 & 94.2 & 45.3 & -- & -- \\
    $\pi_{0.5}$~\citep{intelligence2025pi05} & 3B & \ruabest{98.8} & 98.2 & \ruabest{98.0} & 92.4 & 96.9 & 53.3 & 85.7 & 78.6 \\[2.0pt]
    \midrule
    \grphdr{World-Action Model (WAM) Policies (\S\ref{sec:pre-agentic})} \\
    Fast-WAM~\citep{yuan2026fastwam,wang2026openwam} & 6B & 98.2 & \ruabest{100.0} & 97.0 & \ruabest{95.2} & \ruabest{97.6} & -- & 51.5 & -- \\
    SANA-Robot~\citep{zhao2026sanarobot} & 4.5B & -- & -- & -- & -- & -- & 68.1 & \ruabest{94.0} & -- \\[2.0pt]
    \midrule
    \grphdr{Design-Driven Agent Frameworks \& Post-Trained Harnesses (\S\ref{sec:design-driven})} \\
    GPT-6.1 Sol~\citep{tang2026pear} & Prop. & 78.8 & 83.4 & 76.8 & 65.8 & 76.2 & -- & -- & -- \\
    GPT-6 Astra~\citep{openai2026astra,tang2026pear} & Prop. & 82.6 & 82.2 & 80.2 & 77.4 & 80.6 & -- & -- & -- \\
    AgenticRoboRL-9B$^\dagger$~\citep{liu2026agenticroborl} & 9B & -- & -- & -- & -- & -- & 71.0 & 72.2 & -- \\[2.0pt]
    \midrule
    \grphdr{Data-Driven Direct-Action Models (\S\ref{sec:native-models})} \\
    MolmoAct~\citep{lee2025molmoact,zhao2026sanarobot} & 7B & -- & -- & -- & -- & -- & 41.2 & -- & -- \\
    PEAR~\citep{tang2026pear} & 27B / 256k & 85.8 & 97.0 & 61.4 & 53.2 & 74.4 & 62.1 & 62.2 & 66.2 \\[2.0pt]
    \midrule
    \grphdr{Data-Driven Native Robot-Use Agent Models (\S\ref{sec:native-models})} \\
    \ruahighlight
    \rule[-4.5pt]{0pt}{15pt}\textbf{$\star$ \method-9B (Ours)} &
      \textbf{9B / 32k} &
      95.4 & 99.2 & 95.8 & 92.6 & 95.8 &
      \ruabest{74.2} & 83.3 & \ruabest{84.4} \\
    \bottomrule
  \end{tabularx}
  \caption{%
    \textbf{Main comparison across the LIBERO benchmark series (success rate, \%).}
    Unless noted ($^\dagger$), all trained methods, including \method-9B, train \emph{exclusively} from standard LIBERO (following the 2,000-episode official convention; Appendix~\ref{app:benchmark-protocols}) and are evaluated for out-of-distribution generalization on held-out four-axis LIBERO-PRO (7,900 episodes over 40/40/39/39 non-empty task variants for \method-9B, equal-weighted across the four axes; cited baselines follow their respective published protocols) and seven-axis LIBERO-Plus (10,030 episodes, official episode-weighted aggregate)~\citep{liu2023libero,zhou2025liberopro,fei2025liberoplus}.
    Baseline results are compiled from~\citep{kim2025openvlaoft,zhou2025liberopro,fei2025liberoplus,yuan2026fastwam,wang2026openwam,liu2026agenticroborl,tang2026pear,zhao2026sanarobot}.
    $^\dagger$Trains a Qwen3.5-9B planner directly on perturbed LIBERO-PRO \texttt{Task} and \texttt{Swap} splits (\texttt{inits}~11--44) over RGB-D and a frozen LIBERO-trained $\pi_{0.5}$ VLA~\citep{zhang2026harnessvla}, reporting 800 \texttt{Task}+\texttt{Swap} LIBERO-PRO episodes (\texttt{inits}~1--10) and 10,030 LIBERO-Plus episodes (28.5\% on three-suite LIBERO-PRO in code-only \texttt{CaP-X})~\citep{liu2026agenticroborl}.%
  }
  \label{tab:libero-main}
\end{table}

Table~\ref{tab:libero-main} compares \method-9B against representative methods across the 19,930-episode LIBERO benchmark series, spanning standard LIBERO~\citep{liu2023libero} (40 tasks across four suites, 2,000 episodes) and out-of-distribution generalization to held-out four-axis LIBERO-PRO~\citep{zhou2025liberopro} (7,900 episodes) and seven-axis LIBERO-Plus~\citep{fei2025liberoplus} (10,030 episodes).
Unless noted, \method-9B and all trained baselines in Table~\ref{tab:libero-main} train \emph{exclusively} from standard LIBERO without accessing any official LIBERO-PRO or LIBERO-Plus evaluation scenes, external assets, or test instructions (Appendix~\ref{app:benchmark-protocols}).
We organize compared baselines into four families:
1)~\textit{VLA models} (OpenVLA~\citep{kim2025openvla}, OpenVLA-OFT~\citep{kim2025openvlaoft}, $\pi_0$~\citep{black2024pi0}, and $\pi_{0.5}$~\citep{intelligence2025pi05});
2)~\textit{WAM policies} (Fast-WAM~\citep{yuan2026fastwam,wang2026openwam} and hybrid-memory SANA-Robot~\citep{zhao2026sanarobot});
3)~\textit{design-driven agent frameworks and post-trained harnesses}, evaluating proprietary frontier VLMs (GPT-6.1 Sol and GPT-6 Astra~\citep{openai2026astra,tang2026pear}) zero-shot alongside the open-weight post-trained Qwen3.5-9B harness AgenticRoboRL-9B~\citep{liu2026agenticroborl}; and
4)~\textit{data-driven direct-action models}, including 2D-trace MolmoAct~\citep{lee2025molmoact,zhao2026sanarobot} and step-delta RL model PEAR (27B, 256k context)~\citep{tang2026pear}.

\paragraph{Performance Analysis.}
Trained strictly from standard LIBERO under pure RGB, \method-9B achieves \textbf{95.8\%} on LIBERO, \textbf{74.2\%} on four-axis LIBERO-PRO, and \textbf{83.3\%} on LIBERO-Plus, reaching the highest three-benchmark average of \textbf{84.4\%} (+5.8 points over $\pi_{0.5}$ and +21.1 to +37.8 points over OpenVLA-OFT and OpenVLA).
While Fast-WAM reaches 97.6\% on standard LIBERO, it degrades by 46.1 points to 51.5\% on LIBERO-Plus (-31.8 points vs.\ \method-9B); similarly, although SANA-Robot (94.0\%) and $\pi_{0.5}$ (85.7\%) score higher on LIBERO-Plus, both degrade under task and layout shifts on LIBERO-PRO (68.1\% and 53.3\% vs.\ \textbf{74.2\%} for \method-9B).
On standard LIBERO, \method-9B also exceeds zero-shot frontier VLMs GPT-6.1 Sol and GPT-6 Astra by +19.6 and +15.2 points.
Moreover, whereas AgenticRoboRL-9B trains Qwen3.5-9B directly on perturbed LIBERO-PRO \texttt{Task} and \texttt{Swap} splits (\texttt{inits}~11--44) with RGB-D and a frozen $\pi_{0.5}$ VLA (71.0\% on the 800-episode \texttt{Task}+\texttt{Swap} subset; 28.5\% in code-only \texttt{CaP-X}), pure-RGB LIBERO-trained \method-9B reaches 65.6\% across all 4,000 \texttt{Task}+\texttt{Swap} episodes (74.2\% across all 7,900 four-axis episodes) and surpasses AgenticRoboRL-9B by \textbf{+11.1 points} on the identical 10,030-episode LIBERO-Plus benchmark (83.3\% vs.\ 72.2\%).
Compared with 27B step-delta PEAR, which averages 18.5--19.9 rounds and exhausts its 256k context on 33\% of \texttt{LIBERO-\allowbreak Long} trials (53.2\%)~\citep{tang2026pear}, subgoal code over 3D anchors finishes in 4.7--4.9 turns within a 32k context ($3\times$ fewer parameters, $8\times$ smaller prompt budget), outperforming PEAR by \textbf{+18.2 points} overall and \textbf{+39.4 points} on \texttt{LIBERO-\allowbreak Long}.

\paragraph{Generalization Analysis.}
Across the 11 out-of-distribution perturbation dimensions of LIBERO-PRO and LIBERO-Plus (Appendix~\ref{app:additional-results}, Table~\ref{tab:libero-ood}), demonstration-trained VLAs fall to 0.0\%--0.8\% under altered goals (\texttt{Task}) and 0.0\%--20.8\% under swapped layouts (\texttt{Swap}), while SANA-Robot falls to 37.7\% and 47.7\%; \method-9B sustains \textbf{65.7\%} and \textbf{65.4\%} via closed-loop re-observation.
Under LIBERO-Plus \texttt{Robot} initial-state shifts, base-frame 3D control maintains \textbf{91.7\%} accuracy, outperforming VLAs (4.1\%--37.2\%) and relative-delta PEAR (37.9\%) by over \textbf{+53.8 points} (Appendix~\ref{app:equivariance}).
On \texttt{LIBERO-\allowbreak PRO Long}, where Qwen3.5-9B harnesses trained on perturbed LIBERO-PRO splits with RGB-D and external modules report 40.0\% (AgenticRoboRL-9B~\citep{liu2026agenticroborl}) and 42.0\% (RoboHarness-RL~\citep{li2026roboharnessrl}) on their 200-episode \texttt{Task}+\texttt{Swap} evaluation subset, pure-RGB LIBERO-trained \method-9B reaches \textbf{53.8\%} across all four perturbation axes without depth or external perception modules.

\subsubsection{Inference Speed Analysis}
\label{sec:exp-speed}

\begin{figure}[t]
  \centering
  \includegraphics[width=\linewidth]{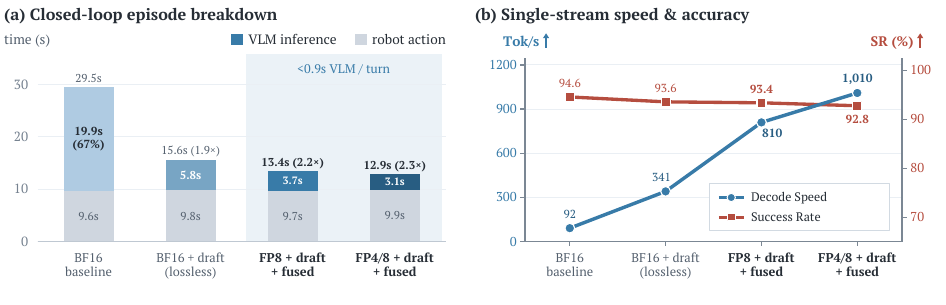}
  \vspace{-10mm}
  \caption{%
    \textbf{Single-instance closed-loop inference speed of \method-9B on one RTX~5090.}
    \textbf{(a)}~Wall-clock duration across 345 LIBERO episodes solved by all configurations ($T=1.0$), decomposed into VLM inference and simulated robot execution.
    \textbf{(b)}~Single-stream decode throughput (tok/s, left axis) across 174 stratified requests and pooled success rate (SR, right axis) over $3\times 400 = 1{,}200$ held-out LIBERO episodes (Appendix~\ref{app:benchmark-protocols}). The accelerated tiers achieve 92.8\%--93.6\% success, uncached single-stream BF16 achieves 94.6\%, and the default batched engine achieves 94.5\% at 265.2~tok/s.%
  }
  \label{fig:inference-speed}
\end{figure}
To evaluate single-robot real-time deployment on one NVIDIA RTX~5090 (concurrency~$=1$, physics simulator isolated on a separate device), Figure~\ref{fig:inference-speed} benchmarks \method-9B across lossless and quantized tiers under official LIBERO sampling ($\sim 380$ output tokens per call).
We adapt a 7-token block draft model for 28 minutes on four A800 GPUs over 6,862 self-generated calls from the disjoint training pool, and calibrate FP8 and mixed FP4/FP8 weights on 128 training-pool dialogues.

\paragraph{Sub-Second Subgoal Planning and Bottleneck Inversion.}
Under the uncached \texttt{bfloat16} baseline (91.8~tok/s, 4.96\,s per call), VLM inference takes 19.9\,s (67\%) of the 29.5\,s episode duration versus 9.6\,s for robot action (Figure~\ref{fig:inference-speed}a).
Prefix caching with rejection-sampled speculative decoding is mathematically lossless and raises decode speed by $3.7\times$ to \textbf{341.4~tok/s} (0.32\,s time-to-first-token, 1.43\,s per call): structured coordinate-grid reasoning and Python primitives yield \textbf{7.22 accepted tokens} per 8-token verification step (99.0\%--92.3\% hit rates, vs.\ 3.95--4.12 for unadapted drafts), reducing VLM time to 5.8\,s and episode time to 15.6\,s ($1.9\times$).
Adding layer-fused low-precision kernels lifts throughput to \textbf{810.0~tok/s} in FP8 (0.88\,s per call, 10.9\,GB VRAM) and \textbf{1,009.7~tok/s} ($11.0\times$) in mixed FP4/FP8 (0.75\,s per call, 8.3\,GB VRAM). Success rates for these two tiers are 93.4\% and 92.8\%, respectively, over 1,200 held-out episodes (Figure~\ref{fig:inference-speed}b).
Consequently, VLM inference shrinks by $5.4\times$--$6.4\times$ to \textbf{3.1--3.7\,s per episode} (24\%--28\% of the 12.9--13.4\,s total), making simulated robot execution the largest component of the measured episode time and inverting the original VLM latency bottleneck.

\begin{figure}[p]
  \centering
  \includegraphics[width=\linewidth]{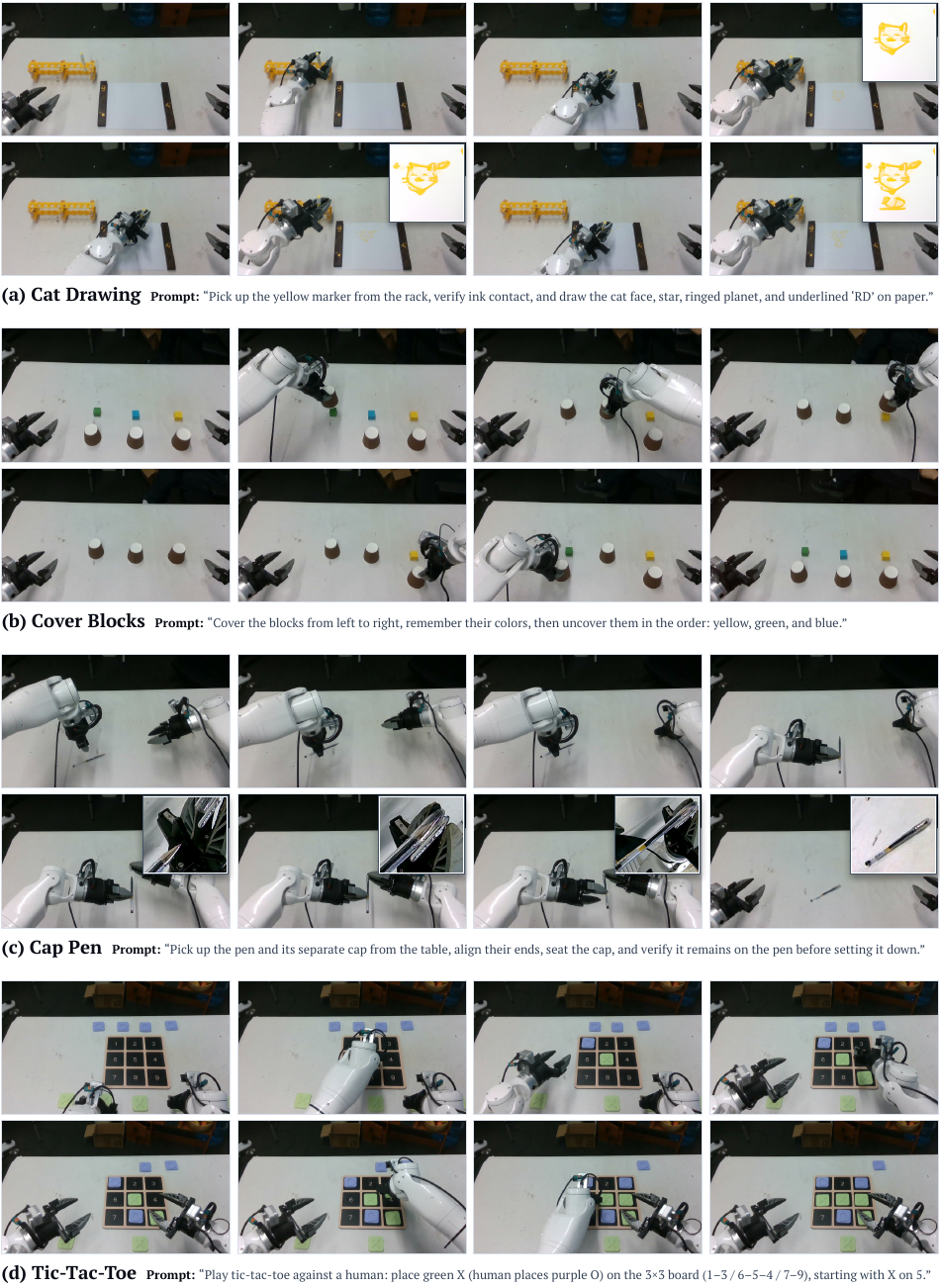}
  \caption{%
    \textbf{Physical dual-arm demonstrations on Tianji Marvin~M6 (head-camera RGB keyframes).}
    Each task displays eight chronological keyframes arranged in two rows of four alongside its task prompt; top-right insets in \textbf{(a)} (frames~4, 6, and~8) magnify the rectified paper canvas from the right-wrist camera.%
  }
  \label{fig:real-demos}
\end{figure}

\subsection{Physical Dual-Arm Demonstrations on Tianji Marvin~M6}
\label{sec:exp-real}

To validate pure-RGB closed-loop control beyond simulation, Figure~\ref{fig:real-demos} showcases four qualitative closed-loop demonstrations on a 14-DoF Tianji Marvin~M6 manipulator with three registered RGB cameras (one fixed overhead Intel RealSense~D435 and two wrist-mounted D405 cameras, with hardware depth disabled and external segmenters excluded) executed through the \method hardware interface (Appendix~\ref{app:real-world}).
Across all four tasks, workspace targets are resolved solely from calibrated hand--eye kinematics and multi-view RGB observations, paired with torque-guarded motions and visual verification receipts:

\begin{enumerate}[label=\textbf{(\alph*)}]
  \item \textbf{Cat Drawing (precision planar tool use).}
  After grasping the yellow marker from the tabletop rack with the left arm, \method runs a torque-guarded contact probe ($3.0\,\mathrm{N{\cdot}m}$ threshold) until live head- and right-wrist RGB views confirm ink deposition on the tilted paper plane (contact height $z = 0.709$~m).
  It then traces all 28 strokes across five visual-checkpoint batches (completing the cat face contour in frame~4, star and ringed planet in frame~6, and underlined \texttt{RD} signature by frame~8), monitoring cumulative stroke fidelity from the rectified right-wrist view over 432 synchronized RGB frames.

  \item \textbf{Cover Blocks (memory-ordered bimanual manipulation).}
  In a single continuous 10-turn \method session (612 synchronized RGB frame groups), both arms coordinate without collision to cover the green, blue, and yellow blocks from left to right with three inverted cups, retain the occluded color-to-cup mapping in persistent sandbox state, uncover the blocks strictly in the requested order (yellow, green, blue), return the cups mouth-down, and park at the ready pose.

  \item \textbf{Cap Pen (fine-clearance midair bimanual assembly).}
  From an unassisted flat-tabletop layout, the left and right arms pick up the separated pen barrel and transparent cap, bring them to a midair meeting pose, and perform calibrated multi-view RGB coaxial alignment to guide the nib into the cap opening before seating it in staged increments.
  The left gripper then opens completely while the right arm carries the assembled pen solo in midair to verify zero-slippage retention, gently sets it on the table, and returns both arms to the ready pose (789 synchronized RGB frame groups and 146 verified actions across two consecutive sessions).

  \item \textbf{Tic-Tac-Toe (interactive stateful board play).}
  Playing live against a human (robot green~\texttt{X} vs.\ human purple~\texttt{O}) on a calibrated $3\times 3$ board, both arms partition the workspace without collision while verifying board occupancy from head RGB before each move, maintaining $\le 0.76$~mm hand--eye end-effector consistency across 76 kinematic checkpoints.
  Over seven alternating turns (\texttt{X5} $\to$ \texttt{O1} $\to$ \texttt{X9} $\to$ \texttt{O8} $\to$ \texttt{X4} $\to$ \texttt{O3} $\to$ \texttt{X6}), \method handles an online human-handoff visual correction on Move~4 (\texttt{O3} $\to$ \texttt{O8}) without restarting and completes the winning row~6--5--4 on Move~7.
\end{enumerate}

\begin{figure}[t]
  \centering
  \includegraphics[width=\linewidth]{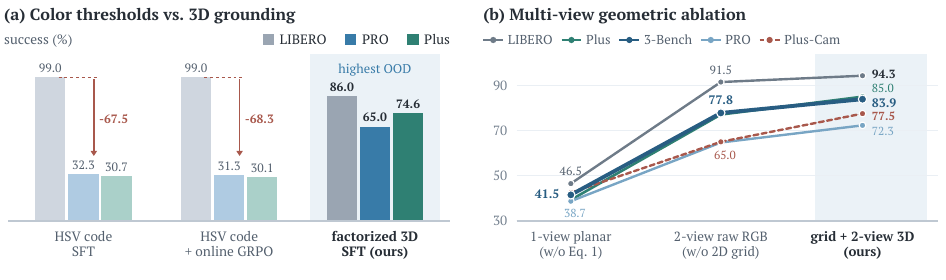}
  \vspace{-5mm}
  \caption{%
    \textbf{Factorized 3D spatial grounding (\S\ref{sec:native-rua}, Eq.~\ref{eq:geometric-grounding}).}
    \textbf{(a)}~Hardcoded pixel-color (HSV) thresholds (SFT and online GRPO) versus factorized 3D SFT.
    \textbf{(b)}~Geometric progression from single-view planar intersection to gridded multi-view 3D triangulation.%
  }
  \label{fig:ablation-grounding}
\end{figure}

\subsection{Ablation Studies}
\label{sec:ablations}

\begingroup
\setcounter{topnumber}{3}
\renewcommand{\topfraction}{0.78}
\renewcommand{\textfraction}{0.16}
\renewcommand{\floatpagefraction}{0.75}
\setlength{\floatsep}{10pt plus 2pt minus 2pt}
\setlength{\textfloatsep}{13pt plus 2pt minus 2pt}

We evaluate Qwen3.5-9B ablation variants trained from standard LIBERO with RGB views on a fixed 64$\times$A800 setup at $T=1.0$.
The held-out split contains 996 scored episodes (400 LIBERO, 316 four-axis LIBERO-PRO, and 280 seven-axis LIBERO-Plus). The full \method-9B checkpoint averages 83.9\% across the three benchmarks, and the runtime variants modify its inference behavior.
Appendix~\ref{app:benchmark-protocols} and~\ref{app:additional-results} detail the scored subsets, telemetry from all 1,066 logged trials, and RoboTwin~2.0 ablations.

\begin{figure}[t]
  \centering
  \includegraphics[width=\linewidth]{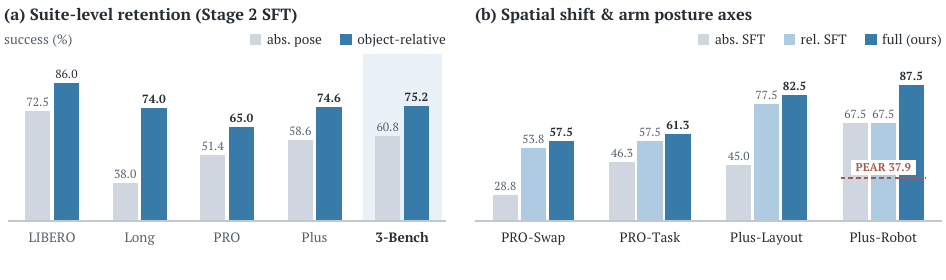}
  \vspace{-6.5mm}
  \caption{%
    \textbf{Object-relative 3D trajectory modeling (\S\ref{sec:native-rua}, Eq.~\ref{eq:referenced-control}).}
    \textbf{(a)}~SFT with absolute workspace poses versus object-relative offsets.
    \textbf{(b)}~Generalization across spatial rearrangement and initial arm-posture shifts.%
  }
  \label{fig:ablation-trajectory}
\end{figure}

\begin{figure}[t]
  \centering
  \includegraphics[width=\linewidth]{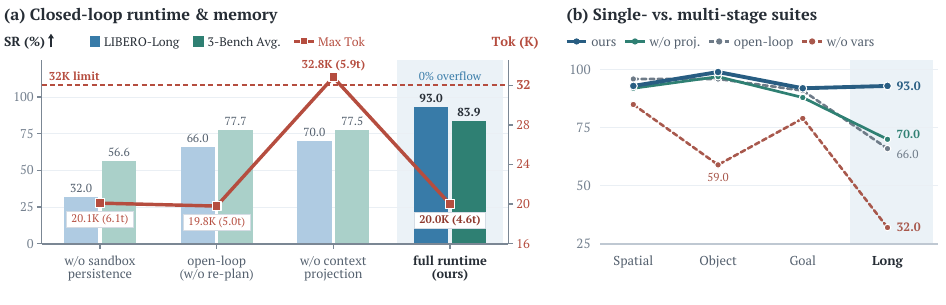}
  \vspace{-6.5mm}
  \caption{%
    \textbf{Event-bounded execution and episodic memory (\S\ref{sec:native-rua}).}
    \textbf{(a)}~Success rate paired with maximum prompt tokens and mean turns across runtime variants.
    \textbf{(b)}~Single-stage versus multi-stage retention across the four LIBERO suites.%
  }
  \label{fig:ablation-runtime}
\end{figure}

\begin{figure}[t]
  \captionsetup{type=table}
  \centering
  \footnotesize
  \renewcommand{\ruabest}[1]{\leavevmode{\bfseries\color{RuaInk}#1}}
  \setlength{\aboverulesep}{0pt}
  \setlength{\belowrulesep}{0pt}
  \begin{minipage}[t]{0.486\linewidth}
    \centering
    \renewcommand{\arraystretch}{1.15}
    \setlength{\tabcolsep}{2.2pt}
    \begin{tabularx}{\linewidth}{l *{5}{>{\centering\arraybackslash}X}}
      \toprule
      \rule{0pt}{10.5pt}\ruath{Curation (\S\ref{sec:curation})} & \ruath{LIB.} & \ruath{Long} & \ruath{PRO} & \ruath{Plus} & \ruath{Avg.} \\[1.5pt]
      \midrule
      w/o Domain Rand. & \ruabest{92.8} & \ruabest{89.0} & 61.6 & 71.8 & \ruabest{75.4} \\
      \rowcolor[HTML]{EBF2F7}
      \rule[-3.5pt]{0pt}{13pt}\textbf{w/ Domain Rand.} & 86.0 & 74.0 & \ruabest{65.0} & \ruabest{74.6} & 75.2 \\
      \midrule
      Unmasked ($m_k{=}1$) & 81.3 & 67.0 & 62.8 & 70.7 & 71.6 \\
      \rowcolor[HTML]{EBF2F7}
      \rule[-3.5pt]{0pt}{13pt}\textbf{Masked ($m_k{=}0$)} & \ruabest{83.5} & \ruabest{72.0} & \ruabest{63.1} & \ruabest{72.1} & \ruabest{72.9} \\
      \bottomrule
    \end{tabularx}
    \caption{\textbf{LIBERO trajectory curation (\S\ref{sec:curation})} on 6.4k SFT and paired recovery splits.}
    \label{tab:ablation-curation}
  \end{minipage}%
  \hfill
  \begin{minipage}[t]{0.486\linewidth}
    \centering
    \renewcommand{\arraystretch}{1.44}
    \setlength{\tabcolsep}{2.3pt}
    \begin{tabularx}{\linewidth}{l *{5}{>{\centering\arraybackslash}X}}
      \toprule
      \rule{0pt}{10.5pt}\ruath{Objective (\S\ref{sec:training})} & \ruath{LIB.} & \ruath{Long} & \ruath{PRO} & \ruath{Plus} & \ruath{Avg.} \\[1.5pt]
      \midrule
      w/o Stage~1 CPT & \ruabest{87.0} & \ruabest{75.0} & \ruabest{65.0} & 73.6 & \ruabest{75.2} \\
      w/o Wasserstein Loss & 85.3 & \ruabest{75.0} & 64.6 & 68.9 & 72.9 \\
      \rowcolor[HTML]{EBF2F7}
      \rule[-4pt]{0pt}{14pt}\textbf{Full Stage~2 SFT} & 86.0 & 74.0 & \ruabest{65.0} & \ruabest{74.6} & \ruabest{75.2} \\
      \bottomrule
    \end{tabularx}
    \caption{\textbf{Stage~1--2 objectives (\S\ref{sec:training}, Eq.~\ref{eq:sft-main})} under 6.4k Stage~2 SFT.}
    \label{tab:ablation-objectives}
  \end{minipage}
\end{figure}

\begin{figure}[t]
  \centering
  \includegraphics[width=\linewidth]{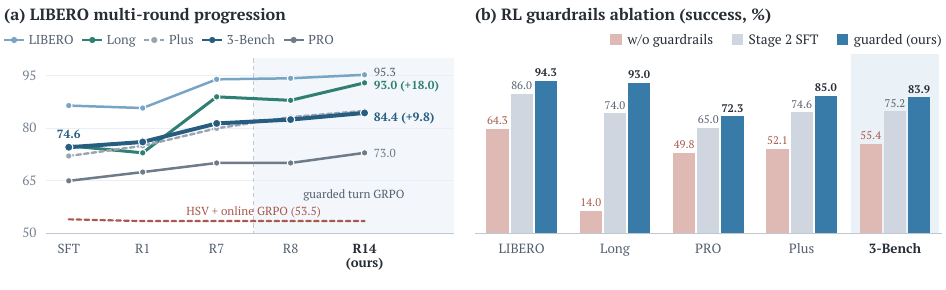}
  \vspace{-10mm}
  \caption{%
    \textbf{Stage~3 recursive improvement (\S\ref{sec:training}, Eq.~\ref{eq:multiturn-rl}).}
    \textbf{(a)}~Multi-round progression across LIBERO from the pre-consolidation SFT checkpoint (74.6\% average, RTX~5090 evaluation track) versus online GRPO on HSV code.
    \textbf{(b)}~Controlled guardrails ablation on the fixed 64$\times$A800 setup comparing unguarded episode GRPO, 6.4k Stage~2 SFT (75.2\%), and guarded RL (83.9\%; Appendix~\ref{app:additional-results}).%
  }
  \label{fig:ablation-rl}
\end{figure}

\paragraph{Factorized 3D Spatial Grounding.}
Hardcoding pixel-color thresholds (\eg HSV masks) reaches 99.0\% in-domain accuracy yet loses 66.7--68.3 points out of distribution, where even online GRPO fails to recover invariance (31.3\% on \texttt{PRO}, Figure~\ref{fig:ablation-grounding}a).
Freezing semantic perception outside neural weights leaves RL without a differentiable pathway to learn visual invariance.
At inference, single-view planar projection lowers aggregate accuracy from 83.9\% to 41.5\% (10.0\% on elevated \texttt{LIBERO-\allowbreak Spatial}), whereas 2D coordinate grids add +6.1 points overall (+12.5 to +15.0 under camera and noise shifts, Figure~\ref{fig:ablation-grounding}b).
Assigning neural weights to 2D semantic pointing and calibrated geometry to 3D lifting resolves physical shifts such as variable table heights analytically without retraining (+12.0 points on RoboTwin~2.0, Table~\ref{tab:robotwin-ablation}).

\paragraph{Object-Relative 3D Trajectory Modeling.}
Commanding absolute workspace coordinates memorizes training placements and lowers \texttt{LIBERO-\allowbreak Long} from 74.0\% to 38.0\%, losing 25.0 points on \texttt{PRO-\allowbreak Swap} and 32.5 on \texttt{Plus-\allowbreak Layout} (Figure~\ref{fig:ablation-trajectory}a--b).
On \texttt{Plus-\allowbreak Robot} (Figure~\ref{fig:ablation-trajectory}b), absolute poses remain posture-invariant (67.5\%) yet fail under object shifts, whereas ego-relative step deltas (PEAR) entangle motion with initial hand pose (37.9\%).
Factorizing trajectories into online-measured 3D anchors and learned object-centric offsets (Eq.~\ref{eq:referenced-control}) separates extrinsic layout from intrinsic affordances, securing layout equivariance and posture invariance (87.5\% after RL learns active wrist re-centering).

\paragraph{Event-Bounded Temporal Execution and Episodic Memory.}
Freezing re-observation after grasp closure keeps single-stage suites at least 91\% yet lowers \texttt{LIBERO-\allowbreak Long} by 27.0 points to 66.0\% (Figure~\ref{fig:ablation-runtime}b), showing that single-subgoal tasks mask open-loop fragility whereas multi-stage composition requires event-triggered re-anchoring.
Clearing sandbox variables causes 900 lookup errors and lowers \texttt{LIBERO-\allowbreak Object} to 59.0\% and \texttt{LIBERO-\allowbreak Long} to 32.0\%, as grasping occludes target containers and demands symbolic 3D persistence beyond visual visibility.
Crucially, disabling context projection lowers \texttt{LIBERO-\allowbreak Long} from 93.0\% to 70.0\% despite only 1.1\% overflow (32.8k max, 5.9 turns; Figure~\ref{fig:ablation-runtime}a), indicating that embodied memory is bottlenecked less by raw token capacity than by interference from unprojected historical observations and pre-motion states (20.0k max, 4.6 turns).

\paragraph{Data Curation.}
On LIBERO, even without exploratory domain randomization during teacher collection, native 3D grounding retains 61.6\% on \texttt{PRO} and 71.8\% on \texttt{Plus} (75.4\% overall) alongside higher canonical-view and background fit (92.8\% vs.\ 86.0\% on LIBERO, and 87.5\% vs.\ 67.5\% on \texttt{Plus-\allowbreak BG}; Table~\ref{tab:ablation-curation}, top).
Enabling LIBERO exploratory randomization trades this fixed-scene fit for large gains under unseen camera shifts (+40.0 points to 75.0\% on \texttt{Plus-\allowbreak Cam}) and task recomposition (+15.0 points on \texttt{PRO-\allowbreak Task}).
On the paired recovery corpus, keeping anomalous turns in context while masking their loss ($m_k = 0$) outperforms unmasked supervision ($m_k = 1$, +5.0 points on \texttt{LIBERO-\allowbreak Long} and +15.0 on \texttt{Plus-\allowbreak Noise} to 80.0\%; Table~\ref{tab:ablation-curation}, bottom): closed-loop agency requires conditioning on failures as input evidence without imitating failed actions as targets.

\paragraph{Continual Pre-Training and Numerical Token Loss.}
With 6.4k Stage~2 trajectories, omitting Stage~1 continual pre-training matches aggregate SFT accuracy (75.2\%), yet Stage~1 lifts \texttt{LIBERO-\allowbreak Plus} generalization to 74.6\% (+12.5 points on \texttt{Plus-\allowbreak Lang}, Table~\ref{tab:ablation-objectives}), consistent with preserving broader language priors during robotic SFT.
Removing the digit-level 1D Wasserstein-1 number loss ($\lambda_{\mathrm{num}} = 0$, Eq.~\ref{eq:sft-main}) barely alters clean LIBERO (85.3\% vs.\ 86.0\%) yet lowers \texttt{LIBERO-\allowbreak Plus} by 5.7 points (15.0 on \texttt{Plus-\allowbreak Light}, 10.0 on \texttt{Plus-\allowbreak Layout}).
Whereas clean views peak on exact digit tokens, visual shifts broaden digit posteriors, where ordinal per-digit regularization complements cross-entropy to reduce coordinate prediction errors.

\paragraph{Recursive Improvement via Guarded Online RL and Consolidation.}
Removing KL/SFT anchoring and early-turn exemptions causes naive episode GRPO to degrade below Stage~2 SFT, lowering \texttt{LIBERO-\allowbreak Long} from 74.0\% to 14.0\% and doubling execution to 10.5 turns (Figure~\ref{fig:ablation-rl}b), as uniform negative episode rewards penalize valid early perception in late-failing rollouts.
Alternating self-generated SFT consolidation with guarded turn-level GRPO lifts \texttt{LIBERO-\allowbreak Long} to 93.0\%, raising multi-round aggregate accuracy monotonically from 74.6\% to 84.4\% (Figure~\ref{fig:ablation-rl}a) and reaching 83.9\% versus 75.2\% for Stage~2 SFT in the controlled guardrails comparison (Figure~\ref{fig:ablation-rl}b).
Running RL strictly from standard LIBERO generalizes with +7.3 and +10.4 point gains on \texttt{LIBERO-\allowbreak PRO} and \texttt{LIBERO-\allowbreak Plus}, showing that guarded agentic RL internalizes closed-loop verification and recovery habits rather than scene-specific features.

\FloatBarrier
\endgroup

\section{Conclusion}
\label{sec:conclusion}

We introduced \textbf{\method}, a native robot-use agent model that unifies spatial perception, online reasoning, and closed-loop control within a single open-weight VLM operating on calibrated RGB views without depth sensing.
Spatially, \method separates semantic 2D coordinate-grid localization from calibrated 3D camera geometry to parameterize object-relative manipulation trajectories; temporally, it bounds variable-duration subgoal execution by physical contact events while maintaining a state-versioned episodic memory within a bounded context.
Through quality-gated trajectory curation, continual pre-training, supervised fine-tuning with an ordered numerical token distance, and recursive improvement alternating guarded multi-turn online RL with self-generated trajectory consolidation, these capabilities are internalized directly into model weights without depth sensors, external segmentation or grasp modules, or task-specific skill libraries.
Evaluations across RoboDojo, RoboTwin~2.0, and the LIBERO benchmark series, together with physical dual-arm execution, demonstrate substantial gains in precision, long-horizon composition, and out-of-distribution generalization over pre-agentic policies, modular agent harnesses, and direct-action models.
Moving beyond short-horizon action policies toward native robot-use agents offers a promising path toward generalist physical intelligence.

\section{Limitations and Future Work}
\label{sec:limitations}

\paragraph{High-Frequency Dynamic, Deformable, and Dense-Video Manipulation.}
Event-triggered VLM reasoning over rigid 3D anchors suits quasi-static manipulation, assembly, and tool use, yet remains bounded by autoregressive latency on high-speed dynamic tasks (\eg catching)~\citep{dong2026realtime,he2026acap}, rigid keypoint representations on deformable materials (\eg cloth), and sliding-window frame eviction on dense visual-sequence tasks (\eg RoboDojo \texttt{Memory}).
Drawing on full-duplex streaming models~\citep{huang2026wanstreamer}, unifying low-latency streaming reasoning with high-frequency compliance-aware control~\citep{tan2026forca,dong2026realtime} inside one native model is a key next direction.

\paragraph{Scaling Online RL to Physical Hardware.}
Stage~3 currently relies on parallel simulators with automated resets and task evaluators, while physical deployment assumes calibrated cameras and qualitative demonstrations rather than large-scale multi-trial benchmarks.
Real hardware incurs costly resets, wear, and sparse supervision; combining executable and visual world reasoning~\citep{vista2026} with turn-level temporal-difference credit assignment~\citep{tao2026trace}, trajectory-level abstraction~\citep{xue2026strata}, and learned context compaction~\citep{xue2026suffice} offers a path toward sample-efficient physical improvement.

\paragraph{Unified Cross-Embodiment Post-Training.}
Although Stage~1 shares cross-benchmark trajectories over one primitive interface, Stages~2--3 still specialize weights per benchmark.
Analogous to frontier multimodal agents unifying diverse digital environments~\citep{qwen3_5,openai2026gpt62,google2026gemini4carbon,anthropic2026fable}, scaling multi-environment RL across single-arm, bimanual, mobile, and humanoid robots~\citep{isola2026rua} into one generalist checkpoint is key future work.

\clearpage
\printbibliography

\clearpage
\appendix

\section*{Overview}

This appendix provides the implementation details, extended experimental results, and formal derivations supporting the main paper.
It is organized as follows.
\begin{itemize}
  \item \textbf{Appendix~\ref{app:exp-details}: Implementation Details.} VQA co-training data, benchmark protocols and seed isolation, trajectory compilation and four-tier quality gating, training and inference configurations, and the Marvin~M6 experimental protocol.
  \item \textbf{Appendix~\ref{app:additional-results}: Additional Simulation Results.} Per-seed RoboDojo results across 6,300 episodes, out-of-distribution generalization on LIBERO-PRO and LIBERO-Plus, and ablations on LIBERO and RoboTwin~2.0.
  \item \textbf{Appendix~\ref{app:runtime}: Runtime Architecture.} Persistent Python sandbox isolation, calibrated robot primitives and structured execution receipts, and state-versioned episodic memory with bounded 32k context projection.
  \item \textbf{Appendix~\ref{app:geometry}: 3D Grounding and Control.} Coordinate-grid localization with spatial-moment refinement, closed-form multi-view ray triangulation and validity gates, and derivations of translation equivariance, initial-state invariance, and event-driven stopping.
  \item \textbf{Appendix~\ref{app:sft-loss}: Supervised Fine-Tuning.} Turn-level trajectory filtering, recovery-preserving loss masking, and the digit-level 1D Wasserstein-1 number token loss.
  \item \textbf{Appendix~\ref{app:online-rl}: Online RL and Consolidation.} Group rollout filtering, guarded turn-level advantage estimation, and the length-normalized dual-clip objective paired with self-generated SFT consolidation.
\end{itemize}

\section{Implementation Details}
\label{app:exp-details}

We describe how we curate training trajectories, configure the model and simulation benchmarks, and calibrate, train, and execute the four physical dual-arm demonstrations on Tianji Marvin~M6.

\subsection{General VQA Co-Training}
\label{app:vqa-data}

\paragraph{Embodied-Relevant General VQA Co-Training Data.}
To preserve the base VLM's pretrained visual perception and reasoning capabilities while mitigating catastrophic forgetting during robotic fine-tuning, we curate an auxiliary multimodal Chain-of-Thought (CoT) VQA corpus of \textbf{127,223} deduplicated samples (spanning \textbf{61,348} unique images) from Honey-Data-V2~\citep{zhang2026bee,zhang2026honeydatav2}.
Rather than sampling uniformly from generic web corpora (\eg OCR, charts, or documents), we selectively retain \textbf{17} manipulation-relevant subsets organized into four functional groups:
1)~\textit{Object grounding and pointing} (\textbf{77,146} samples, 60.6\%): LVIS-Instruct4V~\citep{wang2023lvisinstruct4v}, SVIT~\citep{zhao2023svit}, VisualGenome~\citep{krishna2017visualgenome}, and Visual7W~\citep{zhu2016visual7w}, strengthening fine-grained object localization and referring comprehension;
2)~\textit{Counting, attributes, and compositional reasoning} (\textbf{31,348} samples, 24.6\%): CLEVR~\citep{johnson2017clevr}, GQA~\citep{hudson2019gqa}, TallyQA~\citep{acharya2019tallyqa}, NLVR2~\citep{suhr2019nlvr2}, and COCO-Colors~\citep{lin2014coco}, supporting multi-object counting and attribute-grounded scene reasoning;
3)~\textit{Spatial relations and 3D embodied understanding} (\textbf{13,496} samples, 10.6\%): ALFWorld~\citep{shridhar2021alfworld}, ALFWorldGPT, SpatialSense~\citep{yang2019spatialsense}, Spot-the-Diff~\citep{jhamtani2018spotthediff}, ScanQA~\citep{azuma2022scanqa}, VSR~\citep{liu2023vsr}, and IndoorQA, enhancing 3D layout reasoning, occlusion and contact relations, multi-step embodied planning, and before-and-after state comparison; and
4)~\textit{General VQA} (\textbf{5,233} samples, 4.1\%): ShareGPT-4o~\citep{cui2024sharegpt4o}, serving as an anti-forgetting anchor for open-ended multimodal instruction following.

\paragraph{CoT Filtering and Context Isolation.}
To align supervision with our reasoning-augmented robotic trajectories, we strictly filter for samples containing substantive, non-empty English reasoning traces (averaging 1,804 characters of reasoning and 812 characters of final response per sample) and format them into the same \texttt{reasoning\_content} and \texttt{content} schema used for robot episodes.
Inspired by capability-preserving co-training~\citep{guo2026nanoastra}, general VQA samples are trained \emph{without} the robot-specific system prompt or tool definitions (\texttt{tools = []}), allowing the model to retain general vision-language competence in free-form contexts while specializing its structured code-execution behavior under robotic contexts.

\subsection{Benchmark Protocols}
\label{app:benchmark-protocols}

Table~\ref{tab:app-benchmarks} summarizes the simulators, embodiments, evaluation splits, and disjoint training, validation, and online-rollout pools across all three simulation suites.
All development tuning and multi-round checkpoint selection are performed exclusively on dedicated validation subsets isolated from held-out test splits (disjoint validation layouts outside \texttt{seeds}~0--2 on RoboDojo, held-out \texttt{clean} seeds $< 10^5$ on RoboTwin~2.0, and \texttt{inits}~46--49 on standard LIBERO).
To enforce disjoint online exploration across trajectory curation and Stage~3 rollouts, every dynamic reset state is deduplicated via SHA-256 scene-state hashing alongside an initial-pose $L_2$ distance filter requiring a minimum $1\,\text{cm}$ separation from all training-demonstration and held-out evaluation object configurations.

\begin{table}[t]
  \centering
  \footnotesize
  \setlength{\tabcolsep}{4.2pt}
  \setlength{\aboverulesep}{0pt}
  \setlength{\belowrulesep}{0pt}
  \renewcommand{\arraystretch}{1.18}
  \newcommand{\celltwo}[2]{\begin{tabular}[t]{@{}l@{}}\renewcommand{\arraystretch}{1.04}\setlength{\extrarowheight}{0pt}#1\\#2\end{tabular}}
  \begin{tabularx}{\linewidth}{@{} l l
    >{\hsize=0.82\hsize\raggedright\hyphenpenalty=10000\exhyphenpenalty=10000\arraybackslash}X
    >{\hsize=1.09\hsize\raggedright\hyphenpenalty=10000\exhyphenpenalty=10000\arraybackslash}X
    >{\hsize=1.09\hsize\raggedright\hyphenpenalty=10000\exhyphenpenalty=10000\arraybackslash}X @{}}
    \toprule
    \rule[-4.5pt]{0pt}{14.5pt}\ruath{Benchmark} &
    \ruath{Sim.\ / Robot} &
    \ruath{Task Scope} &
    \ruath{Official Evaluation Protocol} &
    \ruath{Disjoint Train \& RL Pool} \\
    \midrule
    \rule{0pt}{11pt}\celltwo{\textbf{RoboDojo}~\citep{chen2026robodojo}}{5-dim.\ bimanual} &
      \celltwo{Isaac~Sim}{Dual ARX~X5} &
      42 tasks (30 std., 12 std./rand.\ pairs) &
      6,300 eps: held-out seeds 0--2, layouts 0--49 (25 std.\ + 25 rand.\ on Gen.) &
      Dedicated train layouts; dynamic PRNG $\text{seed} \in [50{,}000,\, 90{,}000]$ \\[4.5pt]
    \celltwo{\textbf{RoboTwin~2.0}~\citep{chen2025robotwin}}{Clean $\to$ Rand.} &
      \celltwo{SAPIEN}{Dual Aloha} &
      50 tasks (clean \& domain-randomized) &
      10,000 eps: held-out 5,000 clean + 5,000 rand.\ (100 seeds/task, $\text{seed} \ge 10^5$) &
      Clean demos (seen instructions); clean PRNG $\text{seed} \in [7{,}300,\, 90{,}000]$ \\[4.5pt]
    \celltwo{\textbf{LIBERO Series}}{\citep{liu2023libero,zhou2025liberopro,fei2025liberoplus}} &
      \celltwo{MuJoCo~3.5}{Franka Panda} &
      40 base tasks + 4-axis PRO + 7-axis Plus &
      19,930 eps: LIBERO (2,000 official; 400 held-out inits 0--9), PRO (7,900), Plus (10,030) &
      Std.\ inits 10--45 (val.\ 46--49); continuous PRNG $\text{seed} \in [10{,}000,\, 90{,}000]$ \\[2.5pt]
    \bottomrule
  \end{tabularx}
  \caption{%
    \textbf{Simulation benchmark protocols and zero-overlap seed isolation.}
    All online teacher exploration and Stage~3 recursive-improvement rollouts strictly avoid held-out evaluation layouts and out-of-distribution perturbation assets.%
  }
  \label{tab:app-benchmarks}
\end{table}

\paragraph{RoboDojo Official Protocol and Capability Dimensions.}
Following the official \texttt{RoboDojo-Sim} convention~\citep{chen2026robodojo}, all demonstration-to-code conversion, multi-teacher exploration, and Stage~3 online rollouts on RoboDojo operate strictly on its dedicated training layout pool ($\text{seed} \in [50{,}000,\, 90{,}000]$) without procedural visual domain randomization, completely isolated from held-out evaluation \texttt{seeds}~0--2 (6,300 episodes across 42 bimanual tasks with official step limits of $200$--$1{,}900$ steps).
RoboDojo organizes these 42 tasks into five capability axes:
1)~\textit{Precision} (8 tasks, \eg coin slot deposit, charger insertion, screw fastening, and key insertion), requiring $<2\,\text{mm}$ alignment and rotational contact control;
2)~\textit{Long-Horizon} (8 tasks, averaging $669$ physics steps across $4$--$6$ sequential subgoals such as tabletop organization, egg-holder filling, and pen-holder insertion), where late motions risk colliding with earlier placements;
3)~\textit{Generalization} (12 tasks paired with 12 out-of-distribution \texttt{*\_random} configurations under identical step limits), replacing target 3D object assets with completely disjoint unseen instances, injecting $15$--$20$ random tabletop clutter distractors across 10 of 12 tasks (necessitating high-clearance transit at $z \ge 1.02\,\text{m}$), and randomizing table textures and room lighting;
4)~\textit{Open-Ended Instruction Following} (8 tasks, including eccentric tool storage, conveyor interception by visual reference, and arithmetic block selection); and
5)~\textit{Memory} (6 tasks, including 1,600-step sorting-sequence imitation and temporary-slot block swapping).

\paragraph{RoboTwin~2.0 Official Clean-Only Convention.}
Following the official \texttt{clean2clean} and \texttt{clean2random} benchmark convention on RoboTwin~2.0~\citep{chen2025robotwin}, all demonstration conversion, multi-teacher exploration, validation, and Stage~3 online rollouts operate \emph{exclusively} in \texttt{clean} tabletop scenes ($\text{seed} < 10^5$) with \texttt{seen} instruction templates and zero scene or visual domain randomization.
Evaluation tests zero-shot transfer to $\text{seed} \ge 100000$ with held-out \texttt{unseen} instruction templates across 5,000 \texttt{clean} episodes and 5,000 \texttt{randomized} episodes (10,000 nominal episodes, yielding 9,751 valid evaluated episodes---4,886 \texttt{clean} and 4,865 \texttt{randomized}---after excluding 249 upstream SAPIEN scene-initialization failures, with all model errors and timeouts counted strictly as failures) containing unseen object geometries, variable table heights, shifted lighting, and $13$+ clutter distractors sampled from $731$ object instances across $147$ categories.

\paragraph{LIBERO Series Community Convention and LIBERO-Only Procedural Exploration.}
Unlike RoboDojo and RoboTwin~2.0, the original LIBERO release~\citep{liu2023libero} provides only 50 pre-generated initial states per task (\texttt{inits}~0--49, 2,000 episodes across 40 tasks) without a separate held-out test split, and established community convention evaluates all 50 official states~\citep{kim2025openvla,kim2025openvlaoft,black2024pi0,intelligence2025pi05,yuan2026fastwam,tang2026pear}.
To adhere strictly to this community convention for fair baseline comparison in Table~\ref{tab:libero-main} (95.8\%) while still verifying unseen-placement generalization internally, we partition the 50 states into \texttt{inits}~10--45 for official demonstration-to-code conversion (strictly preserving unperturbed official demonstrations without domain randomization), \texttt{inits}~46--49 for checkpoint validation, and strictly held-out \texttt{inits}~0--9 (400 episodes, where \method-9B achieves 95.3\%, matching states 10--49 at 95.9\% within 0.6 points, changing the three-benchmark average by less than 0.2 points at 84.4\% vs.\ 84.3\%, and serving as the 400-episode LIBERO subset in \S\ref{sec:exp-speed} and \S\ref{sec:ablations}).
For out-of-distribution evaluation, we follow the four-axis LIBERO-PRO protocol of~\citep{tang2026pear} with 50 episodes for each non-empty upstream task variant of LIBERO-PRO~\citep{zhou2025liberopro} (40 \texttt{Task}, 40 \texttt{Swap}, 39 \texttt{Language}, and 39 \texttt{Object}; 7,900 episodes, reported nominally as $4 \times 40 \times 50 = 8{,}000$ in~\citep{tang2026pear}) and the official 10,030-episode protocol on seven-axis LIBERO-Plus~\citep{fei2025liberoplus}.
Specifically on LIBERO, where only 50 fixed demonstration states exist per task, online multi-teacher exploration (\S\ref{sec:curation}) and Stage~3 rollouts reset directly through continuous region samplers (locked to MuJoCo~\texttt{3.5.0}, $<0.1/255$ sRGB discrepancy) and apply four self-contained procedural perturbations on standard LIBERO assets so exploratory rollouts remain disjoint from official demonstrations and held-out benchmarks without accessing any official LIBERO-PRO or LIBERO-Plus scenes, external assets, or test instructions:
1)~\textit{pre-grid sensor corruptions}, sampling 10 ImageNet-C noise types (Gaussian, Poisson, speckle, salt-and-pepper, Gaussian blur, arbitrary-angle motion blur, fog, JPEG compression, pixelation, and exposure shifts, compounded with $35\%$ probability) strictly \emph{before} rendering 2D coordinate grids so grid ticks remain legible;
2)~\textit{wide-hemisphere camera perturbations}, varying azimuth by $\pm 76^\circ$, elevation by $-20^\circ$ to $+26^\circ$, zoom by $0.80$--$1.52\times$, and vertical field of view between $42^\circ$ and $68^\circ$ while keeping task objects within view;
3)~\textit{in-scene texture permutation}, swapping and rescaling only native LIBERO scene material textures with random color and specular shifts so zero external assets are introduced; and
4)~\textit{compositional task and placement synthesis}, combining in-domain object swaps, paraphrased instructions, and horizon-gated 1- and 2-step subgoal recompositions.

\subsection{Trajectory Quality Gating}
\label{app:quality-gates}

\paragraph{Kinematic Simplification, Closed-Loop Sealing, and Step-Unrolled SFT.}
Converting continuous demonstrations into multi-turn code (\S\ref{sec:curation}) proceeds through replay-verified compilation.
Raw joint or end-effector trajectories are segmented at gripper transitions, contact dips, and dwell intervals ($\ge 15$ stationary frames within $2.5\,\text{cm}$), then simplified via the Ramer-Douglas-Peucker (RDP) polyline algorithm ($1.5$--$2.0\,\text{cm}$ positional tolerance, $5^\circ$--$8^\circ$ angular tolerance) into $4$--$6$ semantic waypoints per subgoal so controllers do not decelerate to zero velocity at every frame.
Candidate multi-turn scripts are replayed inside the live simulator under pure-RGB observations to record real camera views, proprioceptive states, and motion receipts; only runs passing native task evaluators are cryptographically sealed via SHA-256 digests.
To achieve zero train-test context skew under sliding-window image eviction, each $K$-turn episode is unrolled into $K$ step-level training examples directly from the post-trimmed runtime prompts, setting token labels across all system, user, historical tool, and visual tokens to $-100$ so supervision applies strictly to the current assistant reasoning and Python tool call.

\paragraph{Empirical Audit: Why Simulator Success Alone Fails in SFT.}
Large-scale trajectory audits across $1{,}260$ RoboDojo winning episodes and $2{,}500$ RoboTwin~2.0 teacher episodes revealed three decisive failure modes when supervising 9B VLMs on unfiltered winning rollouts:
1)~\textit{Zero-step exploration loops and gradient dominance}: on RoboDojo, concise visually grounded trajectories ($369$ episodes, comprising only $1.98\%$ of raw steps at $3.4$ turns/episode) enabled SFT to solve or score on $81.8\%$ of held-out hard tasks, whereas $40$--$85$ turn exploratory rollouts with $>40\%$ zero-step observation turns consumed $98.02\%$ of token gradients and yielded $0\%$ success on $80.6\%$ of tasks by teaching the model to inspect scenes endlessly without moving;
2)~\textit{Ungridded pixel prediction and post-hoc third-person captions}: auditing $2{,}500$ initial RoboTwin teacher episodes showed that SFT plateaued near $\sim 20\%$ when $97.5\%$ of Turn-1 cells predicted raw coordinates on ungridded $320\times 240$ views (where a $15$--$25\,\text{px}$ error misses $10$--$25\,\text{px}$ objects) and $89.8\%$ of offline annotations used post-hoc third-person summaries (\eg ``The cell...'') rather than prospective first-person geometric reasoning; and
3)~\textit{Sequence-cap truncation and cross-task token skew}: setting SFT \texttt{max\_length} to $16{,}384$ silently truncated $58.3\%$ ($1{,}308/2{,}243$) of episode-final placement turns (eliminated completely at $32{,}768$ tokens, $0.0\%$ truncation), while unconstrained 90--216 line fallback scripts induced a $7.18\times$ cross-task token imbalance.

\begin{table}[t]
  \centering
  \footnotesize
  \setlength{\tabcolsep}{4.2pt}
  \setlength{\aboverulesep}{0pt}
  \setlength{\belowrulesep}{0pt}
  \renewcommand{\arraystretch}{1.18}
  \newcommand{\celltwo}[2]{\begin{tabular}[t]{@{}l@{}}\renewcommand{\arraystretch}{1.04}\setlength{\extrarowheight}{0pt}#1\\#2\end{tabular}}
  \begin{tabularx}{\linewidth}{@{} l l
    >{\hsize=1.34\hsize\raggedright\hyphenpenalty=10000\exhyphenpenalty=10000\arraybackslash}X
    >{\hsize=0.66\hsize\raggedright\hyphenpenalty=10000\exhyphenpenalty=10000\arraybackslash}X @{}}
    \toprule
    \rule[-4.5pt]{0pt}{14.5pt}\ruath{Quality Tier} & \ruath{SFT Share} & \ruath{Automated Admission Criteria} & \ruath{Supervision Rule} \\
    \midrule
    \rule{0pt}{11pt}\celltwo{\textbf{Tier-S}}{Golden clean} &
      $\ge 85\%$ &
      Native success; $2 \le K \le 16$ turns ($\le 6$--$8$ on std.\ tasks); $\ge 75\%$ motion turns; $\le 3.5\,\text{KB}$/turn; zero scene-wide color thresholds on appearance-shift benchmarks (LIBERO, RoboTwin~2.0), 3D magic literals, or runtime errors; $100\%$ CoT pixel match &
      Supervise all turns ($m_k = 1$) \\[4.5pt]
    \celltwo{\textbf{Tier-A}}{Golden recovery} &
      $5\%$--$15\%$ &
      Meets all Tier-S grounding and conciseness gates, with one contact, slip, or reachability anomaly followed by visual re-alignment and completion ($K \le 22$) &
      Mask anomaly ($m_k = 0$); supervise recovery ($m_{k+1} = 1$) \\[4.5pt]
    \celltwo{\textbf{Tier-C}}{Verbose valid} &
      $0\%$ &
      Valid pure-RGB completion with $17$--$85$ fragmented turns, $>25\%$ zero-step observation loops, or post-hoc third-person captions &
      Stage~1 CPT only (excluded from SFT) \\[4.5pt]
    \celltwo{\textbf{Tier-D}}{Rejected} &
      Excluded &
      Scene-wide hardcoded color mask on appearance-shift benchmarks, unmeasured 3D literal, privileged key, Python syntax/name traceback, $>4.5\,\text{KB}$ single-turn cell, or $>32\text{k}$ tokens &
      Discarded before indexing \\[2.5pt]
    \bottomrule
  \end{tabularx}
  \caption{%
    \textbf{Four-tier automated trajectory quality grading applied to curated and self-generated rollouts.}
    Only \texttt{Tier-S} and \texttt{Tier-A} episodes enter Stage~2 SFT and Stage~3 consolidation, with cross-task supervised token ratios bounded within $\le 2.5\times$.%
  }
  \label{tab:app-tiers}
\end{table}

\paragraph{Automated Quality Gates and Four-Way Error Taxonomy.}
Guided by these findings, all curated trajectories and Stage~3 self-generated rollouts pass through the automated four-tier grading pipeline in Table~\ref{tab:app-tiers}.
During trajectory generation, $\sim 35\%$ of episodes inject controlled action-level pre-grasp hover offsets ($\pm 1.5$--$3.0\,\text{cm}$, without altering simulator scene assets or visuals), requiring subsequent wrist-camera coordinate-grid inspection and inline holding verification before transport.
Execution receipts are classified into four categories:
1)~\textit{clean progress} and 2)~\textit{benign terminal contact} (such as gentle seating or final-turn contact coinciding with native task completion) retain full loss supervision ($m_k = 1$), avoiding false rejection of contact-rich final turns;
3)~\textit{single physical anomalies} (mid-episode slips, blocks, or reachability rejections) mask the anomalous turn ($m_k = 0$) while supervising the subsequent visual recovery turn ($m_{k+1} = 1$, maintained at $5\%$--$12\%$ of SFT turns); and
4)~\textit{pure code bugs} (\texttt{SyntaxError}, \texttt{NameError}, or type errors) are pruned or rejected outright so training histories contain $0\%$ Python tracebacks.
Automated regular-expression and AST linters enforce first-person prospective reasoning ($80$--$280$ words), $100\%$ exact agreement between pixel coordinates cited in reasoning and executed in code, zero privileged simulator identifiers, and cross-task supervised token ratios $\le 2.5\times$.

\subsection{Training and Inference}
\label{app:impl-details}

Table~\ref{tab:app-train-infer} summarizes the architectural, optimization, and serving configurations of \method across all three simulation benchmarks.
Across all stages, the ViT vision encoder remains frozen while the $2\times 2$ spatial merger and hybrid-attention language backbone (interleaving Gated-DeltaNet linear-attention and grouped-query full-attention (GQA) layers in a 3:1 ratio) are updated in \texttt{bfloat16} with 2D Hybrid Sharded Data Parallelism (HSDP).
Chat templates, SHA-256-verified system prompts, and visual token budgets are locked 1:1 between training and \texttt{vLLM} evaluation, with historical reasoning traces excluded from multi-turn prompts.

\begin{table}[!ht]
  \centering
  \footnotesize
  \setlength{\tabcolsep}{6.5pt}
  \renewcommand{\arraystretch}{1.12}
  \begin{tabular}{l c c c}
    \toprule
    & \textbf{RoboDojo} & \textbf{RoboTwin~2.0} & \textbf{LIBERO} \\
    \midrule
    \textbf{Vision Encoder (Frozen ViT)} & & & \\
    Input resolution & $640 \times 480 \times 3$ & $320 \times 240 \times 3$ & $256 \times 256 \times 3$ \\
    Camera views & 3 & 3 & 2 \\
    Patch size \& spatial merger & \multicolumn{3}{c}{$16 \times 16$ patch, $2 \times 2$ spatial merger} \\
    Dynamic pixel budget & $[65{,}536,\, 327{,}680]$ & $[65{,}536,\, 262{,}144]$ & $[65{,}536,\, 262{,}144]$ \\
    Num.\ layers / hidden dim. & 27 / 1152 & 27 / 1152 & 27 / 1152 \\
    Parameters & 415.9M (frozen) & 415.9M (frozen) & 415.9M (frozen) \\
    \midrule
    \textbf{Language Backbone} & & & \\
    Base checkpoint & Qwen3.5-9B & Qwen3.5-9B & Qwen3.5-9B \\
    Num.\ layers (linear + GQA) & 32 (24+8) & 32 (24+8) & 32 (24+8) \\
    Hidden dim. & 4096 & 4096 & 4096 \\
    MLP intermediate dim. & 12,288 & 12,288 & 12,288 \\
    Attention heads (Q / KV) & 16 / 4 & 16 / 4 & 16 / 4 \\
    Trainable parameters & 9.0B & 9.0B & 9.0B \\
    \midrule
    \textbf{Stage~2: Supervised Fine-Tuning} & & & \\
    Stage~1 initialization & \multicolumn{3}{c}{1-epoch cross-benchmark robot code + 127k CoT VQA} \\
    Optimizer \& precision & \multicolumn{3}{c}{AdamW (\texttt{bfloat16} compute, FP32 master weights)} \\
    Learning rate schedule & \multicolumn{3}{c}{Cosine decay with 5\% linear warmup} \\
    Curated episodes & 1,620 & 10,203 & 6,410 \\
    Supervised turns & 7,156 & 38,458 & 29,189 \\
    Learning rate & $1.0\times 10^{-5}$ & $1.0\times 10^{-5} \to 7.0\times 10^{-6}$ & $1.5\times 10^{-5} \to 8.0\times 10^{-6}$ \\
    Global batch size & 64 & 64 & 48 \\
    Training epochs & 5 & $3 \to 2$ & $3 \to 2$ \\
    Loss weights (code / $\gamma_{\mathrm{r}}$ / $\lambda_{\mathrm{num}}$) & 1.0 / 0.60 / 0.25 & 1.0 / 0.45 / 0.30 & 1.0 / 0.60 / 0.25 \\
    \midrule
    \textbf{Stage~3: Online RL and Consolidation} & & & \\
    Iterative rounds ($R$) & 2 & 4 & 14 \\
    Rollout group size ($G$) & 8 & 6 & 8 \\
    Global batch size & 128 & 64 & 48 \\
    Steps per round (1 epoch) & 10--16 & 48--62 & $\sim$90 \\
    Learning rate & $1.0\times 10^{-6}$ & $1.2\times 10^{-6}$ & $1.2\times 10^{-6}$ \\
    Asymmetric clip bounds ($\varepsilon_{\mathrm{low}}, \varepsilon_{\mathrm{high}}$) & \multicolumn{3}{c}{$(0.20,\, 0.28)$} \\
    Rollout IS cap ($c_{\mathrm{max}}$) & 2.0 & -- ($w = 1$) & -- ($w = 1$) \\
    Dual-clip ceiling ($c_{\mathrm{dual}}$) & 3.0 & -- & -- \\
    KL / anchor weights ($\beta$ / $\lambda_{\mathrm{anc}}$) & 0.0 / 0.30 & 0.055 / 0.22 & $0.06{\to}0.055$ / $0.20{\to}0.22$ \\
    Reasoning loss weight & 1.00 & 0.60 & 0.60 \\
    Early-turn exemption ($k_{\mathrm{exempt}}$) & 1 & 1 (+ verified pre-grasp) & 1 (+ verified pre-grasp) \\
    Negative-advantage guardrail & $\alpha = 0.18$ ($|\tilde{A}| \le 0.25$) & $\alpha = 0.45$ ($|\tilde{A}| \le 0.60$) & Clean-only negatives \\
    \midrule
    \textbf{Inference and Serving (\texttt{vLLM})} & & & \\
    Prompt cap / \texttt{max\_model\_len} & 32,768 / 65,536 & 32,768 / 49,152 & 32,768 / 32,768 \\
    Max output tokens per turn & 24,576 & 9,216 & 9,216 \\
    Visual tokens / view (max images) & 300, crop $\le$320 (16) & 80 (16) & 64 (12) \\
    Max closed-loop turns & 80 & 40 & 40 \\
    Decoding temperature ($T$) & 0.0 & 0.0 & 1.0 \\
    \bottomrule
  \end{tabular}
  \caption{%
    \textbf{Architectural, training, and inference details across simulation benchmarks.}
    All models initialize from the same Stage~1 continual pre-training checkpoint with the ViT vision encoder frozen throughout.
    Arrows ($\to$) denote initial followed by continual fine-tuning schedules.
    Prompt cap bounds post-projected multi-turn input context ($\le 20.0\text{k}$ observed on LIBERO, averaging $\sim 380$ output tokens/turn within the 32,768-token \texttt{max\_model\_len} ceiling, where 9,216 is the per-call sampler cap).
    Visual tokens per view follow the measured tokenization in Table~\ref{tab:app-visual-tokens} (Appendix~\ref{app:impl-details}).%
  }
  \label{tab:app-train-infer}
\end{table}

\paragraph{Visual Tokenization and Per-Image Budgets.}
All camera frames pass through the native Qwen3.5 image processor, which splits each frame into $16 \times 16$ ViT patches and merges every $2 \times 2$ patch block into one language-model token, so each visual token covers a $32 \times 32$-pixel cell.
Before patching, the processor's \texttt{smart\_resize} rounds both image sides to the nearest multiple of $32$\,px and keeps the total pixel count within the dynamic budget $[\texttt{min\_pixels}, \texttt{max\_pixels}]$ listed in Table~\ref{tab:app-train-infer}; a still image occupies a single temporal slot ($t = 1$ in \texttt{image\_grid\_thw}).
Table~\ref{tab:app-visual-tokens} reports the resulting token counts, measured directly with the Qwen3.5-9B processor:
1)~\textit{RoboDojo} frames ($640 \times 480$) are already 32-px aligned and lie inside the $[65{,}536,\ 327{,}680]$ budget, giving a $30 \times 40$ patch grid ($1{,}200$ ViT patches) and $300$ visual tokens per view; zoom crops are resized within the same budget, so a single crop never exceeds $327{,}680 / 32^2 = 320$ tokens;
2)~\textit{RoboTwin~2.0} frames ($320 \times 240$) have a height that is not a multiple of $32$ ($240 / 32 = 7.5$), so \texttt{smart\_resize} maps them to $320 \times 256$, giving a $16 \times 20$ grid ($320$ patches) and $80$ tokens per view rather than the $76{,}800 / 32^2 = 75$ suggested by the raw resolution; and
3)~\textit{LIBERO} frames ($256 \times 256$) sit exactly at the $65{,}536$-pixel lower bound, giving a $16 \times 16$ grid ($256$ patches) and $64$ tokens per view.
Coordinate-grid overlays (\S\ref{sec:native-rua}) are drawn onto the RGB frame before tokenization and do not change its resolution, so gridded and raw views cost the same number of tokens.
For sliding-window eviction (Appendix~\ref{app:context}), the request-time context projector accounts each image conservatively above its measured ViT token cost ($384$ tokens/view on RoboDojo, or the harness default of $1{,}536$ under its 65,536-token window; $160$ on RoboTwin~2.0; and $128$ on LIBERO), keeping eviction decisions conservative so the prompt sent to the model never exceeds the projector's estimate.
With at most $16$ images per RoboDojo prompt (and at most $18$ during SFT), actual visual input is bounded by $16 \times 320 = 5{,}120$ tokens; with at most $16$ images on RoboTwin~2.0, by $16 \times 80 = 1{,}280$ actual ($2{,}560$ budgeted) tokens; and with at most $12$ images on LIBERO, by $12 \times 64 = 768$ actual ($1{,}536$ budgeted) tokens---all well within the 32,768-token prompt cap.

\begin{table}[t]
  \centering
  \footnotesize
  \setlength{\tabcolsep}{6.0pt}
  \renewcommand{\arraystretch}{1.15}
  \begin{tabular}{l c c c c c}
    \toprule
    Benchmark & Native $\to$ resized frame & \texttt{image\_grid\_thw} & ViT patches & Tokens / view & Projector budget \\
    \midrule
    RoboDojo & $640 \times 480 \to 640 \times 480$ & $[1, 30, 40]$ & 1,200 & 300 (crop $\le$320) & 384 (default 1,536) \\
    RoboTwin~2.0 & $320 \times 240 \to 320 \times 256$ & $[1, 16, 20]$ & 320 & 80 & 160 \\
    LIBERO & $256 \times 256 \to 256 \times 256$ & $[1, 16, 16]$ & 256 & 64 & 128 \\
    \bottomrule
  \end{tabular}
  \caption{%
    \textbf{Measured visual tokenization per camera view.}
    Token counts are obtained with the Qwen3.5-9B image processor ($16 \times 16$ patches, $2 \times 2$ merger, 32-px alignment) under the pixel budgets in Table~\ref{tab:app-train-infer}.
    \ruath{Projector budget} is the conservative per-image cost assumed by the client-side context projector when deciding sliding-window eviction (capped at 16, 16, and 12 live images per prompt at evaluation on RoboDojo, RoboTwin~2.0, and LIBERO, respectively).%
  }
  \label{tab:app-visual-tokens}
\end{table}

\subsection{Physical Robot Experiment Details}
\label{app:real-world}

\paragraph{Physical Setup and Calibration.}
For the four physical dual-arm demonstrations in Section~\ref{sec:exp-real} (\textit{Cat Drawing}, \textit{Cover Blocks}, \textit{Cap Pen}, and \textit{Tic-Tac-Toe}), we use a 14-DoF Tianji Marvin~M6 with two seven-joint arms, parallel grippers, a fixed overhead RealSense~D435, and a wrist-mounted D405 on each arm (with hardware depth streams disabled).
Using camera-reported intrinsics and distortion coefficients, we register the head and right-wrist cameras to the robot base by imaging a stationary checkerboard ($9\times 6$ inner corners, $19.2\,\text{mm}$ squares) across ten right-arm poses, solving board poses via a perspective-$n$-point (PnP) solver, initializing with the Park hand--eye method over encoder forward kinematics, and refining rigid transforms via robust least squares.
On two held-out poses, root-mean-square (RMS) reconstruction discrepancy is $1.57\,\text{mm}$ for the right wrist and $0.18\,\text{mm}$ for the head before refitting across all ten poses, while the left wrist uses its nominal mounting transform and forward kinematics updates both wrist-camera extrinsics live in the base frame.

\paragraph{Workcell Modeling and Hardware Execution.}
We construct a digital-twin Isaac~Sim workcell from the calibrated M6 kinematic model, camera geometry, and measured table plane (\eg modeling nib-paper contact for \textit{Cat Drawing} and varying board poses, piece sizes, and layouts for \textit{Tic-Tac-Toe}), exposing the identical calibrated RGB views and object-relative motion primitives as the physical M6 controller through \method.
On physical hardware across all four tasks, targets are re-measured online from live multi-view RGB images via ray triangulation or ray--plane intersection (Appendix~\ref{app:geometry}): \textit{Cat Drawing} sets stroke height from the first visible ink in a torque-guarded contact probe, \textit{Cover Blocks} tracks occluded cup-to-block assignments in persistent sandbox variables, \textit{Cap Pen} aligns barrel and cap coaxially in midair across views before staged seating, and \textit{Tic-Tac-Toe} re-reads board occupancy from fresh head RGB after each human move.

\paragraph{Trajectory Collection and Acceptance.}
Across simulated and physical collection turns, the recorder logs synchronized multi-view RGB triplets, image landmarks, submitted Python cells, controller readbacks, and execution receipts.
Following Appendix~\ref{app:quality-gates}, accepted trajectories require exact agreement between recorded landmarks and code pixel coordinates, multi-view triangulation from at least two views with positive depth, $\ge 1^\circ$ parallax, and $\le 3\,\text{px}$ reprojection error, and task-specific verification (such as 28-stroke ink coverage and rack return, collision-free ordered cup uncovering, zero-slip midair pen retention, or legal minimax board placements).
Clean trajectories span $2$--$16$ turns with $\ge 75\%$ motion turns and a visually verified termination call, while single-anomaly recovery trajectories may extend up to $22$ turns.

\paragraph{Supervised and Online Training.}
Starting from the Stage~1 Qwen3.5-9B continual pre-training checkpoint, we apply recovery-masked SFT over accepted trajectories so observations and anomalous pre-recovery turns remain in context while loss supervision targets valid progress and corrective actions (Appendix~\ref{app:sft-loss}).
On tasks with digital-twin workcell evaluators, guarded multi-turn online GRPO further refines closed-loop execution under group-relative rewards, reference-policy KL regularization, and supervised anchoring (Appendix~\ref{app:online-rl}), yielding a single multi-task Marvin~M6 checkpoint whose visual grounding is verified on synchronized camera triplets prior to physical deployment.

\section{Additional Simulation Results}
\label{app:additional-results}

We report the complete three-seed RoboDojo breakdown of \method-9B across all five capability dimensions, LIBERO-PRO and LIBERO-Plus generalization success rates by perturbation axis, mean turns per episode and peak prompt length for the 14 ablation variants in Section~\ref{sec:ablations}, and RoboTwin~2.0 spatial grounding, multi-round training, and support-plane calibration ablations.

\subsection{RoboDojo Multi-Seed Breakdown}
\label{app:robodojo-seeds}

Table~\ref{tab:app-robodojo-seeds} reports the complete per-seed evaluation of \method-9B across the official three evaluation seeds (2,100 episodes per seed, 6,300 episodes in total across all 42 bimanual tasks). Performance is tightly concentrated across seeds, with a five-dimension macro average of $51.25{\pm}0.32\%$ SR ($59.83{\pm}0.12$ Score) and a four-dimension average excluding \texttt{Open} of $52.85{\pm}0.74\%$ SR ($61.68{\pm}0.54$ Score).

\begin{table}[!ht]
  \centering
  \footnotesize
  \setlength{\tabcolsep}{3.2pt}
  \setlength{\aboverulesep}{0pt}
  \setlength{\belowrulesep}{0pt}
  \renewcommand{\arraystretch}{1.18}
  \newcommand{\thc}[2]{\begin{tabular}{@{}c@{}}\ruath{#1}\\[-1pt]\ruath{#2}\end{tabular}}
  \begin{tabularx}{\linewidth}{l *{5}{>{\centering\arraybackslash}X}}
    \toprule
    \rule{0pt}{12pt}\ruath{Dimension} &
    \thc{Seed 0}{(SR / Score)} &
    \thc{Seed 1}{(SR / Score)} &
    \thc{Seed 2}{(SR / Score)} &
    \thc{3-Seed Mean}{$\pm$ Std (SR \%)} &
    \thc{3-Seed Mean}{$\pm$ Std (Score)} \\[3.0pt]
    \midrule
    \rule{0pt}{11pt}Generalization & 41.67 / 48.91 & 41.83 / 48.50 & 41.33 / 47.99 & 41.61 $\pm$ 0.25 & 48.47 $\pm$ 0.46 \\
    Precision      & 65.50 / 72.15 & 66.50 / 73.25 & 67.50 / 73.71 & 66.50 $\pm$ 1.00 & 73.04 $\pm$ 0.80 \\
    Long-Horizon   & 47.25 / 67.21 & 46.00 / 66.38 & 47.00 / 66.75 & 46.75 $\pm$ 0.66 & 66.78 $\pm$ 0.42 \\
    Memory         & 55.00 / 56.93 & 55.67 / 57.63 & 59.00 / 60.72 & 56.56 $\pm$ 2.14 & 58.43 $\pm$ 2.01 \\
    Open           & 45.25 / 53.26 & 46.25 / 53.66 & 43.00 / 50.41 & 44.83 $\pm$ 1.66 & 52.45 $\pm$ 1.77 \\[2.0pt]
    \midrule
    \ruahighlight
    \rule{0pt}{11.5pt}\textbf{Overall (4-Dim w/o Open)} & \textbf{52.35 / 61.30} & \textbf{52.50 / 61.44} & \textbf{53.71 / 62.29} & \textbf{52.85 $\pm$ 0.74} & \textbf{61.68 $\pm$ 0.54} \\
    \ruahighlight
    \rule[-4.5pt]{0pt}{15pt}\textbf{Overall (5-Dim Macro Avg)} & \textbf{50.93 / 59.69} & \textbf{51.25 / 59.88} & \textbf{51.57 / 59.92} & \textbf{51.25 $\pm$ 0.32} & \textbf{59.83 $\pm$ 0.12} \\
    \bottomrule
  \end{tabularx}
  \caption{%
    \textbf{Complete three-seed RoboDojo evaluation of \method-9B across all 42 bimanual manipulation tasks (6,300 episodes).}
    Each seed evaluates 50 held-out layouts per task (2,100 episodes/seed) under the official \texttt{RoboDojo-Sim} protocol~\citep{chen2026robodojo}, reporting unrounded macro-averaged success rate (SR, \%) and partial-progress Score (0--100) with sample standard deviation across the three seeds.%
  }
  \label{tab:app-robodojo-seeds}
\end{table}

\subsection{LIBERO Breakdown and Ablations}
\label{app:libero-ood}
\label{app:libero-ablation-full}

\paragraph{LIBERO-PRO and LIBERO-Plus Per-Dimension Breakdown.}

Table~\ref{tab:libero-ood} itemizes out-of-distribution generalization success rates across all four perturbation axes of LIBERO-PRO~\citep{zhou2025liberopro} (7,900 episodes over 40/40/39/39 task variants) and all seven perturbation axes of LIBERO-Plus~\citep{fei2025liberoplus} (10,030 episodes in total) for models trained exclusively on standard LIBERO.
On LIBERO-PRO, high aggregate scores of demonstration-trained VLAs stem primarily from wording- and appearance-only shifts (\texttt{Language} and \texttt{Object}), whereas perturbations requiring altered action targets (\texttt{Task}) or spatial re-indexing (\texttt{Swap}) reduce VLAs to 0.0\%--20.8\% and MolmoAct to 1.5\%.
On LIBERO-Plus, \method-9B outperforms 27B PEAR across all seven dimensions and reaches 91.7\% under \texttt{Robot} initial-state shifts (+53.8 points over PEAR and +54.5 points over OpenVLA-OFT), empirically confirming base-frame initial-state invariance (Appendix~\ref{app:equivariance}).

\begin{table}[!ht]
  \centering
  \footnotesize
  \renewcommand{\ruabest}[1]{\leavevmode{\bfseries\color{RuaInk}#1}}
  \setlength{\tabcolsep}{2.7pt}
  \setlength{\aboverulesep}{0pt}
  \setlength{\belowrulesep}{0pt}
  \renewcommand{\arraystretch}{1.18}
  \newcommand{\thv}[1]{$\vcenter{\hbox{\ruath{#1\strut}}}$}
  \begin{tabularx}{\linewidth}{l *{11}{>{\centering\arraybackslash}X}}
    \toprule
    \rule{0pt}{12pt}\multirow{2}{*}[-2pt]{\thv{Method}} &
    \multicolumn{4}{c}{\ruath{LIBERO-PRO (4 Axes)}} &
    \multicolumn{7}{c}{\ruath{LIBERO-Plus (7 Axes)}} \\
    \cmidrule(lr){2-5} \cmidrule(lr){6-12}
    & \ruath{Task} & \ruath{Swap} & \ruath{Lang.} & \ruath{Obj.} &
      \ruath{BG} & \ruath{Light} & \ruath{Lang.} & \ruath{Cam.} & \ruath{Layout} & \ruath{Noise} & \ruath{Robot} \\[2.5pt]
    \midrule
    \rule{0pt}{11pt}OpenVLA~\citep{kim2025openvla} & 0.0 & 0.0 & 97.3 & 93.0 & 25.3 & 4.4 & 26.8 & 1.1 & 31.6 & 19.3 & 4.1 \\
    OpenVLA-OFT~\citep{kim2025openvlaoft} & 0.6 & 5.8 & 59.0 & 27.6 & \ruabest{92.4} & 85.8 & 81.5 & 59.7 & 77.1 & 76.7 & 37.2 \\
    $\pi_0$~\citep{black2024pi0} & 0.0 & 0.0 & 90.5 & 90.5 & 78.5 & 79.6 & 61.0 & 15.8 & 70.4 & \ruabest{79.4} & 6.6 \\
    $\pi_{0.5}$~\citep{intelligence2025pi05} & 0.8 & 20.8 & 95.8 & \ruabest{96.0} & -- & -- & -- & -- & -- & -- & -- \\
    SANA-Robot (4.5B)~\citep{zhao2026sanarobot} & 37.7 & 47.7 & \ruabest{98.1} & 89.0 & -- & -- & -- & -- & -- & -- & -- \\
    MolmoAct~\citep{lee2025molmoact,zhao2026sanarobot} & 1.5 & 1.5 & 85.8 & 76.0 & -- & -- & -- & -- & -- & -- & -- \\
    PEAR (27B)~\citep{tang2026pear} & 57.4 & 57.5 & 73.3 & 60.2 & 70.8 & 69.8 & 68.4 & 67.5 & 65.4 & 60.0 & 37.9 \\[2.0pt]
    \midrule
    \ruahighlight
    \rule[-4.5pt]{0pt}{15pt}\textbf{$\star$ \method-9B (Ours)} &
      \ruabest{65.7} & \ruabest{65.4} & 92.3 & 73.4 &
      87.6 & \ruabest{91.6} & \ruabest{82.2} & \ruabest{73.2} & \ruabest{83.1} & 77.7 & \ruabest{91.7} \\
    \bottomrule
  \end{tabularx}
  \caption{%
    \textbf{Per-dimension out-of-distribution generalization across LIBERO-PRO (7,900 episodes over 40/40/39/39 task variants) and LIBERO-Plus (10,030 episodes; success rate, \%).}
    Per-dimension LIBERO-Plus breakdowns for $\pi_{0.5}$ (85.7\% overall) and SANA-Robot (94.0\% overall) are not itemized in~\citep{tang2026pear,zhao2026sanarobot}.%
  }
  \label{tab:libero-ood}
\end{table}

\paragraph{Complete Per-Axis LIBERO Ablation Breakdown and Evaluation Provenance.}

Table~\ref{tab:app-libero-ablation-axes} reports the complete per-axis breakdown across all four LIBERO-PRO dimensions and seven LIBERO-Plus dimensions, paired with mean episode turns and peak prompt token counts across all 14 controlled ablation variants in Section~\ref{sec:ablations}.
All 14 ablation variants in Figures~\ref{fig:ablation-grounding}--\ref{fig:ablation-runtime}, Figure~\ref{fig:ablation-rl}(b), Tables~\ref{tab:ablation-curation}--\ref{tab:ablation-objectives}, and Table~\ref{tab:app-libero-ablation-axes} are evaluated under identical sampling conditions on a fixed 64$\times$A800 setup at $T=1.0$ across 1,066 logged held-out trials per variant.
These comprise 400 LIBERO \texttt{inits}~0--9, 316 scored four-axis LIBERO-PRO episodes (2 episodes for each of the 40 \texttt{Task}, 40 \texttt{Swap}, 39 \texttt{Language}, and 39 \texttt{Object} task variants, i.e., 80/80/78/78 episodes, equal-weighted across the four axes, while 70 additional trials from the upstream fifth \texttt{Environment} folder make up the 386 raw PRO runner trials and are excluded to match the PEAR-aligned four-axis protocol of Table~\ref{tab:libero-main}), and 280 LIBERO-Plus episodes (40 per axis), totaling 996 scored episodes where the Round-14 checkpoint reaches 94.3\% / 72.3\% / 85.0\% (83.9\% average).
By comparison, Table~\ref{tab:libero-main} evaluates the Round-14 checkpoint over all 19,930 episodes (95.8\% / 74.2\% / 83.3\%, 84.4\% average), Figure~\ref{fig:ablation-rl}(a) tracks multi-round progression from the pre-consolidation Stage~2 checkpoint (86.5\% / 74.6\% average) on an RTX~5090 evaluation node across the held-out ablation split (95.3\% / 73.0\% / 85.0\% at Round~14, 84.4\% average), and Figure~\ref{fig:inference-speed}(b) benchmarks single-stream RTX~5090 serving across $3 \times 400 = 1{,}200$ three-seed \texttt{inits}~0--9 episodes (94.6\% uncached single-stream and 94.5\% batched \texttt{vLLM}).
The two Round~14 runs differ by 0.5 percentage points in the three-benchmark average. With 40 episodes per LIBERO-Plus axis, the binomial standard error for an individual success rate can be as large as 7.9 percentage points. We interpret small aggregate differences cautiously and draw our main conclusions from larger effects in the controlled ablations.

\paragraph{Sub-Axis Trade-Offs in Data Curation and Training Objectives.}
Inspecting individual perturbation axes clarifies the aggregate patterns in Tables~\ref{tab:ablation-curation} and~\ref{tab:ablation-objectives}.
First, on LIBERO, removing exploratory domain randomization during teacher collection retains strong geometric transfer overall (61.6\% on \texttt{PRO}, 71.8\% on \texttt{Plus}, and 75.4\% three-benchmark average) while yielding higher canonical-view and background accuracy (92.8\% vs.\ 86.0\% on clean LIBERO, and 87.5\% vs.\ 67.5\% on \texttt{Plus-BG} when in-scene texture permutation is omitted), whereas enabling exploratory randomization substantially improves geometry- and sensor-sensitive axes: \texttt{Plus-Cam} rises by +40.0 points (35.0\% to 75.0\%), \texttt{PRO-Task} by +15.0 points (42.5\% to 57.5\%), \texttt{Plus-Noise} by +12.5 points (62.5\% to 75.0\%), and \texttt{PRO-Swap} by +10.0 points (43.8\% to 53.8\%).
Second, on the identical 6.4k recovery-augmented corpus, masking anomalous pre-recovery turns ($m_k = 0$) lifts \texttt{Plus-Noise} by +15.0 points over unmasked supervision ($m_k = 1$, 80.0\% vs.\ 65.0\%), as sensor corruptions frequently trigger initial missed grasps where imitating the failed pre-recovery motion compounds errors.
Third, while 6.4k dedicated single-benchmark trajectories allow Stage~2 SFT without Stage~1 continual pre-training to match aggregate accuracy (75.2\%), Stage~1 initialization retains a +12.5-point advantage under instruction rewording (\texttt{Plus-Lang}, 85.0\% vs.\ 72.5\%); likewise, removing the digit-level 1D Wasserstein-1 number loss ($\lambda_{\mathrm{num}} = 0$) lowers \texttt{LIBERO-Plus} by 5.7 points overall (with 15.0-point decreases on \texttt{Plus-Light} and \texttt{Plus-Lang}, 10.0 on \texttt{Plus-Layout}, and 7.7 on \texttt{PRO-Obj}).

\paragraph{Sub-Axis and Telemetry Diagnostics of Runtime and RL Variants.}
Among inference ablations on full \method-9B, restricting Eq.~\eqref{eq:geometric-grounding} to single-view planar intersection degrades all 11 out-of-distribution axes to 30.0\%--52.5\% (and reduces elevated \texttt{LIBERO-\allowbreak Spatial} scenes to 10.0\%), whereas removing 2D coordinate grids primarily harms fine-grained localization under \texttt{Plus-\allowbreak Noise} ($-$15.0 points), \texttt{Plus-\allowbreak Cam} ($-$12.5 points), and \texttt{PRO-\allowbreak Swap} ($-$11.3 points).
Clearing cross-turn sandbox variables raises mean turns from 4.6 to 6.1 and triggers 900 cross-turn symbol-lookup errors when target containers are occluded by the arm, while disabling context projection drives worst-case prompts to 32.8k tokens (1.1\% context overflow at the 32k ceiling).
Finally, naive episode-level GRPO without KL/SFT anchoring or turn-level credit exemptions degrades every perturbation axis by 5.0 to 35.0 points below Stage~2 SFT while nearly doubling mean execution length to 10.5 turns (3.0\% context overflow).

\begin{table}[!ht]
  \centering
  \scriptsize
  \renewcommand{\ruabest}[1]{\leavevmode{\bfseries\color{RuaInk}#1}}
  \setlength{\tabcolsep}{2.0pt}
  \setlength{\aboverulesep}{0pt}
  \setlength{\belowrulesep}{0pt}
  \renewcommand{\arraystretch}{1.18}
  \newcommand{\thv}[1]{$\vcenter{\hbox{\ruath{#1\strut}}}$}
  \newcommand{\grphdr}[1]{\multicolumn{14}{l}{\rule[-2.5pt]{0pt}{11.5pt}\itshape\color{RuaMuted}#1}}
  \begin{tabular}{p{0.246\linewidth} *{13}{>{\centering\arraybackslash}p{\dimexpr(0.754\linewidth - 28\tabcolsep)/13\relax}}}
    \toprule
    \rule{0pt}{11pt}\multirow{2}{*}[-2pt]{\thv{Ablation Variant}} &
    \multicolumn{4}{c}{\ruath{LIBERO-PRO (4 Axes)}} &
    \multicolumn{7}{c}{\ruath{LIBERO-Plus (7 Axes)}} &
    \multicolumn{2}{c}{\ruath{Runtime}} \\
    \cmidrule(lr){2-5} \cmidrule(lr){6-12} \cmidrule(lr){13-14}
    & \ruath{Task} & \ruath{Swap} & \ruath{Lang.} & \ruath{Obj.} &
      \ruath{BG} & \ruath{Light} & \ruath{Lang.} & \ruath{Cam.} & \ruath{Lay.} & \ruath{Noise} & \ruath{Rob.} &
      \ruath{Turns} & \ruath{Max} \\[2.0pt]
    \midrule
    \grphdr{Inference \& Runtime Ablations on Full \method-9B (\S\ref{sec:native-rua})} \\
    \rowcolor[HTML]{EBF2F7}
    \rule[-3.5pt]{0pt}{12.5pt}\textbf{Full \method-9B (Ours)} &
      61.3 & \ruabest{57.5} & \ruabest{93.6} & \ruabest{76.9} &
      \ruabest{92.5} & \ruabest{92.5} & \ruabest{90.0} & \ruabest{77.5} & \ruabest{82.5} & \ruabest{72.5} & \ruabest{87.5} &
      \ruabest{4.6} & 20.0k \\
    w/o 2D Coordinate Grid & 58.8 & 46.3 & 87.2 & 66.7 & 90.0 & 82.5 & 77.5 & 65.0 & \ruabest{82.5} & 57.5 & 85.0 & 4.7 & 20.0k \\
    1-View Planar (w/o Eq.~\ref{eq:geometric-grounding}) & 32.5 & 35.0 & 51.3 & 35.9 & 32.5 & 52.5 & 30.0 & 42.5 & 40.0 & 30.0 & 47.5 & 5.9 & 20.6k \\
    Open-Loop (w/o Re-Plan) & 60.0 & 53.8 & 84.6 & 70.5 & \ruabest{92.5} & 85.0 & 80.0 & 67.5 & 75.0 & 62.5 & \ruabest{87.5} & 5.0 & \ruabest{19.8k} \\
    w/o Sandbox Persistence & 37.5 & 40.0 & 64.1 & 61.5 & 55.0 & 65.0 & 60.0 & 45.0 & 62.5 & 45.0 & 55.0 & 6.1 & 20.1k \\
    w/o Context Projection & \ruabest{62.5} & 53.8 & 87.2 & 64.1 & 90.0 & 80.0 & 85.0 & 70.0 & 77.5 & 67.5 & 82.5 & 5.9 & 32.8k \\[1.5pt]
    \midrule
    \grphdr{Trajectory Curation, Representation \& Stage~1--2 Objectives under 6.4k SFT (\S\ref{sec:native-rua}--\ref{sec:training})} \\
    \rowcolor[HTML]{EBF2F7}
    \rule[-3.5pt]{0pt}{12.5pt}\textbf{Full Stage~2 SFT} &
      \ruabest{57.5} & 53.8 & 80.8 & \ruabest{67.9} &
      67.5 & \ruabest{75.0} & 85.0 & 75.0 & \ruabest{77.5} & 75.0 & 67.5 &
      5.3 & 19.9k \\
    Absolute Pose (w/o Eq.~\ref{eq:referenced-control}) & 46.3 & 28.8 & 79.5 & 51.3 & 72.5 & 52.5 & 65.0 & 50.0 & 45.0 & 57.5 & 67.5 & 6.2 & 19.8k \\
    w/o Domain Rand. & 42.5 & 43.8 & \ruabest{93.6} & 66.7 & \ruabest{87.5} & 72.5 & \ruabest{90.0} & 35.0 & \ruabest{77.5} & 62.5 & \ruabest{77.5} & 5.4 & 19.9k \\
    Unmasked Recovery ($m_k{=}1$) & 55.0 & 55.0 & 79.5 & 61.5 & 67.5 & 65.0 & 70.0 & \ruabest{80.0} & 72.5 & 65.0 & 75.0 & 5.2 & 19.8k \\
    Masked Recovery ($m_k{=}0$) & 53.8 & 55.0 & 83.3 & 60.3 & 72.5 & 60.0 & 72.5 & 75.0 & 72.5 & \ruabest{80.0} & 72.5 & \ruabest{5.1} & \ruabest{19.7k} \\
    w/o Stage~1 CPT & 56.3 & 52.5 & 85.9 & 65.4 & 77.5 & 70.0 & 72.5 & 75.0 & 75.0 & 75.0 & 70.0 & \ruabest{5.1} & 19.8k \\
    w/o Wasserstein Loss & \ruabest{57.5} & \ruabest{58.8} & 82.1 & 60.3 & 77.5 & 60.0 & 70.0 & 75.0 & 67.5 & 67.5 & 65.0 & 5.3 & 19.9k \\[1.5pt]
    \midrule
    \grphdr{Stage~3 RL Guardrails Ablation (\S\ref{sec:training}, Eq.~\ref{eq:multiturn-rl})} \\
    Naive GRPO (w/o Guardrails) & 38.8 & 45.0 & 62.8 & 52.6 & 62.5 & 50.0 & 60.0 & 40.0 & 55.0 & 45.0 & 52.5 & 10.5 & 24.8k \\
    \bottomrule
  \end{tabular}
  \caption{%
    \textbf{Complete per-axis out-of-distribution generalization (success rate, \%) and runtime telemetry across all 14 LIBERO ablation variants ($T=1.0$).}
    Success rates span 80 \texttt{Task}, 80 \texttt{Swap}, 78 \texttt{Language}, and 78 \texttt{Object} episodes on four-axis LIBERO-PRO (316 scored episodes out of 386 raw runner trials) and 40 episodes per axis on seven-axis LIBERO-Plus (280 episodes); \ruath{Turns} and \ruath{Max} (peak post-truncation input prompt tokens) are logged across all 1,066 runner trials under a 32,768-token \texttt{max\_model\_len} window (0.0\% overflow on all variants except \texttt{w/o Context Projection} at 1.1\% and \texttt{Naive GRPO} at 3.0\%, counting turns where input prompt plus generated output reaches 32,768 tokens).%
  }
  \label{tab:app-libero-ablation-axes}
\end{table}

\subsection{RoboTwin~2.0 Ablations}
\label{app:robotwin-ablation}

Table~\ref{tab:robotwin-ablation} tracks spatial grounding representations, four rounds of clean-only recursive improvement, and online support-plane calibration on RoboTwin~2.0 using Qwen3.5-9B.
Replacing raw pixel prediction on ungridded $320\times 240$ views (17.5\% average; 15.6\% after online GRPO) with coordinate-grid 2D localization and calibrated multi-view 3D triangulation raises Round~1 SFT accuracy by +35.1 points to 52.6\%.
Across four rounds of alternating SFT consolidation and guarded turn-level online GRPO trained strictly on clean scenes, overall accuracy rises monotonically to 61.9\% (outperforming an equivalent 9B model co-trained on mixed clean and randomized demonstrations at 61.5\%), while online 3D support-plane height calibration adds a further +12.0 points on zero-shot \texttt{Randomized} scenes (48.3\% $\to$ 60.3\%) without weight retraining.

\begin{table}[!ht]
  \centering
  \footnotesize
  \renewcommand{\ruabest}[1]{\leavevmode{\bfseries\color{RuaInk}#1}}
  \setlength{\tabcolsep}{4.5pt}
  \setlength{\aboverulesep}{0pt}
  \setlength{\belowrulesep}{0pt}
  \renewcommand{\arraystretch}{1.17}
  \newcommand{\thv}[1]{$\vcenter{\hbox{\ruath{#1\strut}}}$}
  \newcommand{\grphdr}[1]{\multicolumn{4}{l}{\rule[-3.0pt]{0pt}{12.5pt}\itshape\color{RuaMuted}#1}}
  \begin{tabularx}{\linewidth}{l *{3}{>{\centering\arraybackslash}X}}
    \toprule
    \rule{0pt}{12pt}\multirow{2}{*}[-2pt]{\thv{Variant (Qwen3.5-9B, Clean-Only Training, Pure RGB)}} &
    \multicolumn{3}{c}{\ruath{Success Rate (\%)}}\\
    \cmidrule(lr){2-4}
    & \ruath{Clean} & \ruath{Rand.} & \ruath{Avg.} \\[2.5pt]
    \midrule
    \grphdr{2D/3D Spatial Grounding (\S\ref{sec:native-rua})} \\
    Ungridded Free-Form Code SFT (2.2k clean eps) & 21.8 & 13.2 & 17.5 \\
    Coordinate-Grid + 3D Triangulation SFT (Round 1, 2.3k clean eps) & 66.8 & 38.8 & 52.6 \\[2.0pt]
    \midrule
    \grphdr{Recursive Improvement \& Support-Plane Calibration (\S\ref{sec:native-rua}--\ref{sec:training})} \\
    Round 1: + Guarded Turn-Level Online GRPO & 68.3 & 37.9 & 53.0 \\
    Round 2: SFT Consolidation (4.6k eps) + Online GRPO & 72.2 & 44.3 & 58.1 \\
    Round 3: SFT Consolidation (7.0k eps) + Online GRPO & 74.3 & 44.4 & 59.2 \\
    Round 4: SFT Consolidation & 73.2 & 48.0 & 60.5 \\
    \quad + Guarded Turn-Level Online GRPO (Fixed Table Height) & \ruabest{75.8} & 48.3 & 61.9 \\
    \ruahighlight
    \rule[-4.5pt]{0pt}{15pt}\textbf{$\star$ + Online Support-Plane 3D Calibration (Round 4, Ours)} &
      75.0 & \ruabest{60.3} & \ruabest{67.6} \\
    \bottomrule
  \end{tabularx}
  \caption{%
    \textbf{Ablation of spatial grounding, multi-round recursive improvement, and support-plane calibration on RoboTwin~2.0 (success rate, \%).}
    All variants train exclusively on clean tabletop scenes and are evaluated at $T=0.0$ on a fixed 10-seed held-out subset (10 seeds $\times$ 50 tasks per condition, 1,000 nominal episodes at $\text{seed} \ge 100000$), reporting pooled micro success rates across all valid evaluated episodes for \ruath{Clean}, \ruath{Rand.}, and \ruath{Avg.} (all model code errors, empty grasps, and step-budget timeouts count strictly as failed episodes, while only SAPIEN simulator scene-initialization failures are excluded from valid episode denominators; full 100-seed 10,000-episode evaluation of the final model is reported in Table~\ref{tab:robotwin-main}).%
  }
  \label{tab:robotwin-ablation}
\end{table}
\FloatBarrier

\section{Runtime Architecture}
\label{app:runtime}

This section details the deployment runtime of \method introduced in Sections~\ref{sec:overview} and~\ref{sec:native-rua}, covering process-level sandbox isolation, the calibrated robot primitive contract ($\mathcal{P}_{\mathrm{gen}}$), structured execution receipts ($\mathcal{R}_k$), and evidence-backed episodic memory with bounded 32k context projection.

\subsection{Persistent Python Sandbox}
\label{app:sandbox}

At episode start, the host orchestrator spawns an isolated Python worker subprocess that persists across all turns $k \in \{1,\dots,K\}$ of the episode.
Prior to executing model-generated code, the worker pre-imports numerical and geometric libraries (\eg \texttt{numpy}, \texttt{cv2}, and \texttt{math}), binds the public robot interface, and enforces operating-system confinement via read-only filesystem mounts, memory-address caps, and system-call filtering so generated cells cannot inspect simulator internals, private evaluator states, or external network resources.

Across turns, the worker maintains a persistent global variable namespace.
Executing Python cell $c_k$ updates this namespace in place, preserving measured 3D object anchors $(\hat{\mathbf{p}}_k, \hat{\psi}_k)$, fitted support-plane parameters, and intermediate geometric offsets in exact floating-point precision without re-emitting them in text.
A per-cell CPU profiler timer guards against infinite loops in model code while automatically pausing during synchronous inter-process robot calls so physical motion duration never triggers compute timeouts; if a CPU timeout occurs, variables bound prior to interruption remain intact.

\subsection{Robot Primitives and Receipts}
\label{app:primitives}

Across single-arm, bimanual, and mobile manipulators, $\mathcal{P}_{\mathrm{gen}}$ exposes right-handed robot base-frame conventions ($+x$ right, $+y$ forward, $+z$ up; image coordinates $(u, v)$ measured in pixels from the top-left corner) and three shared capability groups:
\begin{enumerate}
  \item \textbf{View and state readout ($0$ physics steps).}
  Queries live calibrated RGB frames across camera views $v \in \{1, \dots, V\}$ as arrays or visual attachments, alongside end-effector poses, joint configurations, gripper opening ratios, holding indicators, and remaining physics-step budgets.
  When coordinate-grid overlays or local zoom crops $(u_0, v_0, u_1, v_1)$ are requested, grid ticks are labeled strictly in full-image pixel coordinates rather than cropped coordinates, ensuring that any pixel $(u_v, v_v)$ read from an enlarged crop maps directly into the native camera intrinsic matrix $K_v$ without rescaling errors.

  \item \textbf{Calibrated 3D projective geometry ($0$ physics steps).}
  Exposes camera intrinsics $K_v \in \mathbb{R}^{3 \times 3}$ and live camera-to-base extrinsics $(R_v, \mathbf{o}_v) \in \mathrm{SE}(3)$ computed via forward kinematics for wrist-mounted cameras and static calibration for fixed cameras, together with bidirectional projection between 2D image pixels and 3D base-frame coordinates via multi-view triangulation and planar intersection (Appendix~\ref{app:geometry}).

  \item \textbf{Guarded motion control (variable physics steps).}
  Executes absolute or anchor-relative end-effector poses (supporting Cartesian linear paths, joint-interpolated swings, and dry-run reachability pre-checks without advancing physics) as well as continuous or binary gripper actuation, mobile base motion, and safe homing.
\end{enumerate}

Every motion or gripper call returns a structured receipt $\mathcal{R}_k$ recording four diagnostic fields:
1)~\textit{pose convergence and reachability}, indicating whether the target pose was reached within positional and angular tolerances or rejected by reachability pre-checks (alongside nearby reachable alternatives);
2)~\textit{kinematic state and budget}, reporting final end-effector poses, positional and angular tracking errors, and consumed versus remaining physics steps;
3)~\textit{early-stop anomaly flags}, indicating unexpected contact stalls (when tracking lag or external force exceeds threshold) or mid-motion object slips; and
4)~\textit{gripper status}, reporting post-actuation finger width and binary object-holding state.
Whenever an unexpected contact stall or slip occurs during a multi-step cell $c_k$, the primitive raises a structured halt that aborts the remaining statements of $c_k$ immediately, preventing blind open-loop continuation and returning fresh RGB observations, robot states, and $\mathcal{R}_k$ to the VLM.

\subsection{Bounded Context Projection}
\label{app:context}

To support long-horizon reasoning without context overflow or stale-coordinate confusion, \method pairs a state-versioned episodic evidence archive with persistent sandbox variables and a request-time context projector.

\paragraph{State-Versioned Evidence Archive and Sandbox Persistence.}
Each episode maintains an immutable event log that strictly rejects private benchmark or evaluator keys (\eg task grades, rewards, or ground-truth object poses) and separates verified public evidence (cryptographically hashed image snapshots, calibrated 3D perceptual estimates, cell executions, and motion receipts) from unverified model hypotheses.
Every perceptual record is stamped with the acknowledged physical state version and physics frame at which its source observation was captured.
Whenever a motion or gripper command advances the physical state version, all perceptual records from earlier state versions are automatically marked stale and flagged as requiring fresh observation to prevent mistaking pre-motion coordinates for current state.
Static reference landmarks (\eg a destination drawer or container) remain reusable as exact floating-point variables in the Python sandbox across arm occlusion, whereas for interacted objects whose poses change, the structured execution receipt $\mathcal{R}_k$ and state-version staleness tags prompt the VLM (supervised across recovery-augmented SFT and online RL) to re-triangulate the moved object from fresh RGB views and overwrite its Python variable binding.

\paragraph{Bounded Context Projection.}
Rather than mutating the underlying episode archive, a request-time context projector constructs the bounded prompt $h_k$ within 32k tokens at each turn $k > 1$.
Specifically, initial task-card views remain pinned, duplicate static frames in the live image buffer are evicted prior to distinct camera views, and only the most recent visual turns retain raw JPEG attachments.
Past reasoning traces $z_{1:k-1}$ are omitted once superseded, and older completed turns are compacted at complete tool-call boundaries into a concise receipt ledger summarizing cell identifiers, acknowledged simulation step intervals, and terminal statuses, while full historical cells, action receipts, and archived visual snapshots remain queryable on demand.

\section{3D Grounding and Control}
\label{app:geometry}

This section provides the complete geometric derivations and invariance arguments corresponding to Section~\ref{sec:native-rua}.

\subsection{Coordinate-Grid Localization}
\label{app:spatial-moments}

Given calibrated multi-view RGB images across visible views $v \in \{1, \dots, V\}$, the VLM identifies view-consistent 2D keypoints $\hat{\mathbf{u}}_v = (\hat{u}_v, \hat{v}_v) \in \mathbb{R}^2$ using overlaid pixel coordinate grids.
On precision insertion or oriented grasping tasks where sub-pixel centroids or in-plane principal axes are beneficial, generated Python code can optionally refine $\hat{\mathbf{u}}_v$ within a local pixel neighborhood $\Omega_v \subset \mathbb{R}^2$ centered at $\hat{\mathbf{u}}_v$.
For nonnegative foreground weights $w_v(\mathbf{x}) \ge 0$ over pixel coordinates $\mathbf{x} = (x, y)^\top \in \Omega_v$ with partition sum $Z_v = \sum_{\mathbf{x} \in \Omega_v} w_v(\mathbf{x}) > 0$, we compute the refined 2D centroid $\bar{\mathbf{u}}_v$, spatial covariance $\symbf{\Sigma}_v \in \mathbb{R}^{2 \times 2}$, and in-plane orientation $\hat{\psi}_v \in (-\frac{\pi}{2}, \frac{\pi}{2}]$.
\begin{equation}
  \begin{aligned}
    \bar{\mathbf{u}}_v &= \frac{1}{Z_v}\!\sum_{\mathbf{x} \in \Omega_v} w_v(\mathbf{x})\mathbf{x},
    \qquad
    \symbf{\Sigma}_v = \frac{1}{Z_v}\!\sum_{\mathbf{x} \in \Omega_v} w_v(\mathbf{x})(\mathbf{x} - \bar{\mathbf{u}}_v)(\mathbf{x} - \bar{\mathbf{u}}_v)^\top, \\
    \hat{\psi}_v &= \frac{1}{2}\operatorname{atan2}\!\big(2\Sigma_{v,xy},\, \Sigma_{v,xx} - \Sigma_{v,yy}\big).
  \end{aligned}
  \label{eq:app-2d-moments}
\end{equation}
Anchoring $\Omega_v$ to the VLM's semantic keypoint prediction $\hat{\mathbf{u}}_v$ avoids scene-wide color thresholding, which degrades sharply under out-of-distribution object texture and lighting shifts (\S\ref{sec:ablations}).
Setting $\mathbf{u}_v = \bar{\mathbf{u}}_v$ when local refinement is invoked and $\mathbf{u}_v = \hat{\mathbf{u}}_v$ otherwise yields the 2D correspondence set $\{\mathbf{u}_v\}_{v=1}^{V}$.

\subsection{Multi-View Ray Triangulation}
\label{app:triangulation}

For each visible view $v \in \{1, \dots, V\}$ with pinhole intrinsic matrix $K_v \in \mathbb{R}^{3 \times 3}$ and camera-to-base rigid pose $(R_v, \mathbf{o}_v) \in \mathrm{SE}(3)$, back-projecting homogeneous pixel $\tilde{\mathbf{u}}_v = [u_v, v_v, 1]^\top$ defines a 3D viewing ray $\mathbf{r}_v(\lambda) = \mathbf{o}_v + \lambda \mathbf{d}_v$ ($\lambda > 0$) with unit direction vector and orthogonal residual projector:
\begin{equation}
  \mathbf{d}_v = \frac{R_v K_v^{-1}\tilde{\mathbf{u}}_v}{\big\lVert R_v K_v^{-1}\tilde{\mathbf{u}}_v \big\rVert_2} \in \mathbb{S}^2,
  \qquad
  \mathbf{P}_v = \mathbf{I}_3 - \mathbf{d}_v\mathbf{d}_v^\top \in \mathbb{R}^{3 \times 3}.
  \label{eq:app-ray-proj}
\end{equation}
Since $\mathbf{P}_v$ is symmetric and idempotent ($\mathbf{P}_v^\top \mathbf{P}_v = \mathbf{P}_v$), the squared perpendicular Euclidean distance from any candidate 3D point $\mathbf{p} \in \mathbb{R}^3$ to ray $\mathbf{r}_v$ equals $\lVert \mathbf{P}_v(\mathbf{p} - \mathbf{o}_v) \rVert_2^2$.

\paragraph{Closed-Form Triangulation and Single-View Planar Intersection.}
When $V \ge 2$ calibrated views observe the target, minimizing the sum of squared point-to-ray distances in Eq.~\eqref{eq:geometric-grounding}:
\begin{equation}
  \hat{\mathbf{p}}_k
  = \arg\min_{\mathbf{p} \in \mathbb{R}^3} \sum_{v=1}^{V}
    \big\lVert \mathbf{P}_v(\mathbf{p} - \mathbf{o}_v) \big\rVert_2^2,
  \label{eq:app-ls-obj}
\end{equation}
and setting the gradient $2\sum_{v=1}^{V} \mathbf{P}_v(\mathbf{p} - \mathbf{o}_v) = \mathbf{0}$ yields a closed-form linear solution, paired with ray-plane intersection against a calibrated support plane ($\mathbf{n}^\top \mathbf{p} = h_0$, unit normal $\mathbf{n} \in \mathbb{S}^2$ with $n_z > 0$; reducing to $z = z_0$ in Eq.~\eqref{eq:geometric-grounding} for horizontal surfaces) when occlusion leaves $V = 1$:
\begin{equation}
  \hat{\mathbf{p}}_k =
  \begin{cases}
    \left(\displaystyle\sum_{v=1}^{V} \mathbf{P}_v\right)^{\!-1}
    \left(\displaystyle\sum_{v=1}^{V} \mathbf{P}_v\mathbf{o}_v\right),
      & \text{if } V \ge 2, \\[12pt]
    \mathbf{o}_1 + \dfrac{h_0 - \mathbf{n}^\top \mathbf{o}_1}{\mathbf{n}^\top \mathbf{d}_1}\,\mathbf{d}_1,
      & \text{if } V = 1 \text{ and } \mathbf{n}^\top \mathbf{d}_1 \neq 0.
  \end{cases}
  \label{eq:app-triangulation-closed}
\end{equation}
When local table or shelf height $h_0$ is unknown, the runtime fits $(\mathbf{n}, h_0)$ from $M \ge 3$ non-collinear triangulated surface points $\{\mathbf{s}_j\}_{j=1}^M$ via singular value decomposition of the centered point matrix $[\mathbf{s}_1 - \bar{\mathbf{s}}, \dots, \mathbf{s}_M - \bar{\mathbf{s}}]^\top$, taking the right singular vector associated with the smallest singular value (oriented with $n_z > 0$) and $h_0 = \mathbf{n}^\top \bar{\mathbf{s}}$.

\paragraph{Geometric Validity Gates.}
To prevent ill-conditioned rays or mismatched 2D keypoints from corrupting $\hat{\mathbf{p}}_k$, a multi-view estimate in Eq.~\eqref{eq:app-triangulation-closed} is accepted only if three validity checks hold simultaneously:
1)~\textit{parallax sufficiency}, requiring $\max_{u \neq v} \arccos\big(|\mathbf{d}_u^\top \mathbf{d}_v|\big) \ge \theta_{\min}$ ($\theta_{\min} = 1.0^\circ$) so $\sum_{v=1}^{V} \mathbf{P}_v$ is strictly invertible;
2)~\textit{positive cheirality}, requiring $\big[R_v^\top(\hat{\mathbf{p}}_k - \mathbf{o}_v)\big]_z > 0$ for all $v \in \{1, \dots, V\}$ so $\hat{\mathbf{p}}_k$ lies in front of every camera optical center; and
3)~\textit{reprojection consistency}, requiring pinhole reprojection $\pi_v(\hat{\mathbf{p}}_k)$ to satisfy $\lVert \pi_v(\hat{\mathbf{p}}_k) - \mathbf{u}_v \rVert_2 \le \tau_{\mathrm{reproj}}$ ($\tau_{\mathrm{reproj}} = 3.0\,\text{px}$) across all views.
If any check fails, the primitive returns a diagnostic warning reporting the inter-ray skew gap $2\max_{v} \lVert \mathbf{P}_v(\hat{\mathbf{p}}_k - \mathbf{o}_v) \rVert_2$ and pixel sensitivity ($\text{mm}/\text{px}$), prompting the VLM to re-inspect or acquire an unoccluded wrist view.

\subsection{Equivariance and Guarded Stopping}
\label{app:equivariance}

\paragraph{Translation Equivariance and Initial-State Invariance.}
Under the object-relative trajectory parameterization $\mathbf{p}_{k,m} = \hat{\mathbf{p}}_k + \Delta \mathbf{p}_{k,m}$ in Eq.~\eqref{eq:referenced-control} (or $\mathbf{p}_{k,m} = \hat{\mathbf{p}}_k + R_z(\hat{\psi}_k)\Delta \mathbf{p}_{k,m}$ when lateral offsets rotate with object yaw $\hat{\psi}_k$), suppose the target object shifts by an arbitrary displacement $\Delta \mathbf{t} \in \mathbb{R}^3$ on the support surface such that $\hat{\mathbf{p}}_k' = \hat{\mathbf{p}}_k + \Delta \mathbf{t}$.
For fixed offsets $\{\Delta \mathbf{p}_{k,m}\}_{m=1}^{M_k}$, every commanded waypoint shifts identically as $\mathbf{p}_{k,m}' = (\hat{\mathbf{p}}_k + \Delta \mathbf{t}) + \Delta \mathbf{p}_{k,m} = \mathbf{p}_{k,m} + \Delta \mathbf{t}$ while gripper yaw tracks $\hat{\psi}_k$, preserving grasp and placement geometry across spatial rearrangements without modifying generated code logic.
Furthermore, unlike incremental step-delta policies of the form $\mathbf{p}_{t+1} = \mathbf{p}_t + \Delta \mathbf{a}_t$ that accumulate drift from the initial hand position $\mathbf{p}_1(\mathbf{q}_1)$, given consistent 2D keypoint correspondences $\{\mathbf{u}_v\}_{v=1}^V$ on a visible, kinematically reachable target, $\hat{\mathbf{p}}_k$ is reconstructed purely from calibrated camera geometry $(K_v, R_v, \mathbf{o}_v)$ in the robot base frame, rendering the geometric waypoint expression $\mathbf{p}_{k,m} = \hat{\mathbf{p}}_k + \Delta \mathbf{p}_{k,m}$ independent of the robot's initial joint configuration $\mathbf{q}_1$ (while Stage~3 online RL mitigates viewpoint-induced 2D localization shifts across altered starting arm postures).

\paragraph{Event-Driven Stopping Time.}
In continuous physical time $t$, executing sub-motion $m \in \{1,\dots,M_k\}$ starting from $\tau_{k,m-1}$ ($\tau_{k,0} = \tau_{k-1}$) advances the low-level controller until the earliest stopping time $\tau_{k,m} \le \tau_{k,m-1} + \Delta \tau_{\max}$ at which target convergence, contact resistance, or object slip occurs:
\begin{equation}
  \tau_{k,m} = \min\!
  \Big(
    \tau_{k,m-1} + \Delta \tau_{\max},\;
    \inf\big\{
      t > \tau_{k,m-1}
      \;:\;
      \big\lVert \mathbf{p}_t - \mathbf{p}_{k,m} \big\rVert_2 \le \epsilon_{\mathrm{pos}}
      \;\lor\;
      \big\lVert \mathbf{f}_{\mathrm{ext},t} \big\rVert_2 \ge f_{\mathrm{th}}
      \;\lor\;
      \mathbb{I}_{\mathrm{slip}}(t) = 1
    \big\}
  \Big),
  \label{eq:app-stopping-time}
\end{equation}
where $\mathbf{p}_t \in \mathbb{R}^3$ is the live grasp position (converging jointly with target orientation within angular tolerance), $\mathbf{f}_{\mathrm{ext},t}$ denotes measured external contact force or torque, and $\mathbb{I}_{\mathrm{slip}}(t) \in \{0, 1\}$ detects unexpected jaw closure while carrying an object.
For intentional contact operations (\eg pressing a button, probing a surface, or seating an insert), generated code sets an explicit contact-expected flag that disables early contact-error aborts while retaining safety force limits.

\section{Supervised Fine-Tuning}
\label{app:sft-loss}

This section provides the formal turn-filtering rules and exact Wasserstein numeric token objective corresponding to Sections~\ref{sec:curation}--\ref{sec:training}.

\subsection{Recovery-Preserving Loss Masking}
\label{app:masking}

Let a raw closed-loop trajectory consist of turns $\{(o_k, z_k, c_k, \mathcal{R}_k)\}_{k=1}^{\tilde{K}}$.
First, any turn whose Python cell $c_k$ raises a syntax or name exception, or advances zero physics steps without acquiring new visual observations, is removed prior to indexing so non-executing code never pollutes context history $h_k$.
Second, on the remaining $K$ executable turns of successful episodes, we assign binary supervision masks $m_k \in \{0, 1\}$ according to physical execution outcomes in $\mathcal{R}_k$:
\begin{equation}
  m_k =
  \begin{cases}
    0, & \text{if } \mathcal{R}_k \text{ flags an unintended contact stall, object slip, or empty grasp}, \\
    1, & \text{otherwise (nominal progress or post-anomaly diagnostic recovery)}.
  \end{cases}
  \label{eq:app-turn-mask}
\end{equation}
Crucially, anomalous turns with $m_k = 0$ remain inside the conditioning context $h_{k+1}$ under task instruction $\mathcal{T}$ and robot primitives $\mathcal{P}_{\mathrm{gen}}$, training $\pi_\theta$ on turn $k+1$ ($m_{k+1} = 1$) to inspect anomalous visual and proprioceptive feedback in $o_{k+1}$ and synthesize corrective code rather than replaying open-loop plans.
Weighting free-form reasoning tokens by $\gamma_{\mathrm{r}} \in (0, 1]$ relative to executable code tokens ($\gamma_{\mathrm{r}} \in [0.45, 0.60]$, Table~\ref{tab:app-train-infer}) in Eq.~\eqref{eq:sft-main}, the masked token cross-entropy loss over $\tau \sim \mathcal{D}_{\mathrm{SFT}}$ is:
\begin{equation}
  \mathcal{L}_{\mathrm{CE}}(\theta)
  = -\mathbb{E}_{\tau \sim \mathcal{D}_{\mathrm{SFT}}}
    \sum_{k=1}^{K} m_k \Big[
      \gamma_{\mathrm{r}}\log \pi_\theta(z_k \mid h_k)
      + \log \pi_\theta(c_k \mid h_k, z_k)
    \Big].
  \label{eq:app-masked-ce}
\end{equation}

\subsection{Digit-Level Wasserstein-1 Number Token Loss}
\label{app:wasserstein}

Modern LLM tokenizers such as Qwen3.5 segment numerical literals in $c_k$ (\eg pixel coordinates $(184, 142)$ or metric offsets $0.045$) into individual single-digit vocabulary tokens $\mathcal{V}_{\mathrm{num}} = \{v_1, v_2, \dots, v_D\} \subset \mathcal{V}_{\mathrm{vocab}}$ ($D = 10$, ordered by digit value $0 < 1 < \dots < 9$)~\citep{zausinger2025regress}.
Under standard one-hot cross-entropy alone, probability mass placed on a distant digit token (\eg $9$) receives the exact same gradient penalty as mass placed on an adjacent digit token (\eg $4$) when the target digit token is $v_t^\star = 5$.

Let $\mathcal{N}(\tau)$ collect all digit-token indices $t$ within unmasked code cells ($m_{k(t)} = 1$) whose ground-truth token belongs to $\mathcal{V}_{\mathrm{num}}$ with digit value $v_t^\star \in \mathcal{V}_{\mathrm{num}}$.
Denoting the VLM's pre-softmax logit for token $w \in \mathcal{V}_{\mathrm{vocab}}$ at position $t$ by $\ell_{\theta,t}(w)$, we define the conditional digit sub-distribution $\tilde{p}_{\theta,t}$ and its discrete cumulative distribution function (CDF) $F_{\theta,t}$:
\begin{equation}
  \tilde{p}_{\theta,t}(v_d)
  = \frac{\exp\!\big(\ell_{\theta,t}(v_d)\big)}{\sum_{j=1}^{D} \exp\!\big(\ell_{\theta,t}(v_j)\big)},
  \qquad
  F_{\theta,t}(v_d) = \sum_{j=1}^{d} \tilde{p}_{\theta,t}(v_j),
  \qquad d = 1,\dots,D.
  \label{eq:app-num-cdf}
\end{equation}
Let $F_t^\star(x) = \mathbb{I}[v_t^\star \le x]$ denote the step target CDF centered at $v_t^\star$, with dataset objective $\mathcal{L}_{W_1}(\theta) = \mathbb{E}_{\tau \sim \mathcal{D}_{\mathrm{SFT}}}\!\big[\frac{1}{|\mathcal{N}(\tau)|}\sum_{t \in \mathcal{N}(\tau)} \mathcal{L}_{W_1,t}(\theta)\big]$.
For 1D probability measures on $\mathbb{R}$ supported on $\{v_1,\dots,v_D\}$, the per-token 1D Wasserstein-1 (earth mover's) distance~\citep{zausinger2025regress} equals the $L_1$ integral between their CDFs:
\begin{equation}
  \mathcal{L}_{W_1,t}(\theta)
  = \int_{v_1}^{v_D} \big| F_{\theta,t}(x) - F_t^\star(x) \big|\,\mathrm{d}x
  = \sum_{d=1}^{D-1} \big| F_{\theta,t}(v_d) - \mathbb{I}[v_t^\star \le v_d] \big| (v_{d+1} - v_d).
  \label{eq:app-w1-exact}
\end{equation}
For $v_d < v_t^\star$, $\mathbb{I}[v_t^\star \le v_d] = 0$ and $|F_{\theta,t}(v_d) - 0| = F_{\theta,t}(v_d)$; for $v_d \ge v_t^\star$, $\mathbb{I}[v_t^\star \le v_d] = 1$ and $|F_{\theta,t}(v_d) - 1| = 1 - F_{\theta,t}(v_d)$.
Summing by parts simplifies Eq.~\eqref{eq:app-w1-exact} without absolute-value kinks to the expected per-digit ordinal error $\sum_{d=1}^{D} \tilde{p}_{\theta,t}(v_d)\,|v_d - v_t^\star|$ used in Eq.~\eqref{eq:sft-main}, yielding the smooth logit gradient:
\begin{equation}
  \frac{\partial \mathcal{L}_{W_1,t}}{\partial \ell_{\theta,t}(v_d)}
  = \tilde{p}_{\theta,t}(v_d)\left(
      |v_d - v_t^\star| - \sum_{j=1}^{D} \tilde{p}_{\theta,t}(v_j)\,|v_j - v_t^\star|
    \right),
  \label{eq:app-w1-grad}
\end{equation}
which penalizes digit probability mass in proportion to per-digit distance $|v_d - v_t^\star|$ while full-vocabulary $\mathcal{L}_{\mathrm{CE}}(\theta)$ anchors decimal place value, literal length, and syntactic token selection.

\section{Online RL and Consolidation}
\label{app:online-rl}

This section presents the complete formulation of Stage~3 recursive improvement (\S\ref{sec:training}), alternating guarded multi-turn online GRPO with self-generated trajectory harvesting and supervised consolidation across rounds $r = 1, \dots, R$.

\subsection{Guarded Turn-Level Advantages}
\label{app:rl-advantages}

For each sampled initial simulator state and task instruction $(s_0, \mathcal{T})$, we collect $G$ closed-loop rollouts $\{\tau_i\}_{i=1}^{G} \sim \pi_{\mathrm{rollout}}$ from the asynchronous rollout engine serving the current iterate $\theta_{\mathrm{old}}$, where rollout $\tau_i$ spans $K_i$ turns and receives binary native-evaluator reward $R_i = R(\tau_i) \in \{0, 1\}$.
Following dynamic sampling~\citep{yu2025dapo}, prompt groups with zero reward variance ($\sum_{i=1}^G R_i \in \{0, G\}$) carry zero policy gradient and are filtered prior to optimization.
To avoid standard-deviation inflation on nearly solved tasks~\citep{liu2025drgrpo}, we compute mean-centered group advantages $\hat{A}_i = R_i - \frac{1}{G}\sum_{j=1}^G R_j$.

In multi-turn robot interaction, failed rollouts ($\hat{A}_i < 0$) typically begin with valid scene inspection and 3D coordinate triangulation before failing at a later contact or placement phase.
Penalizing early turns indiscriminately degrades visual grounding and code syntax.
We therefore construct guarded turn-level advantages $\tilde{A}_{i,k}$ in two steps.
First, we exempt initial observation turns $k \le k_{\mathrm{exempt}}$ from negative penalties:
\begin{equation}
  \bar{A}_{i,k} =
  \begin{cases}
    0, & \text{if } \hat{A}_i < 0 \text{ and } k \le k_{\mathrm{exempt}}, \\
    \hat{A}_i, & \text{otherwise}.
  \end{cases}
  \label{eq:app-early-exempt}
\end{equation}
Second, denoting total positive and negative turn-advantage magnitudes within the group by $S_+ = \sum_{i : \hat{A}_i > 0} \sum_{k=1}^{K_i} \bar{A}_{i,k}$ and $S_- = \sum_{i : \hat{A}_i < 0} \sum_{k=1}^{K_i} |\bar{A}_{i,k}|$, we cap aggregate negative gradient magnitude within fraction $\alpha \in (0, 1]$ of positive updates via $\gamma_{\mathrm{neg}} = \min\!\big(1,\, \alpha S_+ / \max(S_-, \varepsilon)\big)$:
\begin{equation}
  \tilde{A}_{i,k} =
  \begin{cases}
    \bar{A}_{i,k}, & \text{if } \bar{A}_{i,k} \ge 0, \\
    \gamma_{\mathrm{neg}}\,\bar{A}_{i,k}, & \text{if } \bar{A}_{i,k} < 0.
  \end{cases}
  \label{eq:app-bounded-adv}
\end{equation}

\subsection{Policy Objective and Consolidation}
\label{app:rl-objective}

Let $y_{i,k} = (z_{i,k}, c_{i,k})$ denote the token sequence generated at turn $k$ of rollout $\tau_i$, with $n$-th token $y_{i,k,n}$ and total episode response length $L_i = \sum_{k=1}^{K_i} |y_{i,k}|$.
Denoting the trainer reference policy at the start of the update by $\pi_{\theta_{\mathrm{old}}}$ and the asynchronous \texttt{vLLM} rollout-engine distribution by $\pi_{\mathrm{rollout}}$, we define the PPO policy ratio~\citep{schulman2017proximal} and the stop-gradient rollout-correction truncated importance weight:
\begin{equation}
  \rho_{i,k,n}(\theta)
  = \frac{\pi_\theta\!\big(y_{i,k,n} \mid h_{i,k}, y_{i,k,<n}\big)}
         {\pi_{\theta_{\mathrm{old}}}\!\big(y_{i,k,n} \mid h_{i,k}, y_{i,k,<n}\big)},
  \qquad
  w_{i,k,n} = \operatorname{sg}\!\left[\min\!\left(
    \frac{\pi_{\theta_{\mathrm{old}}}\!\big(y_{i,k,n} \mid h_{i,k}, y_{i,k,<n}\big)}
         {\pi_{\mathrm{rollout}}\!\big(y_{i,k,n} \mid h_{i,k}, y_{i,k,<n}\big)},\, c_{\mathrm{max}}\right)\right],
  \label{eq:app-tis-ratio}
\end{equation}
where $\operatorname{sg}[\cdot]$ denotes the stop-gradient operator and $c_{\mathrm{max}} > 1$ bounds engine-mismatch ratio variance between asynchronous rollout workers and training shards.
To prevent large negative ratio spikes from destabilizing multimodal representations while encouraging exploration on positive-advantage tokens, we adopt the asymmetric clip-higher and dual-clip token surrogate~\citep{ye2020mastering,yu2025dapo,liu2026agenticroborl} with clipped ratio $\tilde{\rho} = \operatorname{clip}(\rho,\, 1 - \varepsilon_{\mathrm{low}},\, 1 + \varepsilon_{\mathrm{high}})$ and dual ceiling $c_{\mathrm{dual}} > 1$:
\begin{equation}
  \ell_{\mathrm{clip}}(\rho, A) =
  \begin{cases}
    \min(\rho A,\, \tilde{\rho} A), & \text{if } A \ge 0, \\[4pt]
    \max\!\big(\min(\rho A,\, \tilde{\rho} A),\, c_{\mathrm{dual}} A\big), & \text{if } A < 0.
  \end{cases}
  \label{eq:app-dual-clip}
\end{equation}
As listed in Table~\ref{tab:app-train-infer}, all three benchmarks share asymmetric clip bounds $(\varepsilon_{\mathrm{low}}, \varepsilon_{\mathrm{high}}) = (0.20, 0.28)$; KL-free RoboDojo ($\beta = 0$) enables rollout importance correction ($c_{\mathrm{max}} = 2.0$) and dual-clipping ($c_{\mathrm{dual}} = 3.0$), whereas KL-regularized RoboTwin~2.0 and LIBERO ($\beta \in [0.055, 0.06]$) set $w_{i,k,n} \equiv 1$ without dual-clipping ($c_{\mathrm{dual}} = \infty$).
While we omit group standard-deviation division~\citep{liu2025drgrpo} in $\hat{A}_i$, we deliberately retain trajectory-level $1 / L_i$ normalization paired with our negative-advantage cap $\gamma_{\mathrm{neg}}$ (Eq.~\eqref{eq:app-bounded-adv}) and turn-conciseness gates: in multi-turn manipulation where episode length varies by $3$--$5\times$ across subgoal horizons, $1 / L_i$ equalizes per-episode weight between concise $2$--$5$ turn completions and longer recovery trajectories while $\gamma_{\mathrm{neg}}$ prevents diluted per-token penalties from encouraging verbose failure loops.
Combining KL regularization toward the round-$r$ reference model $\pi_{\mathrm{ref}}^{(r)}$ with supervised anchor weight $\lambda_{\mathrm{anc}} > 0$ over $\mathcal{D}_{\mathrm{SFT}}^{(r-1)}$ yields the complete Stage~3 objective in Eq.~\eqref{eq:multiturn-rl}:
\begin{equation}
  \mathcal{J}_{\mathrm{RL}}(\theta)
  = \mathbb{E}_{\tau_{1:G} \sim \pi_{\mathrm{rollout}}}\!\left[
      \frac{1}{G} \sum_{i=1}^{G} \frac{1}{L_i} \sum_{k=1}^{K_i} \sum_{n=1}^{|y_{i,k}|}
      w_{i,k,n}\,\ell_{\mathrm{clip}}\!\big(\rho_{i,k,n},\, \tilde{A}_{i,k}\big)
    \right]
    - \beta\, D_{\mathrm{KL}}\!\big(\pi_\theta \,\|\, \pi_{\mathrm{ref}}^{(r)}\big)
    - \lambda_{\mathrm{anc}}\,\mathcal{L}_{\mathrm{SFT}}(\theta).
  \label{eq:app-full-rl}
\end{equation}
At the end of round $r$, newly solved on-policy rollouts passing automated execution-integrity ($R_i = 1$ with zero runtime or syntax exceptions) and turn-conciseness ($K_i \le K_{\mathrm{concise}}$) gates form the self-generated set $\mathcal{D}_{\mathrm{self}}^{(r)}$, which is deduplicated and merged into the supervised pool via $\mathcal{D}_{\mathrm{SFT}}^{(r)} \leftarrow \mathcal{D}_{\mathrm{SFT}}^{(r-1)} \cup \mathcal{D}_{\mathrm{self}}^{(r)}$.
A brief quality-gated consolidation pass under Eq.~\eqref{eq:sft-main} then internalizes newly discovered recovery trajectories into low-variance weights and updates $\pi_{\mathrm{ref}}^{(r+1)} \leftarrow \pi_\theta$ for round $r + 1$ without catastrophic forgetting.

\end{document}